%% file: main.tex
\documentclass[10pt,a4paper]{article}
\ifdefined\pdfglyphtounicode
\input{glyphtounicode}
\fi

\usepackage[top=1.0in, bottom=1.0in, left=1.0in, right=1.0in]{geometry}
\usepackage[T1]{fontenc}
\usepackage[utf8]{inputenc}
\usepackage{newtxtext}
\usepackage{amsmath,mathtools,amsthm}
\usepackage{newtxmath}
\DeclareMathAlphabet{\mathcal}{OMS}{cmsy}{m}{n}
\usepackage{microtype}
\usepackage{fancyhdr}

\usepackage{booktabs}
\usepackage{tabularx}
\usepackage{multirow}
\usepackage{array}
\usepackage{enumitem}
\usepackage{caption}
\usepackage{subcaption}
\usepackage{xcolor}
\usepackage{titlesec}
\usepackage[section,below]{placeins}


\usepackage{tikz}
\usetikzlibrary{arrows.meta,positioning,shapes.geometric,fit,backgrounds,calc}
\usepackage{pgfplots}
\pgfplotsset{compat=1.17}

\usepackage[numbers,sort&compress]{natbib}
\usepackage[colorlinks=true,linkcolor=AcadNavy,citecolor=AcadBlue,urlcolor=AcadBlue]{hyperref}

\definecolor{AcadNavy}{HTML}{1B365D}
\definecolor{AcadBlue}{HTML}{2B5B84}
\definecolor{AcadTeal}{HTML}{2A7B76}
\definecolor{AcadSlate}{HTML}{4A5568}
\definecolor{AcadAmber}{HTML}{B7791F}
\definecolor{AcadPlum}{HTML}{6B4685}
\definecolor{AcadGray}{HTML}{718096}
\definecolor{LightRule}{HTML}{CBD5E0}
\definecolor{SubtleBg}{HTML}{F7FAFC}

\titleformat{\section}{\large\bfseries\color{AcadNavy}}{\thesection}{0.75em}{}[\vspace{-3pt}{\color{LightRule}\rule{\textwidth}{0.4pt}}]
\titleformat{\subsection}{\normalsize\bfseries\color{AcadNavy}}{\thesubsection}{0.6em}{}
\titleformat{\subsubsection}{\small\bfseries\itshape\color{AcadSlate}}{\thesubsubsection}{0.5em}{}

\theoremstyle{definition}
\newtheorem{definition}{Definition}[section]
\theoremstyle{plain}
\newtheorem{proposition}{Proposition}[section]
\newtheorem{lemma}{Lemma}[section]
\newtheorem{corollary}{Corollary}[section]
\theoremstyle{remark}
\newtheorem{remark}{Remark}[section]
\newenvironment{intuition}[1][Key Intuition]{%
  \begin{list}{}{\leftmargin=1.4em\rightmargin=0.6em\topsep=4pt\partopsep=0pt\itemsep=0pt}%
  \item[]\textbf{\color{AcadTeal}#1:}\hspace{0.35em}\small\color{AcadSlate}%
}{%
  \end{list}%
}

\newcolumntype{L}[1]{>{\raggedright\arraybackslash}p{#1}}
\newcolumntype{Y}{>{\raggedright\arraybackslash}X}
\newcommand{\thdr}[1]{\textbf{\color{AcadNavy}#1}}
\newcommand{\trackdot}[1]{\leavevmode{\color{#1}\rule[0.08ex]{4.5pt}{4.5pt}}\hspace{4pt}}
\newcommand{\cmark}{\textbf{\color{AcadTeal}Yes}}
\newcommand{\xmark}{{\color{AcadGray}No}}
\newcommand{\pmark}{\textbf{\color{AcadAmber!90!black}Partial}}

\DeclareMathOperator*{\argmax}{arg\,max}

\newcommand{\E}{\mathbb{E}}
\newcommand{\PP}{\mathbb{P}}

\newcommand{\KL}{D_{\mathrm{KL}}}
\newcommand{\Act}{\mathcal{A}}
\newcommand{\Vocab}{\mathcal{V}}
\newcommand{\Feat}{\mathcal{F}}
\newcommand{\Obs}{\mathcal{O}}
\newcommand{\Env}{\mathcal{E}}
\newcommand{\Zspace}{\mathcal{Z}}
\newcommand{\Qspace}{\mathcal{Q}}

\hypersetup{
 pdftitle={Visual Reasoning in Foundation Models: A Unified Decision-Theoretic Framework, Empirical Analysis, and Research Roadmap},
 pdfauthor={Xu Lin, Zhifeng Shen, Weifu Fu, Jinlong Peng, Zixu Wang, Zehai Niu, Yanfei Zhang, Ming Ma, Ruilin Yao, Haoran Xu, Zixiang Wang, Chonghan Liu, Yunhang Shen, Xiawu Zheng, Yong Liu}
}
\begin{document}
\renewcommand{\ttdefault}{lmtt}

\thispagestyle{plain}
\renewcommand{\thefootnote}{\fnsymbol{footnote}}
\begin{center}
  {\color{AcadNavy}\rule{\textwidth}{1.2pt}}\\[7pt]
  {\LARGE\bfseries\color{AcadNavy} Visual Reasoning in Foundation Models:\\[3pt]
  \large A Unified Decision-Theoretic Framework, Empirical Analysis, and Research Roadmap}\\[8pt]
  {\fontsize{10pt}{13pt}\selectfont\bfseries
  Xu Lin$^{1,\dagger}$,\hspace{0.14em}%
  Zhifeng Shen$^{2}$,\hspace{0.14em}%
  Weifu Fu$^{2}$,\hspace{0.14em}%
  Jinlong Peng$^{2}$,\hspace{0.14em}%
  Zixu Wang$^{3,4}$,\hspace{0.14em}%
  Zehai Niu$^{5}$,\hspace{0.14em}%
  Yanfei Zhang$^{6}$,\hspace{0.14em}%
  Ming Ma$^{7}$,\\[2.5pt]
  Ruilin Yao$^{8,9}$,\hspace{0.14em}%
  Haoran Xu$^{10}$,\hspace{0.14em}%
  Zixiang Wang$^{11}$,\hspace{0.14em}%
  Chonghan Liu$^{12}$,\hspace{0.14em}%
  Yunhang Shen$^{13}$,\hspace{0.14em}%
  Xiawu Zheng$^{13}$,\hspace{0.14em}%
  Yong Liu$^{2}$}\\[4.5pt]
  {\footnotesize\color{AcadSlate}
  $^{1}$Renmin University of China \quad
  $^{2}$Tencent \quad
  $^{3}$Shenzhen Institutes of Advanced Technology, Chinese Academy of Sciences\\[1.5pt]
  $^{4}$University of Chinese Academy of Sciences \quad
  $^{5}$Shenzhen University \quad
  $^{6}$Independent Researcher\\[1.5pt]
  $^{7}$Institute of Neuroscience, Chinese Academy of Sciences \quad
  $^{8}$Wuhan University of Technology\\[1.5pt]
  $^{9}$Institute of Automation, Chinese Academy of Sciences \quad
  $^{10}$Zhejiang University \quad
  $^{11}$China University of Mining and Technology\\[1.5pt]
  $^{12}$University of California, Los Angeles \quad
  $^{13}$Xiamen University}\\[6pt]
  {\color{LightRule}\rule{\textwidth}{0.5pt}}
\end{center}
\footnotetext[2]{Project Lead (\href{mailto:islinxu@163.com}{\texttt{islinxu@163.com}}). Appendix~\ref{app:methodology} identifies the data snapshots and sampling materials in the repository referenced in the Abstract.}
\renewcommand{\thefootnote}{\arabic{footnote}}
\setcounter{footnote}{0}

\vspace{2pt}
\begin{center}
{\small\bfseries\color{AcadNavy} Abstract}
\end{center}
\vspace{-5pt}
\begin{list}{}{\leftmargin=0.55cm\rightmargin=0.55cm\topsep=0pt\partopsep=0pt}
\item\relax\small\linespread{1.02}\selectfont
When a model misreads a plot, should it inspect the legend at higher resolution or spend more time reasoning about the curves? The answer depends on which evidence the model has retained and how it uses that evidence. We survey visual reasoning as \emph{compute-constrained active perceptual inference}, a sequence of decisions about what to observe, what to retain, and when to answer. This perspective connects five areas of research across multimodal training, latent reasoning, agentic vision, video understanding, and inference efficiency. We analyze how training signals can favor shortcuts, when latent states lose visual information, what bounded memory can preserve for future queries, and when another reasoning step can reduce accuracy. Our survey draws on 48 selected foundational works, 991 preprints indexed from May to November 2026, and 127 open-source repositories. Across 20 benchmarks, we distinguish tests of text-only performance from comparisons that change the visual evidence while keeping the question fixed. We propose measuring whether predictions respond correctly to changes in visual evidence and comparing methods under matched compute budgets. We close with six testable research questions for 2026--2028 and beyond, including when adaptive allocation of compute outperforms a tuned fixed policy. The corpus and analysis tools are available at \url{https://github.com/isLinXu/awesome-visual-reasoning}.
\end{list}
\vspace{3pt}

{\small\noindent\textbf{\color{AcadNavy}Index Terms:} Visual reasoning, multimodal foundation models, active perceptual inference, reinforcement learning with verifiable rewards, latent chain-of-thought, agentic vision, video understanding, visual token compression.\par}

\input{figures/fig_timeline}

\clearpage
\setcounter{tocdepth}{2}
{\footnotesize\setlength{\parskip}{0pt}\linespread{0.92}\selectfont\tableofcontents}
\clearpage

\input{sections/01_introduction}
\input{sections/02_unified_framework}
\input{sections/03_empirical_landscape}
\input{sections/04_multimodal_foundations}
\input{sections/05_latent_reasoning}
\input{sections/06_agentic_vision}
\input{sections/07_video_reasoning}
\input{sections/08_efficient_reasoning}
\input{sections/09_benchmarks_evaluation}
\input{sections/10_roadmap_conclusion}

\FloatBarrier
\bibliographystyle{plainnat}
\bibliography{references}

\newpage
\appendix
\input{sections/A_methodology}

\end{document}

%% file: figures/fig_timeline.tex
\vspace{3pt}
\noindent\begin{minipage}{\textwidth}
\centering
{%
\hypersetup{linkcolor=AcadNavy,citecolor=AcadBlue,urlcolor=AcadBlue}%
\newcommand{\tlcite}[1]{{\normalfont\sffamily\footnotesize\color{AcadBlue}\cite{#1}}}%
\newcommand{\tlitemL}[6]{
    \node[tlbadge=#3] at (#1-0.25,#2) {#4};%
    \node[#5, anchor=east] at (#1-0.58,#2) {#6};%
}%
\newcommand{\tlitemR}[6]{
    \node[tlbadge=#3] at (#1+0.25,#2) {#4};%
    \node[#5, anchor=west] at (#1+0.58,#2) {#6};%
}%
\vspace*{8pt}\par\nointerlineskip\resizebox{\textwidth}{!}{%
\begin{tikzpicture}[
    every node/.style={font=\sffamily},
    tlbadge/.style={
        circle, fill=#1, draw=#1!30, line width=1.05pt,
        minimum size=0.48cm, inner sep=0pt,
        font=\sffamily\scriptsize\bfseries, text=white, align=center
    },
    tlsys/.style={
        rectangle, rounded corners=2.4pt, fill=AcadAmber!12, draw=AcadAmber!45, line width=0.5pt,
        inner xsep=4.5pt, inner ysep=2.2pt, minimum height=0.52cm,
        font=\sffamily\small\bfseries, text=AcadNavy
    },
    tlbench/.style={
        rectangle, rounded corners=2.4pt, fill=AcadBlue!10, draw=AcadBlue!40, line width=0.5pt,
        inner xsep=4.5pt, inner ysep=2.2pt, minimum height=0.52cm,
        font=\sffamily\small\bfseries, text=AcadNavy
    },
    tlplain/.style={
        rectangle, rounded corners=2.4pt, fill=white, draw=LightRule, line width=0.6pt,
        inner xsep=4.5pt, inner ysep=2.2pt, minimum height=0.52cm,
        font=\sffamily\small\bfseries, text=AcadSlate
    },
    tltime/.style={
        rectangle, rounded corners=2.8pt, fill=#1!12, draw=#1!55, line width=0.95pt,
        inner xsep=7pt, inner ysep=3.0pt, minimum height=0.58cm,
        font=\sffamily\normalsize\bfseries, text=#1
    },
    tltimefill/.style={
        rectangle, rounded corners=2.8pt, fill=#1, draw=#1, line width=0.95pt,
        inner xsep=7.5pt, inner ysep=3.0pt, minimum height=0.58cm,
        font=\sffamily\normalsize\bfseries, text=white
    },
    tlhdr/.style={
        font=\sffamily\footnotesize\bfseries, text=#1, inner sep=0pt
    },
    rmbadge/.style={
        rectangle, rounded corners=1.8pt, fill=#1!12, draw=#1!45, line width=0.55pt,
        font=\sffamily\scriptsize\bfseries, text=#1, inner xsep=5pt, inner ysep=2pt
    },
    rmhdr/.style={
        rectangle, rounded corners=2.5pt, fill=#1, text=white,
        font=\sffamily\normalsize\bfseries, align=center, inner ysep=5pt, inner xsep=5pt
    },
    rmphase/.style={
        rectangle, rounded corners=2.5pt, draw=#1!55, fill=white,
        line width=0.9pt, align=left, inner xsep=7.5pt, inner ysep=6pt, text=AcadNavy
    },
    leader/.style={draw=AcadSlate!85, line width=0.95pt},
    gatearr/.style={-{Stealth[length=2.4mm,width=1.7mm]}, line width=1.15pt, draw=AcadSlate!85}
]

\draw[white, line width=0.2pt] (-0.25, 1.95) rectangle (53.00, -19.50);

\node[font=\sffamily\Huge\bfseries, text=AcadNavy] at (26.38, 0.65)
    {Visual Reasoning in Foundation Models: Evolution \& Condition-Gated Research Roadmap (2023--2028+)};
\node[font=\sffamily\large, text=AcadSlate] at (26.38, -0.25)
    {Active Perceptual Inference Framework $\;\cdot\;$ 48 Foundational Milestones (2023--2025) $+$ 991 Indexed 2026 Preprints $+$ 127 Open-Source Repositories};
\draw[LightRule, line width=0.75pt] (0.50, -0.78) -- (52.25, -0.78);

\filldraw[fill=SubtleBg, draw=LightRule, rounded corners=2.8pt, line width=0.7pt] (18.80, -1.10) rectangle (52.25, -2.68);

\node[tlhdr=AcadNavy, anchor=west] at (19.15, -1.55) {FIVE FRONTS};
\node[tlbadge=AcadNavy] at (22.00, -1.55) {F};
\node[font=\sffamily\footnotesize, text=AcadNavy, anchor=west] at (22.34, -1.55) {Multimodal Foundations (32.4\%)};
\node[tlbadge=AcadPlum] at (28.35, -1.55) {L};
\node[font=\sffamily\footnotesize, text=AcadNavy, anchor=west] at (28.69, -1.55) {Latent Reasoning (7.2\%)};
\node[tlbadge=AcadBlue] at (33.80, -1.55) {A};
\node[font=\sffamily\footnotesize, text=AcadNavy, anchor=west] at (34.14, -1.55) {Agentic Vision (24.1\%)};
\node[tlbadge=AcadAmber] at (39.15, -1.55) {V};
\node[font=\sffamily\footnotesize, text=AcadNavy, anchor=west] at (39.49, -1.55) {Video Reasoning (23.2\%)};
\node[tlbadge=AcadTeal] at (44.60, -1.55) {E};
\node[font=\sffamily\footnotesize, text=AcadNavy, anchor=west] at (44.94, -1.55) {Efficient Reasoning (13.1\%)};

\node[tlhdr=AcadNavy, anchor=west] at (19.15, -2.26) {HIGHLIGHTS};
\node[tlsys, anchor=west] at (21.75, -2.26) {Open-Source / Representative System};
\node[tlbench, anchor=west] at (29.25, -2.26) {Benchmark / Diagnostic / RL Gym};
\node[tlplain, anchor=west] at (35.85, -2.26) {Proprietary / Reference};
\node[font=\sffamily\footnotesize, text=AcadSlate, anchor=west] at (40.55, -2.26)
    {Cutoff: Nov 26, 2026 (\texttt{6f16e81}) $\;\cdot\;$ $\mathcal{J}(\theta;\boldsymbol{\lambda})$ $\;\cdot\;$ OP1--OP6};

\begin{scope}[on background layer]
    \fill[SubtleBg!90, rounded corners=3pt] (19.05, -3.02) rectangle (25.15, -15.60);
    \fill[SubtleBg!90, rounded corners=3pt] (30.95, -3.02) rectangle (37.40, -16.40);
    \fill[SubtleBg!90, rounded corners=3pt] (44.45, -3.02) rectangle (52.35, -16.40);
\end{scope}

\draw[draw=LightRule!60, line width=6.2pt, line cap=round]
    (0.45, -3.45) .. controls (6.70, -3.60) and (12.40, -4.55) .. (15.85, -7.20)
                  .. controls (18.25, -9.15) and (18.10, -14.00) .. (22.70, -15.85)
                  .. controls (28.30, -17.65) and (38.00, -17.95) .. (51.55, -17.95);

\draw[draw=AcadNavy, line width=2.4pt, line cap=round, -{Stealth[length=3.5mm,width=2.4mm]}]
    (0.45, -3.45) .. controls (6.70, -3.60) and (12.40, -4.55) .. (15.85, -7.20)
                  .. controls (18.25, -9.15) and (18.10, -14.00) .. (22.70, -15.85)
                  .. controls (28.30, -17.65) and (38.00, -17.95) .. (52.05, -17.95);

\draw[leader] (2.40, -3.52) -- (2.90, -1.70) -- (3.18, -1.70);
\tlitemR{3.25}{-1.70}{AcadNavy}{F}{tlsys}{LLaVA~\tlcite{liu2023llava} $\cdot$ DINOv2~\tlcite{oquab2024dinov2} $\cdot$ SigLIP~\tlcite{zhai2023siglip}}

\draw[leader] (10.50, -4.60) -- (11.15, -2.02) -- (11.45, -2.02);
\tlitemR{11.52}{-2.02}{AcadNavy}{F}{tlplain}{GPT-4o (1-Pass Frontier)~\tlcite{fu2024blink,wang2024charxiv}}

\draw[leader] (12.40, -5.32) -- (12.88, -3.08) -- (13.14, -3.08);
\tlitemR{13.20}{-3.08}{AcadPlum}{L}{tlsys}{Coconut (Latent CoT)~\tlcite{hao2024coconut}}


\node[tlhdr=AcadNavy, anchor=east] at (4.60, -4.45) {2023 $\cdot$ PERCEPTION \& EVAL};
\draw[LightRule, line width=0.7pt] (0.50, -4.68) -- (4.60, -4.68);
\draw[leader] (5.60, -3.75) -- (4.98, -5.22) -- (4.68, -5.22);

\tlitemL{4.60}{-5.22}{AcadAmber}{V}{tlsys}{Video-ChatGPT~\tlcite{maaz2023videochatgpt}}
\tlitemL{4.60}{-5.98}{AcadNavy}{F}{tlbench}{MathVista~\tlcite{lu2023mathvista}}
\tlitemL{4.60}{-6.74}{AcadNavy}{F}{tlbench}{HallusionBench~\tlcite{guan2024hallusionbench}}
\tlitemL{4.60}{-7.50}{AcadNavy}{F}{tlbench}{MMMU~\tlcite{yue2023mmmu}}
\tlitemL{4.60}{-8.26}{AcadAmber}{V}{tlbench}{MVBench~\tlcite{li2023mvbench}}
\tlitemL{4.60}{-9.02}{AcadBlue}{A}{tlsys}{CogAgent~\tlcite{hong2023cogagent}}
\tlitemL{4.60}{-9.78}{AcadBlue}{A}{tlsys}{V$^*$ Visual Search~\tlcite{wu2024vstar}}

\node[tlhdr=AcadNavy, anchor=east] at (10.35, -5.62) {2024 H1 $\cdot$ GAPS \& PRUNING};
\draw[LightRule, line width=0.7pt] (5.25, -5.85) -- (10.35, -5.85);
\draw[leader] (11.15, -4.85) -- (10.70, -6.40) -- (10.44, -6.40);

\tlitemL{10.35}{-6.40}{AcadNavy}{F}{tlplain}{MM1~\tlcite{mckinzie2024mm1}}
\tlitemL{10.35}{-7.14}{AcadTeal}{E}{tlsys}{FastV~\tlcite{chen2024fastv}}
\tlitemL{10.35}{-7.88}{AcadTeal}{E}{tlsys}{LLaVA-PruMerge~\tlcite{shang2024prumerge}}
\tlitemL{10.35}{-8.62}{AcadBlue}{A}{tlsys}{Chain-of-Spot~\tlcite{liu2024chainofspot}}
\tlitemL{10.35}{-9.36}{AcadAmber}{V}{tlsys}{VideoAgent~\tlcite{fan2024videoagent}}
\tlitemL{10.35}{-10.10}{AcadNavy}{F}{tlbench}{MathVerse~\tlcite{zhang2024mathverse} $\cdot$ MMStar~\tlcite{chen2024mmstar}}
\tlitemL{10.35}{-10.84}{AcadNavy}{F}{tlbench}{BLINK~\tlcite{fu2024blink} $\cdot$ CharXiv~\tlcite{wang2024charxiv}}
\tlitemL{10.35}{-11.58}{AcadBlue}{A}{tlbench}{OSWorld~\tlcite{xie2024osworld}}
\tlitemL{10.35}{-12.32}{AcadAmber}{V}{tlbench}{Video-MME~\tlcite{fu2024videomme}}
\tlitemL{10.35}{-13.06}{AcadPlum}{L}{tlsys}{Visual Sketchpad~\tlcite{hu2024sketchpad}}

\node[tlhdr=AcadNavy, anchor=east] at (16.25, -7.95) {2024 H2--25.01 $\cdot$ HIGH-RES \& R1};
\draw[LightRule, line width=0.7pt] (11.50, -8.18) -- (16.25, -8.18);
\draw[leader] (17.05, -8.35) -- (17.50, -8.72) -- (17.42, -8.72);

\tlitemL{17.35}{-8.72}{AcadAmber}{V}{tlbench}{LongVideoBench~\tlcite{wu2024longvideobench}}
\tlitemL{17.35}{-9.48}{AcadAmber}{V}{tlsys}{LongVILA~\tlcite{chen2024longvila}}
\tlitemL{17.35}{-10.24}{AcadBlue}{A}{tlsys}{OmniParser~\tlcite{lu2024omniparser}}
\tlitemL{17.35}{-11.00}{AcadNavy}{F}{tlbench}{MMMU-Pro~\tlcite{yue2025mmmupro}}
\tlitemL{17.35}{-11.76}{AcadTeal}{E}{tlsys}{SparseVLM~\tlcite{zhang2024sparsevlm} $\cdot$ PyramidDrop~\tlcite{xing2024pyramiddrop}}
\tlitemL{17.35}{-12.52}{AcadBlue}{A}{tlsys}{ShowUI~\tlcite{lin2024showui}}
\tlitemL{17.35}{-13.28}{AcadNavy}{F}{tlsys}{InternVL2.5~\tlcite{chen2024internvl25}}
\tlitemL{17.35}{-14.04}{AcadTeal}{E}{tlsys}{VisionZip~\tlcite{yang2024visionzip} $\cdot$ FastVLM~\tlcite{vasu2024fastvlm}}
\tlitemL{17.35}{-14.80}{AcadPlum}{L}{tlbench}{VSI-Bench~\tlcite{yang2025vsibench}}
\tlitemL{17.35}{-15.56}{AcadNavy}{F}{tlsys}{DeepSeek-R1 (RLVR)~\tlcite{deepseek2025r1}}
\tlitemL{17.35}{-16.32}{AcadBlue}{A}{tlsys}{UI-TARS~\tlcite{qin2025uitars}}

\node[rmhdr=AcadNavy, minimum width=9.90cm, anchor=north west] (AUDHDR) at (0.50, -13.92)
    {{\hypersetup{linkcolor=white}Empirical Corpus \& Ecosystem Audit (Sec.~\ref{sec:empirical})}};
\node[rmphase=AcadNavy, minimum width=9.90cm, text width=9.30cm, font=\sffamily\small, anchor=north] at ([yshift=2pt]AUDHDR.south) {%
    {\bfseries\color{AcadNavy}Audited Corpus:}\; {\color{AcadSlate}1,039 papers (48 milestones + 991 in 2026)}\\[4.0pt]%
    {\bfseries\color{AcadNavy}Velocity:}\; {\color{AcadSlate}$2.03\times$ Jun$\to$Oct ($119\to 242$/mo; $1.55\times$ arXiv-norm.)}\\[4.0pt]%
    {\bfseries\color{AcadNavy}Disciplines:}\; {\color{AcadSlate}$\chi^2 = 254.15$, $V = 0.253$ (\texttt{cs.RO}: 14.1\% L, 8.5\% E)}\\[4.0pt]%
    {\bfseries\color{AcadNavy}Ecosystem:}\; {\color{AcadSlate}127 repos (352.9k stars); $\mathrm{HHI}_{\mathrm{stars}}\,0.551$ vs.\ $0.239$}\\[4.0pt]%
    {\bfseries\color{AcadNavy}Infra Gap:}\; {\color{AcadSlate}Agentic 70.2\% stars vs.\ Latent + Efficient 0.59\%}\par
};


\node[tlhdr=AcadNavy, anchor=west] at (19.30, -3.38) {2025 H1 $\cdot$ RLVR \& ACTIVE VISION};
\draw[LightRule, line width=0.7pt] (19.30, -3.62) -- (24.95, -3.62);
\draw[leader] (20.70, -14.88) -- (21.15, -13.62);

\tlitemR{19.30}{-4.15}{AcadPlum}{L}{tlsys}{MVoT~\tlcite{li2025mvot} $\cdot$ SoftCoT~\tlcite{xu2025softcot}}
\tlitemR{19.30}{-4.85}{AcadNavy}{F}{tlsys}{Qwen2.5-VL~\tlcite{bai2025qwen25vl}}
\tlitemR{19.30}{-5.55}{AcadAmber}{V}{tlsys}{ReKV~\tlcite{di2025rekv}}
\tlitemR{19.30}{-6.25}{AcadNavy}{F}{tlsys}{Visual-RFT~\tlcite{liu2025visualrft}}
\tlitemR{19.30}{-6.95}{AcadTeal}{E}{tlsys}{DivPrune~\tlcite{alvar2025divprune}}
\tlitemR{19.30}{-7.65}{AcadNavy}{F}{tlsys}{Vision-R1~\tlcite{huang2025visionr1}}
\tlitemR{19.30}{-8.35}{AcadNavy}{F}{tlsys}{MM-Eureka~\tlcite{meng2025mmeureka}}
\tlitemR{19.30}{-9.05}{AcadNavy}{F}{tlsys}{R1-Onevision~\tlcite{yang2025r1onevision}}
\tlitemR{19.30}{-9.75}{AcadAmber}{V}{tlsys}{Video-R1~\tlcite{feng2025videor1}}
\tlitemR{19.30}{-10.45}{AcadBlue}{A}{tlsys}{UI-R1~\tlcite{lu2025uir1} $\cdot$ GUI-R1~\tlcite{luo2025guir1}}
\tlitemR{19.30}{-11.15}{AcadBlue}{A}{tlsys}{Agent S2~\tlcite{agashe2025agents2}}
\tlitemR{19.30}{-11.85}{AcadBlue}{A}{tlbench}{ScreenSpot-Pro~\tlcite{li2025screenspotpro}}
\tlitemR{19.30}{-12.55}{AcadNavy}{F}{tlsys}{VL-Rethinker~\tlcite{wang2025vlrethinker}}
\tlitemR{19.30}{-13.25}{AcadBlue}{A}{tlsys}{DeepEyes~\tlcite{zheng2025deepeyes} $\cdot$ Pixel Reas.~\tlcite{su2025pixelreasoner}}

\node[tlhdr=AcadPlum, anchor=west] at (25.40, -3.38) {2025 H2--26.08 $\cdot$ LATENT \& PRUNING};
\draw[LightRule, line width=0.7pt] (25.40, -3.62) -- (30.75, -3.62);
\draw[leader] (26.85, -17.08) -- (27.35, -13.45);

\tlitemR{25.40}{-4.20}{AcadPlum}{L}{tlsys}{MIRAGE~\tlcite{yang2025mirage}}
\tlitemR{25.40}{-5.00}{AcadPlum}{L}{tlsys}{LVR (Latent Visual)~\tlcite{li2025latentvisual}}
\tlitemR{25.40}{-5.80}{AcadAmber}{V}{tlsys}{Video-OPD~\tlcite{li2026videoopd}}
\tlitemR{25.40}{-6.60}{AcadPlum}{L}{tlsys}{DeepLatent~\tlcite{lu2026deeplatent}}
\tlitemR{25.40}{-7.40}{AcadPlum}{L}{tlsys}{CoLT~\tlcite{hu2026colt} $\cdot$ LatentFlow~\tlcite{zou2026latentflow}}
\tlitemR{25.40}{-8.20}{AcadTeal}{E}{tlsys}{RectifyPrune~\tlcite{cho2026rectifyprune}}
\tlitemR{25.40}{-9.00}{AcadPlum}{L}{tlsys}{ProLaViT~\tlcite{li2026prolavit}}
\tlitemR{25.40}{-9.80}{AcadAmber}{V}{tlsys}{EventCoT~\tlcite{song2026eventcot}}
\tlitemR{25.40}{-10.60}{AcadNavy}{F}{tlsys}{ReMo~\tlcite{yoo2026remo}}
\tlitemR{25.40}{-11.40}{AcadNavy}{F}{tlbench}{VBVR-Pro~\tlcite{xu2026vbvrpro}}
\tlitemR{25.40}{-12.20}{AcadPlum}{L}{tlsys}{SwitchLatent~\tlcite{kang2026switchlatent}}
\tlitemR{25.40}{-13.00}{AcadBlue}{A}{tlsys}{UI-Mate~\tlcite{ding2026uimate}}

\node[tlhdr=AcadBlue, anchor=west] at (31.18, -3.38) {2026 SEP--OCT $\cdot$ CREDIT \& RL GYMS};
\draw[LightRule, line width=0.7pt] (31.18, -3.62) -- (37.20, -3.62);
\draw[leader] (33.55, -17.75) -- (33.90, -14.30);

\tlitemR{31.18}{-4.20}{AcadNavy}{F}{tlsys}{DRT~\tlcite{xu2026drt} $\cdot$ Token-Adv~\tlcite{zhang2026tokenadvantage}}
\tlitemR{31.18}{-5.00}{AcadBlue}{A}{tlsys}{HybridCUA~\tlcite{chen2026hybridcua} $\cdot$ MintAct~\tlcite{gao2026mintact}}
\tlitemR{31.18}{-5.80}{AcadBlue}{A}{tlsys}{SCA~\tlcite{yang2026sca} $\cdot$ EchoPath~\tlcite{zhao2026echopath}}
\tlitemR{31.18}{-6.60}{AcadBlue}{A}{tlbench}{cua-speedrun~\tlcite{aggarwal2026cuaspeedrun}}
\tlitemR{31.18}{-7.40}{AcadAmber}{V}{tlsys}{CueKFS~\tlcite{kang2026cuekfs} $\cdot$ VideoScout~\tlcite{xu2026videoscout}}
\tlitemR{31.18}{-8.20}{AcadTeal}{E}{tlsys}{VPRune~\tlcite{lv2026vprune} $\cdot$ SinkPruner~\tlcite{li2026sinkpruner}}
\tlitemR{31.18}{-9.00}{AcadNavy}{F}{tlsys}{VC-OPD~\tlcite{feng2026vcopd}}
\tlitemR{31.18}{-9.80}{AcadNavy}{F}{tlsys}{Ablated Negatives~\tlcite{liu2026ablatednegatives}}
\tlitemR{31.18}{-10.60}{AcadPlum}{L}{tlsys}{MoLE~\tlcite{liu2026mole} $\cdot$ Oddin~\tlcite{ko2026oddin} $\cdot$ CALR~\tlcite{wei2026calr}}
\tlitemR{31.18}{-11.40}{AcadBlue}{A}{tlbench}{MAI-Gym~\tlcite{tong2026maigym} $\cdot$ DeskForge~\tlcite{gurbuz2026deskforge}}
\tlitemR{31.18}{-12.20}{AcadBlue}{A}{tlsys}{VeriCUA~\tlcite{wang2026vericua}}
\tlitemR{31.18}{-13.00}{AcadAmber}{V}{tlsys}{EC-RAG~\tlcite{qin2026ecrag} $\cdot$ RACER~\tlcite{huang2026racer}}
\tlitemR{31.18}{-13.80}{AcadTeal}{E}{tlsys}{OVAL~\tlcite{shahbazi2026oval} $\cdot$ FastVLA~\tlcite{xu2026fastvla}}

\node[tlhdr=AcadTeal, anchor=west] at (37.65, -3.38) {2026 NOV $\cdot$ CONVERGENCE WAVE};
\draw[LightRule, line width=0.7pt] (37.65, -3.62) -- (44.20, -3.62);
\draw[leader] (40.55, -17.95) -- (40.55, -14.30);

\tlitemR{37.65}{-4.20}{AcadNavy}{F}{tlsys}{MIRA~\tlcite{yin2026mira} $\cdot$ ViCARD~\tlcite{huang2026vicard} $\cdot$ RAVEC~\tlcite{yang2026ravec}}
\tlitemR{37.65}{-5.00}{AcadNavy}{F}{tlsys}{RelPRM~\tlcite{zhang2026relprm} $\cdot$ HumblePRM~\tlcite{reddy2026humbleprm}}
\tlitemR{37.65}{-5.80}{AcadNavy}{F}{tlsys}{VAPOR~\tlcite{su2026vapor} $\cdot$ TIGER~\tlcite{lau2026tiger}}
\tlitemR{37.65}{-6.60}{AcadPlum}{L}{tlsys}{LaST0.5~\tlcite{zhang2026last05} $\cdot$ loopxDINO~\tlcite{an2026loopxdino}}
\tlitemR{37.65}{-7.40}{AcadBlue}{A}{tlsys}{Tool-to-Self~\tlcite{cui2026tooltoself} $\cdot$ RISE~\tlcite{liu2026rise}}
\tlitemR{37.65}{-8.20}{AcadBlue}{A}{tlsys}{EVA~\tlcite{lei2026eva} $\cdot$ PyraFault~\tlcite{wang2026trustzoom}}
\tlitemR{37.65}{-9.00}{AcadBlue}{A}{tlsys}{NightWatch~\tlcite{su2026nightwatch}}
\tlitemR{37.65}{-9.80}{AcadAmber}{V}{tlsys}{LoopSeek~\tlcite{wang2026loopseek} $\cdot$ VideoJSON~\tlcite{guo2026videojson}}
\tlitemR{37.65}{-10.60}{AcadAmber}{V}{tlsys}{VMSA~\tlcite{choi2026vmsa} $\cdot$ VideoGym~\tlcite{wang2026videogym}}
\tlitemR{37.65}{-11.40}{AcadAmber}{V}{tlbench}{GRAPE-Bench~\tlcite{zhang2026grapebench}}
\tlitemR{37.65}{-12.20}{AcadTeal}{E}{tlsys}{CAPruner~\tlcite{zheng2026causalprune} $\cdot$ FP-Prune~\tlcite{zhao2026fpprune}}
\tlitemR{37.65}{-13.00}{AcadTeal}{E}{tlsys}{APS-VLA~\tlcite{xing2026apsvla} $\cdot$ LoopZip~\tlcite{huang2026loopzip}}
\tlitemR{37.65}{-13.80}{AcadTeal}{E}{tlsys}{ThinkWise~\tlcite{zhou2026thinkwise} $\cdot$ $R^2$~\tlcite{zhao2026r2redundant}}

\node[tlhdr=AcadNavy, anchor=west] at (44.68, -3.38) {2026--2028+ $\cdot$ CONDITION-GATED ROADMAP};
\draw[LightRule, line width=0.7pt] (44.68, -3.62) -- (52.18, -3.62);

\node[rmbadge=AcadNavy] (HB1) at (48.43, -4.02) {HORIZON I $\;\cdot\;$ 2026--2027};
\node[rmhdr=AcadNavy, minimum width=7.50cm, anchor=north] (HH1) at ([yshift=-2.5pt]HB1.south)
    {Grounding \& Measurement Rigor};
\node[rmphase=AcadNavy, minimum width=7.50cm, text width=7.02cm, font=\sffamily\scriptsize, anchor=north] (HP1) at ([yshift=2pt]HH1.south) {%
    {\bfseries\color{AcadNavy}1.\ Grounded Credit:}\; {\color{AcadSlate}Module RLVR \& $\Delta_{\mathrm{vis}}$ \;[\textbf{OP1}]}\\[3.8pt]%
    {\bfseries\color{AcadNavy}2.\ Latent Auditing:}\; {\color{AcadSlate}Causal-swap \& ablation \;[\textbf{OP2}]}\\[3.8pt]%
    {\bfseries\color{AcadNavy}3.\ Agentic Safety:}\; {\color{AcadSlate}Stale-UI \& inj.\ defense \;[\textbf{OP5}]}\\[3.8pt]%
    {\bfseries\color{AcadNavy}4.\ Pareto Ledger:}\; {\color{AcadSlate}Acc--tok--P95--VRAM reporting}\par
};

\node[rmbadge=AcadBlue, anchor=north] (HB2) at ([yshift=-0.72cm]HP1.south) {HORIZON II $\;\cdot\;$ 2027--2028};
\draw[gatearr] (HP1.south) -- (HB2.north)
    node[midway, right=6pt, rectangle, rounded corners=1.8pt, fill=SubtleBg, draw=LightRule,
         line width=0.5pt, font=\sffamily\scriptsize\itshape, text=AcadSlate, inner xsep=4pt, inner ysep=1.5pt]
         {Gate: $\Delta_{\mathrm{vis}}$ \& Compute Ledger};
\node[rmhdr=AcadBlue, minimum width=7.50cm, anchor=north] (HH2) at ([yshift=-2.5pt]HB2.south)
    {Architectural \& Ecosystem Unification};
\node[rmphase=AcadBlue, minimum width=7.50cm, text width=7.02cm, font=\sffamily\scriptsize, anchor=north] (HP2) at ([yshift=2pt]HH2.south) {%
    {\bfseries\color{AcadBlue}1.\ Bimodal Routing:}\; {\color{AcadSlate}Latent $\leftrightarrow$ text CoT gating}\\[3.8pt]%
    {\bfseries\color{AcadBlue}2.\ Tool Distillation:}\; {\color{AcadSlate}Internalize crop/zoom skills}\\[3.8pt]%
    {\bfseries\color{AcadBlue}3.\ Dual-Sys Video:}\; {\color{AcadSlate}Sys-1 index + recall \;[\textbf{OP3}]}\\[3.8pt]%
    {\bfseries\color{AcadBlue}4.\ Open Parity:}\; {\color{AcadSlate}Engine pruning \& suites \;[\textbf{OP6}]}\par
};

\node[rmbadge=AcadTeal, anchor=north] (HB3) at ([yshift=-0.72cm]HP2.south) {HORIZON III $\;\cdot\;$ 2028+};
\draw[gatearr] (HP2.south) -- (HB3.north)
    node[midway, right=6pt, rectangle, rounded corners=1.8pt, fill=SubtleBg, draw=LightRule,
         line width=0.5pt, font=\sffamily\scriptsize\itshape, text=AcadSlate, inner xsep=4pt, inner ysep=1.5pt]
         {Gate: Unification $>$ Overhead};
\node[rmhdr=AcadTeal, minimum width=7.50cm, anchor=north] (HH3) at ([yshift=-2.5pt]HB3.south)
    {Compute-Optimal Autonomy};
\node[rmphase=AcadTeal, minimum width=7.50cm, text width=7.02cm, font=\sffamily\scriptsize, anchor=north] (HP3) at ([yshift=2pt]HH3.south) {%
    {\bfseries\color{AcadTeal}1.\ Embodied VLAs:}\; {\color{AcadSlate}Closed-loop world--action control}\\[3.8pt]%
    {\bfseries\color{AcadTeal}2.\ Lifelong Memory:}\; {\color{AcadSlate}Active + 24h+ archive \;[\textbf{OP3}]}\\[3.8pt]%
    {\bfseries\color{AcadTeal}3.\ Joint Scaling:}\; {\color{AcadSlate}Adaptive $(B_{\mathrm{vis}},T,K,N)$ \;[\textbf{OP4}]}\\[3.8pt]%
    {\bfseries\color{AcadTeal}4.\ Self-Verification:}\; {\color{AcadSlate}Calibrated abstention \;[\textbf{OP5}]}\par
};

\draw[leader] (48.43, -17.95) -- ([yshift=-0.14cm]HP3.south);

\node[tltime=AcadNavy]     at (2.85, -3.55)  {2023};
\node[tltime=AcadNavy]     at (8.90, -4.22)  {2024 H1};
\node[tltime=AcadNavy]     at (13.80, -5.85) {2024 H2};
\node[tltime=AcadNavy]     at (18.02, -10.65){2025.01};
\node[tltime=AcadNavy]     at (20.90, -14.95){2025 H1};
\node[tltime=AcadPlum]     at (26.95, -17.12){2025 H2--26.08};
\node[tltime=AcadBlue]     at (33.75, -17.75){2026 Sep--Oct};
\node[tltime=AcadTeal]     at (40.55, -17.95){2026 Nov};
\node[tltimefill=AcadNavy] at (48.43, -17.95){2027--2028+};

\end{tikzpicture}%
}%
}%
{\captionsetup{font=footnotesize, skip=4pt}%

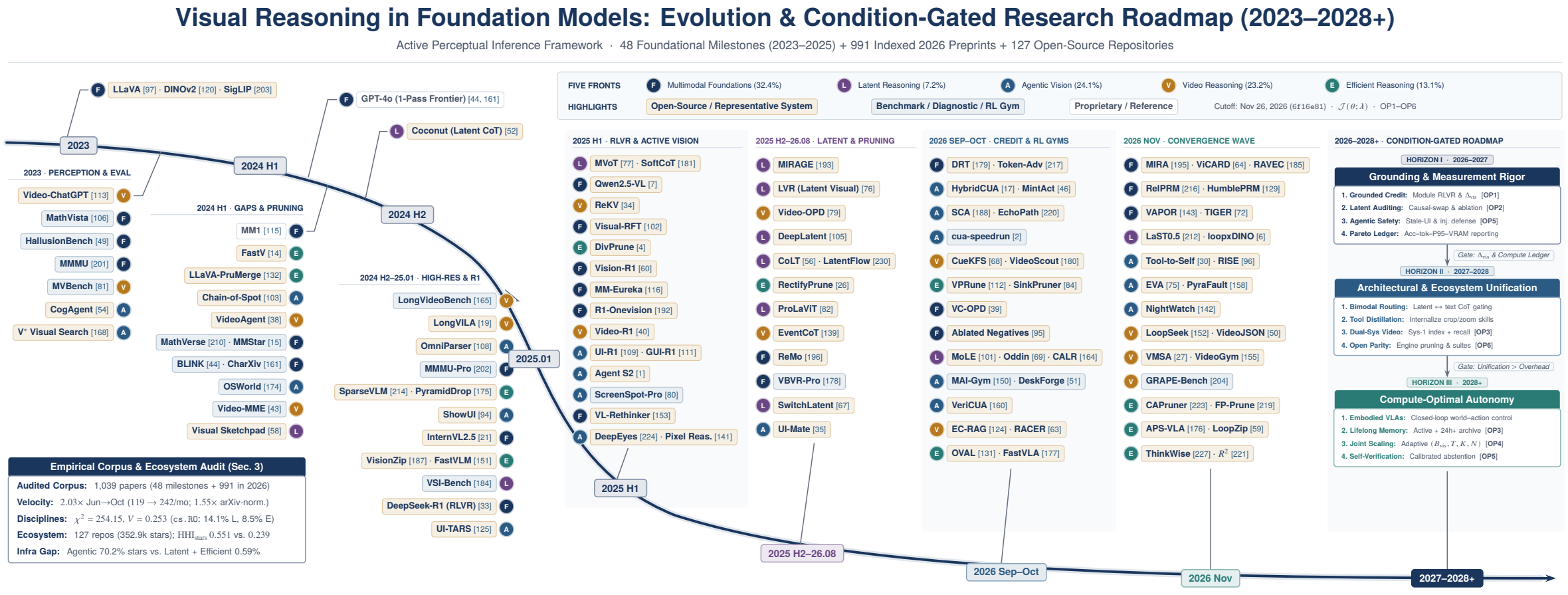
\captionof{figure}{Evolution timeline and condition-gated research roadmap of Visual Reasoning in Foundation Models (2023--2028+), tracking representative milestones, benchmarks, and 2026 frontier preprints across the five composable research fronts of Definition~\ref{def:pomdp} (\textbf{F}: Multimodal Foundations; \textbf{L}: Latent Visual Reasoning; \textbf{A}: Agentic Vision; \textbf{V}: Video Reasoning; \textbf{E}: Efficient Reasoning), anchored to the empirical audit of Section~\ref{sec:empirical} and open problems \textbf{OP1--OP6} (Table~\ref{tab:open_problems}).}%
\label{fig:timeline}}
\end{minipage}

%% file: sections/01_introduction.tex
\section[Introduction]{Introduction}
\label{sec:intro}

Consider a model asked which of two curves rises faster after a marked event. It may give the wrong answer because the legend became illegible during resizing, because it associated a label with the wrong curve, or because it compared heights instead of slopes. A higher-resolution crop could help in the first case. In the last, the model may already have all the visual evidence it needs. How can we tell which intervention is worth its cost?

Over the past decade, computer vision has progressed from task-specific supervised networks to large-scale vision and multimodal foundation models---spanning contrastive and self-supervised visual encoders (\textsc{CLIP}~\cite{radford2021clip}, \textsc{SigLIP}~\cite{zhai2023siglip}, \textsc{DINOv2}~\cite{oquab2024dinov2}) and open-ended Multimodal Large Language Models (MLLMs; \textsc{LLaVA}~\cite{liu2023llava}, \textsc{MM1}~\cite{mckinzie2024mm1}, \textsc{InternVL2.5}~\cite{chen2024internvl25}, \textsc{Qwen2.5-VL}~\cite{bai2025qwen25vl}). In a common inference setup, a model encodes the image $X$ once and generates an answer to the query $q$ autoregressively. We call this \emph{single-pass perception}. The decoder can revisit the resulting tokens over many steps, but it cannot recover discarded detail by inspecting the original image again unless the system provides a way to do so.

\subsection[From Single-Pass Perception to Deliberate Reasoning]{From Single-Pass Perception to Deliberate Visual Reasoning}
Benchmarks probe different parts of this problem, from visual discrimination (\textsc{BLINK}~\cite{fu2024blink}) to reasoning over charts and diagrams (\textsc{CharXiv}, \textsc{MathVista}, and \textsc{MMMU}~\cite{wang2024charxiv,lu2023mathvista,yue2023mmmu}). For instance, \textsc{GPT-4o} (as of 2024) reaches only $60.0\%$ on \textsc{BLINK} (vs.\ $95.7\%$ human accuracy)~\cite{fu2024blink} and $47.1\%$ on \textsc{CharXiv} reasoning~\cite{wang2024charxiv}, while the \textsc{Qwen2.5-VL} report gives the 72B model $87.4\%$ on descriptive questions and $49.7\%$ on reasoning questions in \textsc{CharXiv}~\cite{bai2025qwen25vl}.

One failure mode is reliance on linguistic priors~\cite{chen2024mmstar,guan2024hallusionbench,liu2026ablatednegatives,bi2026persistence}. Consider a distribution of images $X$ for which the same question $q$ admits different correct answers $y^*$. We can compare how much the prediction $\hat{y}$ and the reference answer each depend on the image using conditional mutual information. A possible warning sign is
\begin{equation}
\label{eq:grounding_deficit}
    I(\hat{y};\, X \mid q) \;\ll\; I(y^*;\, X \mid q),
\end{equation}
where $\ll$ denotes a qualitative gap. Such a gap can also arise from lossy encoding or prediction noise. Conversely, predictions may depend strongly on irrelevant image features. Section~\ref{sec:benchmarks} therefore pairs edits that change the correct answer with controls that preserve it.

\begin{intuition}[A paired chart test]
Keep the question and curves fixed. Swapping the two legend labels should reverse the answer to a question about which named series rises faster. Moving the legend into an empty margin should leave the answer unchanged. A model that always names the same series can pass the second test while failing the first.
\end{intuition}

We use \emph{deliberate visual reasoning} to describe how a system acquires, retains, transforms, and checks evidence under a finite budget. Process supervision~\cite{lightman2024verify} and reinforcement learning with verifiable rewards (RLVR)~\cite{lambert2024tulu3,deepseek2025r1} offer ways to train these decisions. Figure~\ref{fig:timeline} places these developments alongside our proposed research directions.

\subsection{Five Design Questions}
The five stages below organize the discussion. A single system can combine methods from several stages in any order.
\begin{enumerate}[leftmargin=1.6em, itemsep=2pt]
    \item \textbf{Grounding.} Does the encoder preserve the relevant detail, and does training reward the model for using it?
    \item \textbf{Latent reasoning.} Which spatial relationships should the model represent in continuous states, and how can we test whether those states influence its answer?
    \item \textbf{Agentic vision.} When should the model request a closer view, call a tool, or interact with its environment?
    \item \textbf{Video reasoning.} What should a streaming system retain before it knows which events a future question will concern?
    \item \textbf{Efficiency.} Given a latency and memory budget, when should the system spend more on perception, continue reasoning, or stop?
\end{enumerate}

\begin{table}[!htb]
\centering
\caption{Positioning of this research roadmap relative to representative recent overviews across visual and multimodal reasoning (2025--2026). ``5-Front'' denotes unified coverage of RLVR Foundations, Latent Reasoning, Agentic Vision, Long Video, and Efficiency.}
\label{tab:roadmap_comparison}
\footnotesize
\setlength{\tabcolsep}{4pt}
\renewcommand{\arraystretch}{1.12}
\begin{tabularx}{\textwidth}{L{3.55cm} c c c c c Y}
\toprule
\thdr{Work / Scope} & \thdr{5-Front} & \thdr{Unified Obj.} & \thdr{Formal Analysis} & \thdr{Corpus Audit} & \thdr{Compute Ledger} & \thdr{Primary Focus} \\
\midrule
Multimodal reasoning models~\cite{li2025prtp} & \pmark & \xmark & \xmark & \xmark & \xmark & Four-stage progression of multimodal reasoning models \\
Thinking with images~\cite{su2025thinkingwithimages} & \pmark & \xmark & \xmark & \xmark & \xmark & Thinking with images: tools, sketches \& mental imagery \\
Latent chain-of-thought~\cite{qiu2026latenttaxonomy} & \xmark & \xmark & \pmark & \xmark & \xmark & Continuous latent CoT taxonomy \& faithfulness \\
GUI / OS agent reviews~\cite{nguyen2025guisurvey,hu2025osagents} & \xmark & \xmark & \xmark & \xmark & \pmark & Deep vertical reviews of GUI / computer-use agents \\
\midrule
\textbf{\color{AcadNavy}This Roadmap (2026)} & \cmark & \cmark & \cmark & \cmark & \cmark & Coupled active perceptual inference, 1,039-paper + 127-repo audit, 3D compute allocation \& 2026--2028+ roadmap \\
\bottomrule
\end{tabularx}
\end{table}

\subsection{Positioning and Core Contributions}
Prior literature overviews provide valuable depth on individual threads---for example, \citet{li2025prtp} trace a four-stage progression of multimodal reasoning models, \citet{su2025thinkingwithimages} systematize image-centric visual thinking across external tools and internal imagery, and \citet{qiu2026latenttaxonomy} establish a taxonomy for continuous latent chain-of-thought reasoning, while dedicated vertical reviews examine GUI/OS agents~\cite{nguyen2025guisurvey,hu2025osagents}, video LLMs, or token pruning in isolation. As summarized in Table~\ref{tab:roadmap_comparison}, we connect these areas by asking how a system should allocate its next unit of computation. We make four contributions.
\begin{itemize}[leftmargin=1.5em, itemsep=2pt]
    \item \textbf{A common decision problem.} Section~\ref{sec:framework} develops a rate--distortion--computation objective and applies it to two examples, reading a dense chart and reconstructing the order of events in a two-hour video.
    \item \textbf{A corpus audit.} Section~\ref{sec:empirical} separates 48 selected foundational papers from 991 systematically indexed preprints and compares publication shares with attention to 127 repositories. To identify ambiguous cases, we compare keyword assignments with AI suggestions for a stratified sample of 100 papers (Appendix~\ref{app:methodology}).
    \item \textbf{A synthesis of methods and failure modes.} Sections~\ref{sec:multimodal}--\ref{sec:efficient} compare the five research areas. We derive conditional results on reward attribution, latent feedback, video compression, and one-step stopping, and examine when acquiring new evidence can improve expected utility.
    \item \textbf{An evaluation protocol and research agenda.} Section~\ref{sec:benchmarks} examines 20 benchmarks. Section~\ref{sec:roadmap} translates gaps in their coverage into six research questions and proposes criteria for evaluating progress across three time horizons.
\end{itemize}

%% file: sections/02_unified_framework.tex
\section[Unified Framework]{A Unified Decision-Theoretic Framework for Visual Reasoning}
\label{sec:framework}

A chart reader can spend its remaining time inspecting a legend or comparing two curves. A video model faces a similar choice between retrieving an earlier clip and reasoning over the clips already in memory. Both decisions depend on what the system has observed, what it has retained, and what it can still afford to do. We build on active perception and active vision~\cite{bajcsy1988active,aloimonos1988active} to describe these choices. We use \emph{active perceptual inference} for sequential decisions under a task reward and explicit resource costs, distinct from the free-energy formulation of active inference~\cite{friston2015active}.

\subsection{What can the system do next?}
\begin{intuition}[The distinction between looking and thinking]
A model can reread the tokens representing a chart without seeing any new pixels. Requesting a high-resolution crop instead gives the encoder access to the source image again. These operations can have similar latency but different effects on the answer. We distinguish them even when a single network performs both.
\end{intuition}

\begin{definition}[Active visual reasoning process]
\label{def:pomdp}
Let $\Obs$ denote a visual source, $q\in\Qspace$ a query, and $y^*$ the reference answer or task verifier. Write $s_t$ for the potentially hidden environment state and $z_t$ for the system's internal state, including any accessible memory and remaining budget. At $t=1$ a mandatory read $a_1=a_{\mathrm{init}}$ supplies the initial view $o_1$ of $\Obs$. Initialize $z_0$ with the available resources. At each subsequent decision the policy can think, request an external action from $\Act_{\mathrm{ext}}$, or stop. Let $\Act=\Act_{\mathrm{ext}}\cup\{a_{\mathrm{think}},a_{\mathrm{stop}}\}$ and force termination at a finite step limit. Define $T$ as the number of completed updates, so $a_{T+1}=a_{\mathrm{stop}}$. With parameters $\theta=(\theta_{\mathrm{vis}},\theta_{\mathrm{pol}},\theta_{\mathrm{dec}})$, the process is
\begin{align}
 a_t &\sim \pi_{\theta_{\mathrm{pol}}}(\cdot\mid z_{t-1},q),
   && 2\le t\le T+1, \label{eq:pomdp_act}\\
 (s_t,o_t)&\sim\Env(\cdot\mid s_{t-1},a_t),\quad
 \tilde{o}_t=\Phi_{\theta_{\mathrm{vis}}}(o_t;z_{t-1},q),
   && 1\le t\le T, \label{eq:pomdp_comp}\\
 z_t&=f_{\theta_{\mathrm{dec}}}(z_{t-1},a_t,\tilde{o}_t,q)\in\Zspace,
   && 1\le t\le T, \label{eq:pomdp_state}\\
 \hat y&\sim p_{\theta_{\mathrm{dec}}}(\cdot\mid z_T,q).
   && \label{eq:pomdp_out}
\end{align}
The observation kernel $\Env$ can return a crop of a fixed image or update a live interface. On a think step, $o_t=\tilde o_t=\varnothing$ and the encoder is skipped. On a visual read, $\Phi_{\theta_{\mathrm{vis}}}$ applies an encoder $\phi_{\theta_{\mathrm{vis}}}$ followed by compression $\mathcal C$ conditioned on the state and query. Stopping triggers only the answer head. A passive model reads once and can take multiple internal steps. For streaming video before a query arrives, replace $q$ by an empty prompt during ingestion. The trajectory $\xi$ records the actions, observations, states, and final answer.
\end{definition}

\begin{definition}[Rate, distortion, and computation]
\label{def:unified_obj}
We measure distortion by task loss (e.g., $1-R_{\mathrm{out}}$ for binary success) and use retained tokens or stored bits as operational measures of rate. Token count alone does not specify an information rate. For nonnegative prices $\boldsymbol{\lambda}=(\lambda_{\mathrm{in}},\lambda_{\mathrm{think}},\lambda_{\mathrm{act}})$, we evaluate a policy by
\begin{equation}
\label{eq:unified_obj}
\begin{aligned}
    \mathcal{J}(\theta;\, \boldsymbol{\lambda})
    &\;=\; \E_{\xi \sim p_\theta}\Biggl[
        \underbrace{R_{\mathrm{out}}(\hat{y}, y^*)}_{\text{Outcome Verifiability}}
        \;+\; \sum_{t=1}^{T} \underbrace{R_{\mathrm{vis}}(z_t, o_t)}_{\text{Perceptual Grounding}} \\
    &\qquad\quad -\; \lambda_{\mathrm{in}} \underbrace{C_{\mathrm{enc}}(\tilde{o}_{1:T})}_{\text{Visual Token Cost}}
        \;-\; \lambda_{\mathrm{think}} \underbrace{C_{\mathrm{delib}}(z_{1:T})}_{\text{Deliberation Cost}}
        \;-\; \lambda_{\mathrm{act}} \underbrace{C_{\mathrm{act}}(a_{1:T})}_{\text{Action Latency}}
    \Biggr].
\end{aligned}
\end{equation}
\end{definition}

The expectation averages over tasks, environment responses, and policy randomness. Charge initial encoding to $C_{\mathrm{enc}}$, internal updates and final decoding to $C_{\mathrm{delib}}$, and external calls to $C_{\mathrm{act}}$. Count each operation once. Prices convert these costs into reward units. They can arise as multipliers for three expected-cost constraints. A single latency constraint instead has one multiplier when all costs are in seconds. Neither interpretation guarantees a deadline on each request. For a hard budget, restrict the available actions and reserve time for answering, as in the budgeted comparison in Section~\ref{sec:efficient}.

\begin{remark}[What counts as visual grounding?]
\label{rem:rvis_surrogate}
$R_{\mathrm{vis}}(z_t,o_t)$ denotes optional supervision for a checkable claim about the observation, such as matching a legend label to its line style. Give no credit for empty observations or repeated claims and bound the total credit per task to avoid rewarding longer traces. When no step labels exist, one can set $R_{\mathrm{vis}}=0$ and evaluate grounding separately. A log ratio comparing the same trace under two images measures sensitivity to that particular intervention. Conditional pointwise mutual information would instead compare $p(z_t\mid o_t,q)$ with $p(z_t\mid q)$. Neither quantity alone verifies that the label was read correctly.
\end{remark}

\input{figures/fig_architecture}

\subsection{Composable Design Dimensions Across Five Research Fronts}
The five research fronts address different decisions in the same process (Figures~\ref{fig:architecture} and~\ref{fig:comp_graph}). Training determines which behavior receives credit. The state representation determines what can pass between steps. The action set determines which new observations are available. Temporal memory determines what survives until a query arrives. The resource budget constrains all four choices. For example, video agents such as \textsc{LoopSeek}~\cite{wang2026loopseek} and \textsc{VideoGym}~\cite{wang2026videogym} connect training, retrieval, and temporal evidence. Work on robotic policies and inference efficiency~\cite{zhang2026last05,xing2026apsvla} raises a related question about how much internal computation fits within a control cycle. Table~\ref{tab:theoretical_unification} identifies the variable each approach changes. Table~\ref{tab:operationalization} gives observable measures, and Table~\ref{tab:notation} collects the notation.

\input{figures/fig_computational_graph}

\begin{table}[!htb]
\centering
\caption{Composable design dimensions of visual reasoning under Definitions~\ref{def:pomdp}--\ref{def:unified_obj}. Real systems combine multiple rows (e.g., RL-trained video retrieval agents compose Rows~1, 3, and~4; real-time robotic VLAs compose Rows~2 and~5). Color swatches match Figures~\ref{fig:timeline}--\ref{fig:ecosystem_metrics}.}
\label{tab:theoretical_unification}
\footnotesize
\setlength{\tabcolsep}{4.5pt}
\renewcommand{\arraystretch}{1.14}
\begin{tabularx}{\textwidth}{L{2.65cm} L{2.35cm} L{2.65cm} L{2.95cm} Y}
\toprule
\thdr{Research Front} & \thdr{Primary Axis in $\mathcal{J}(\theta; \boldsymbol{\lambda})$} & \thdr{Active Operator / Space} & \thdr{Core Structural Tension} & \thdr{Characteristic Failure Mode} \\
\midrule
\trackdot{AcadNavy}Multimodal Foundations & Credit assignment ($R_{\mathrm{out}}, R_{\mathrm{vis}}$) & Policy updates across $(\theta_{\mathrm{vis}}, \theta_{\mathrm{dec}})$ & Sparse verifiable reward vs.\ step-level perceptual truth & Shortcut equilibrium (Proposition~\ref{prop:rlvr}) \\
\addlinespace[2pt]
\trackdot{AcadPlum}Latent Visual Reasoning & State geometry ($\Zspace$) & $\Zspace = \mathbb{R}^d \cup \Feat$ & Continuous spatial bandwidth vs.\ auditability & Bandwidth--collapse trade-off (Proposition~\ref{prop:latent_dilemma}) \\
\addlinespace[2pt]
\trackdot{AcadBlue}Agentic Vision & External policy ($\pi_{\theta_{\mathrm{pol}}}, \Act$) & $\Act_{\mathrm{ext}}$ & Value of information vs.\ turn latency & Stale UI state, redundant tools, prompt injection \\
\addlinespace[2pt]
\trackdot{AcadAmber}Video Reasoning & Temporal stream ($\Obs = V_{1:L}$) & Bounded memory $H(M_L) \le B_{\mathrm{mem}}$ & Query-agnostic compression vs.\ retrospective recall & Temporal entropy floor (Proposition~\ref{prop:video_dpi}) \\
\addlinespace[2pt]
\trackdot{AcadTeal}Efficient Reasoning & Compute prices ($\lambda_{\mathrm{in}}, \lambda_{\mathrm{think}}$) & Compression $\Phi_{\theta_{\mathrm{vis}}}$, stopping step $T^*$ & Token reduction vs.\ fine-grained detail fidelity & OCR/chart cliff; cognitive overthinking (Lemma~\ref{lem:overthinking}) \\
\bottomrule
\end{tabularx}
\end{table}

\begin{remark}[Coupling Across Design Axes, Epistemic Tiers, and Scope of the Stylized Formalism]
\label{rem:scope_formalism}
A smaller visual representation can reduce prefill time yet increase total latency if it forces a second read. This prediction is testable by measuring retries alongside latency. The formal results below have narrower scope. Proposition~\ref{prop:rlvr} concerns gradient attribution under a specified update, Proposition~\ref{prop:latent_dilemma} studies feedback capacity and stationary configurations, Proposition~\ref{prop:video_dpi} bounds retrospective recall under a memory constraint, and Lemma~\ref{lem:overthinking} compares adjacent stopping depths. None determines which policy wins on a new workload.
\end{remark}

\begin{table}[!htb]
\centering
\caption{Operationalizing Equation~\eqref{eq:unified_obj}: mapping theoretical terms to measurable proxies and tracing mechanism--benefit--side-effect--evidence chains across the five research fronts. Proxies capture distinct empirical facets and are neither equivalent to the theoretical quantities nor meant to be collapsed into a single scalar score.}
\label{tab:operationalization}
\footnotesize
\setlength{\tabcolsep}{3.8pt}
\renewcommand{\arraystretch}{1.12}
\begin{tabularx}{\textwidth}{L{2.35cm} L{2.45cm} L{2.65cm} L{3.10cm} Y}
\toprule
\thdr{Mechanism (Term)} & \thdr{Measurable Proxy} & \thdr{Intended Gain} & \thdr{Cross-Axis Cost / Side Effect} & \thdr{Required Evidence} \\
\midrule
Counterfactual RLVR / PRM ($R_{\mathrm{vis}}$) & Paired correctness, ablation gap, step-error recall & Reduces linguistic shortcut reliance & Edit-artifact overfitting; synthesis/verifier cost; alignment tax & Generalization to held-out edit types \& general-VQA retention \\
\addlinespace[2pt]
Continuous Latent States ($C_{\mathrm{delib}}, \Zspace$) & Latent-step count, decode wall-clock, causal swap drop & Relieves text feedback bottleneck \& decode latency & Representation collapse risk; reduced human auditability & Compute-matched random-state replacement \& image-swap tests \\
\addlinespace[2pt]
Active Zoom / GUI Actions ($C_{\mathrm{act}}, \Act$) & Tool/UI round-trips, environment wait \& retry latency & Recovers fine detail or live state feedback & Multi-turn latency; local context loss; stale UI \& prompt injection & Same-backbone, same-budget comparison vs.\ passive high-res \\
\addlinespace[2pt]
Event Indexing \& Recall ($H(M_L), B_{\mathrm{mem}}$) & Index size, archive storage, retrieval recall, query P95 & Enables retrospective recall over long streams & Indexing misses; external archive storage; multi-turn query cost & Separate index recall, oracle-evidence reasoning \& end-to-end cost \\
\addlinespace[2pt]
Visual Token Pruning ($C_{\mathrm{enc}}, \Phi_{\theta_{\mathrm{vis}}}$) & Retained visual tokens, prefill ms, peak KV VRAM & Cuts prefill FLOPs and KV-cache traffic & Fine-print/chart loss; can trigger retries raising $C_{\mathrm{act}}$ \& net latency & End-to-end latency/VRAM curves \& dense-OCR stress tests \\
\bottomrule
\end{tabularx}
\end{table}

\begin{table}[!htb]
\centering
\caption{Summary of unified mathematical notation used throughout Sections~\ref{sec:intro}--\ref{sec:roadmap} and Appendix~\ref{app:methodology}.}
\label{tab:notation}
\footnotesize
\setlength{\tabcolsep}{4.5pt}
\renewcommand{\arraystretch}{1.12}
\begin{tabularx}{\textwidth}{L{2.60cm} Y L{2.80cm} Y}
\toprule
\thdr{Symbol} & \thdr{Definition} & \thdr{Symbol} & \thdr{Definition} \\
\midrule
$X,\; \tilde{X}$ & Static image and counterfactual/ablated image & $I(\cdot;\cdot \mid \cdot),\; H(\cdot)$ & Conditional Shannon mutual info.\ and entropy \\
$\Obs,\; V_{1:L},\; L$ & Visual environment; video stream of duration $L$ & $D,\; h_t^{(D)}$ & Transformer depth; final-layer hidden state \\
$q \in \Qspace,\; y^*,\; \hat{y}$ & Query, ground-truth verifier, predicted output & $a_t \in \Act,\; a_{\mathrm{stop}}$ & Policy choice and explicit termination \\
$\phi_{\theta_{\mathrm{vis}}},\; \Phi_{\theta_{\mathrm{vis}}},$\newline $\tilde{o}_t,\; \tilde{O}$ & Visual encoder, compressed operator, turn/set tokens & $z_t \in \Zspace$ & Deliberation state ($\Vocab^*$, $\mathbb{R}^d$, or $\Feat$) \\
$\theta = (\theta_{\mathrm{vis}},\theta_{\mathrm{pol}},\theta_{\mathrm{dec}})$ & Visual, policy, and shared decoder parameters & $\boldsymbol{\lambda} = (\lambda_{\mathrm{in}},\lambda_{\mathrm{think}},\lambda_{\mathrm{act}})$ & Nonnegative compute prices (penalty weights) \\
$\hat{A}(\xi),\; \Delta_{\mathrm{cf}}(\xi)$ & Centered advantage $r - \bar{r}$; counterfactual log-ratio & $\alpha,\; \beta,\; \gamma,\; \mu$ & CF/PRM weights (Eq.~\eqref{eq:rlvr_operators}); anchor/cost weights (Eq.~\eqref{eq:latent_ib}) \\
$\varepsilon_{\mathrm{q}},\; h_{\mathrm{lang}},\; \delta_t,\; \epsilon_t$ & Quant.\ precision; text feedback rate; recovery/drift & $N_{\mathrm{ev}},\; |\Vocab_{\mathrm{ev}}|,\; \bar{h}_{\mathrm{ev}},\; B_{\mathrm{mem}}$ & Video events, alphabet, event rate, memory cap (bits) \\
$B_{\mathrm{vis}}^{(k)},\; T_k,\; K,\; N,$\newline $B_{\mathrm{total}}$ & Turn-$k$ tokens, steps, actions, rollouts, total budget (Eq.~\eqref{eq:3d_scaling}) & $\mathrm{Ttl}(p),\; \mathrm{Abs}(p),$\newline $\mathcal{W}_c(\ell)$ & Paper title, abstract, and tier-$\ell$ keyword set \\
\bottomrule
\end{tabularx}
\end{table}

\subsection{Two diagnostic cases and a routing decision}
\label{sec:running_example}
For a dense chart such as those in \textsc{CharXiv}~\cite{wang2024charxiv}, first check whether the source legend is legible. If it is, compare the original encoding with a high-resolution crop. Then supply the correct label mapping and test the slope comparison again. Table~\ref{tab:diagnostic_matrix} lists alternative explanations for each failure. A crop changes context as well as resolution, so improvement alone cannot identify the mechanism.

For a two-hour industrial video, ask whether a fault preceded a temperature spike. Compare an answer based on streaming memory with one based on retrieved clips and one based on human-selected clips. If only the last succeeds, check whether the archive contains the event and whether retrieval returned it. If all fail, test timestamp reading and ordering separately. Temporal precedence alone cannot establish causation.

\begin{table}[!htb]
\centering
\caption{Conditional diagnostic matrix for the dense scientific-chart running example (``misreading fine print on a multi-panel figure''). This table presents an \emph{analytical diagnostic framework} synthesizing prior literature rather than newly conducted experiments; each row explicitly notes whether its guidance rests on cited empirical observations or diagnostic design hypotheses.}
\label{tab:diagnostic_matrix}
\footnotesize
\setlength{\tabcolsep}{4pt}
\renewcommand{\arraystretch}{1.12}
\begin{tabularx}{\textwidth}{L{3.10cm} L{3.65cm} L{3.30cm} Y}
\toprule
\thdr{Localized Bottleneck} & \thdr{Candidate Remedies} & \thdr{Counterproductive Action} & \thdr{Evidence Status} \\
\midrule
Raw image lacks legible detail (blur / low source resolution) & Acquire higher-quality input or trigger calibrated abstention & Extending passive CoT steps alone & Empirical observation (\textsc{HumblePRM}~\cite{reddy2026humbleprm}, \textsc{GRAPE-Bench}~\cite{zhang2026grapebench}) \\
\addlinespace[2pt]
Raw image clear, but detail lost in encoder / global tiling & Local crop/zoom, native 2D-RoPE ViT, or denser encoder & Attributing failure purely to logical reasoning & Empirical observation (\textsc{BLINK}~\cite{fu2024blink}, \textsc{V$^*$}~\cite{wu2024vstar}, \textsc{Qwen2.5-VL}~\cite{bai2025qwen25vl}) \\
\addlinespace[2pt]
Correct before compression, wrong after visual pruning & Relax pruning ratio or switch to causal/output-shift pruning & Unconditionally adding external tool calls/retries & Empirical observation (\cite{huang2026fineprint,zheng2026causalprune}) + cross-axis hypothesis \\
\addlinespace[2pt]
Visual facts read accurately, but multi-step inference fails & Strengthen RLVR credit, relational PRM, or step verification & Repeatedly zooming into the same legible region & Empirical observation (\textsc{RelPRM}~\cite{zhang2026relprm}) + diagnostic hypothesis \\
\bottomrule
\end{tabularx}
\end{table}

\paragraph{When can routing pay for itself?}
Consider two feasible continuations after the initial read. Policy $L$ looks again and policy $D$ deliberates on the current view. Let $h$ contain only information available at that decision, and let $u_L(h)$ and $u_D(h)$ be their conditional expected utilities from Equation~\eqref{eq:unified_obj}, excluding routing overhead. Define $d(h)=u_L(h)-u_D(h)$. A router chooses $L$ with probability $r(h)$ and pays expected overhead $c$ in utility units. Assume both continuations still fit the budget and routing leaves their conditional outcomes unchanged. Subtracting the utility of the better fixed policy gives
\begin{equation}
\label{eq:routing_gain}
 G(r)=\E[r(h)d(h)]-\max\{0,\E[d(h)]\}-c.
\end{equation}
Indeed, the router earns $\E[u_D]+\E[rd]-c$, whereas the fixed policies earn $\E[u_D]$ and $\E[u_D]+\E[d]$. Choosing $L$ wherever $d>0$ gives an upper bound on the gain at the same overhead,
\[
 G^*=\tfrac12\bigl(\E[|d|]-|\E[d]|\bigr)-c.
\]
Thus even perfect selection cannot improve on a fixed policy if one continuation dominates everywhere. When the preferred action varies, its advantage must also be predictable from the available state.

\paragraph{Illustrative calculation.}
Suppose two equally common, observable query types have accuracy differences $d=0.12$ for small print and $d=-0.08$ for slope comparison. With accuracy as utility before routing costs, the better fixed policy always looks again. Perfect routing gains four percentage points before overhead. A router choosing the better action on 80\% of each type gains two points before overhead and one point if $c=0.01$. These are hypothetical values. If routing consumes time that would otherwise change the crop resolution or decoding length, remeasure both branches under the reduced budget. Section~\ref{sec:benchmarks} proposes a paired test of this distinction.

%% file: figures/fig_architecture.tex
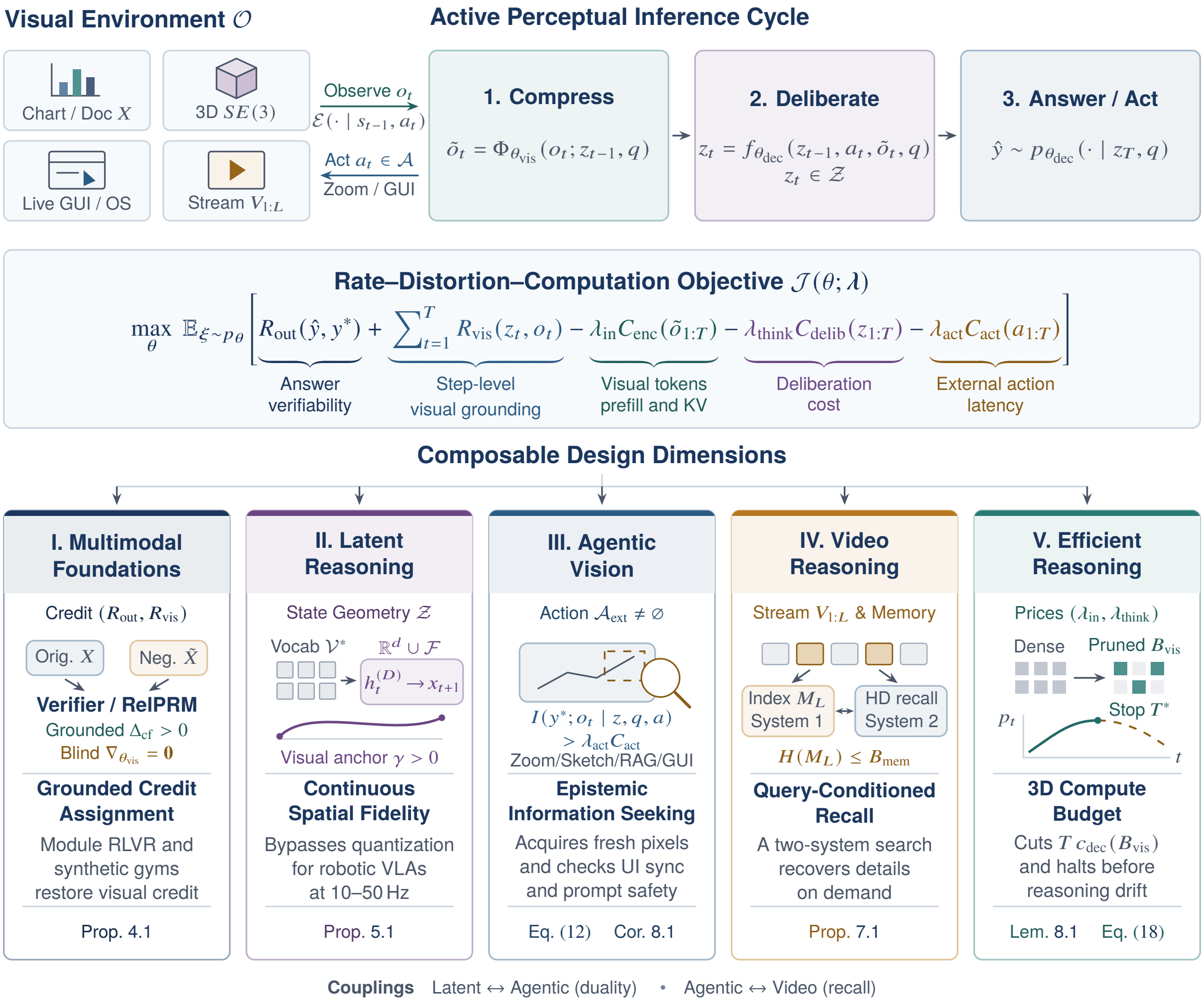
\begin{figure}[!htb]
\centering
\begingroup
\newcommand{\axisCard}[5]{%
  \filldraw[rounded corners=3pt, fill=white, draw=#2!45, line width=.6pt]
    (#1,-192) rectangle ++(85,-169);
  \begin{scope}
    \clip[rounded corners=3pt] (#1,-192) rectangle ++(85,-169);
    \fill[#2!9] (#1,-192) rectangle ++(85,-31);
    \fill[#2] (#1,-192) rectangle ++(85,-2);
  \end{scope}
  \node[cardtitle] at (#1+42.5,-209) {#3};
  \node[axistext, text=#2!78!black] at (#1+42.5,-231) {#4};
  \draw[LightRule, line width=.55pt] (#1+7,-291) -- ++(71,0);
  \draw[LightRule, line width=.55pt] (#1+7,-341) -- ++(71,0);
  \node[axistext, text=#2!78!black] at (#1+42.5,-351) {#5};
}%
\newcommand{\objectiveTerm}[3]{{\color{#1}\underbrace{\vphantom{\sum\nolimits_{t=1}^T}#2}_{\text{\sffamily\fontsize{7.2pt}{8.5pt}\selectfont\shortstack[c]{#3}}}}}%
\resizebox{\textwidth}{!}{%
\begin{tikzpicture}[
    x=1pt, y=1pt,
    every node/.style={inner sep=0pt, font=\sffamily\fontsize{8pt}{9.6pt}\selectfont, text=AcadSlate},
    heading/.style={font=\sffamily\bfseries\fontsize{9.5pt}{11pt}\selectfont, text=AcadNavy},
    cardtitle/.style={font=\sffamily\bfseries\fontsize{8.6pt}{9.6pt}\selectfont, text=AcadNavy, align=center},
    feature/.style={font=\sffamily\bfseries\fontsize{8.05pt}{9pt}\selectfont, text=AcadNavy, align=center},
    axistext/.style={font=\sffamily\fontsize{7.1pt}{8.3pt}\selectfont, align=center},
    copy/.style={font=\sffamily\fontsize{7.6pt}{8.6pt}\selectfont, align=center},
    icon/.style={draw=AcadSlate, line width=.6pt, line cap=round, line join=round},
    arrow/.style={-{Stealth[length=4.4pt,width=3.4pt]}, draw=AcadSlate, line width=.65pt},
    step/.style={rounded corners=3pt, fill=#1!8, draw=#1!43, line width=.6pt}
  ]
\path[use as bounding box] (-.5,1) rectangle (450.5,-379);

\node[heading, anchor=west] at (0,-7) {Visual Environment $\Obs$};
\foreach \x/\y in {0/-19,60/-19,0/-53,60/-53}{
  \filldraw[fill=SubtleBg, draw=LightRule, rounded corners=2.5pt, line width=.6pt]
    (\x,\y) rectangle ++(55,-30);
}
\draw[icon] (18,-36) -- (36,-36) (18,-36) -- (18,-24);
\fill[AcadBlue!75] (21,-36) rectangle (24,-31);
\fill[AcadTeal!82] (26,-36) rectangle (29,-26);
\fill[AcadNavy!80] (31,-36) rectangle (34,-29);
\node[axistext] at (27.5,-42.5) {Chart / Doc $X$};

\path[icon, fill=AcadPlum!16] (87.5,-22) -- (95,-25.5) -- (87.5,-29) -- (80,-25.5) -- cycle;
\path[icon, fill=AcadPlum!27] (80,-25.5) -- (87.5,-29) -- (87.5,-37) -- (80,-33.5) -- cycle;
\path[icon, fill=AcadPlum!35] (87.5,-29) -- (95,-25.5) -- (95,-33.5) -- (87.5,-37) -- cycle;
\node[axistext] at (87.5,-42.5) {3D $SE(3)$};

\path[icon, fill=AcadBlue!5, rounded corners=1pt] (17,-57) rectangle (38,-71);
\draw[icon] (17,-61) -- (38,-61) (20,-65) -- (28,-65);
\fill[AcadBlue] (30,-64) -- (30,-70) -- (34.5,-68) -- cycle;
\node[axistext] at (27.5,-76.5) {Live GUI / OS};

\path[icon, fill=AcadAmber!10, rounded corners=1pt] (77,-57) rectangle (98,-71);
\fill[AcadAmber!83!black] (85,-60) -- (85,-68) -- (91,-64) -- cycle;
\node[axistext] at (87.5,-76.5) {Stream $V_{1:L}$};

\draw[arrow, AcadTeal!80!black] (119,-40) -- (156,-40)
  node[midway, above=2.2pt, axistext, text=AcadTeal!75!black] {Observe $o_t$}
  node[midway, below=2.2pt, axistext] {$\Env(\cdot\mid s_{t-1},a_t)$};
\draw[arrow, AcadBlue] (156,-66) -- (119,-66)
  node[midway, above=2.2pt, axistext, text=AcadBlue] {Act $a_t\in\Act$}
  node[midway, below=2.2pt, axistext] {Zoom / GUI};

\node[heading, anchor=west] at (160,-7) {Active Perceptual Inference Cycle};
\path[step=AcadTeal] (160,-19) rectangle (250,-83);
\path[step=AcadPlum] (260,-19) rectangle (350,-83);
\path[step=AcadBlue] (360,-19) rectangle (450,-83);
\node[cardtitle] at (205,-37) {1. Compress};
\node[cardtitle] at (305,-37) {2. Deliberate};
\node[cardtitle] at (405,-37) {3. Answer / Act};
\node at (205,-57) {$\tilde{o}_t = \Phi_{\theta_{\mathrm{vis}}}(o_t; z_{t-1},q)$};
\node[align=center] at (305,-61) {$z_t = f_{\theta_{\mathrm{dec}}}(z_{t-1},a_t,\tilde{o}_t,q)$\\$z_t \in \Zspace$};
\node at (405,-57) {$\hat{y}\sim p_{\theta_{\mathrm{dec}}}(\cdot\mid z_T,q)$};
\draw[arrow] (251.5,-51) -- (258.5,-51);
\draw[arrow] (351.5,-51) -- (358.5,-51);

\path[fill=SubtleBg, draw=LightRule, rounded corners=3pt, line width=.65pt]
  (0,-94) rectangle (450,-161);
\node[heading] at (225,-106.5) {Rate--Distortion--Computation Objective $\mathcal{J}(\theta;\boldsymbol{\lambda})$};
\node[font=\fontsize{9pt}{10pt}\selectfont, text=AcadNavy] at (225,-134.5) {$
  \displaystyle \max_{\theta}\;\E_{\xi \sim p_\theta}\Biggl[
    \objectiveTerm{AcadNavy}{R_{\mathrm{out}}(\hat{y},y^*)}{Answer\\verifiability}
  + \objectiveTerm{AcadBlue}{\sum\nolimits_{t=1}^{T} R_{\mathrm{vis}}(z_t,o_t)}{Step-level\\visual grounding}
  - \objectiveTerm{AcadTeal!75!black}{\lambda_{\mathrm{in}} C_{\mathrm{enc}}(\tilde{o}_{1:T})}{Visual tokens\\prefill and KV}
  - \objectiveTerm{AcadPlum}{\lambda_{\mathrm{think}} C_{\mathrm{delib}}(z_{1:T})}{Deliberation\\cost}
  - \objectiveTerm{AcadAmber!75!black}{\lambda_{\mathrm{act}} C_{\mathrm{act}}(a_{1:T})}{External action\\latency}
  \Biggr]
$};

\node[heading] at (225,-172) {Composable Design Dimensions};
\draw[icon, draw=LightRule] (225,-178.5) -- (225,-183) (42.5,-183) -- (407.5,-183);
\foreach \x in {42.5,133.75,225,316.25,407.5}{
  \draw[arrow] (\x,-183) -- (\x,-190);
}

\axisCard{0}{AcadNavy}{I. Multimodal\\Foundations}
  {Credit $(R_{\mathrm{out}},R_{\mathrm{vis}})$}{Prop.~\ref{prop:rlvr}}
\axisCard{91.25}{AcadPlum}{II. Latent\\Reasoning}
  {State Geometry $\Zspace$}{Prop.~\ref{prop:latent_dilemma}}
\axisCard{182.5}{AcadBlue}{III. Agentic\\Vision}
  {Action $\Act_{\mathrm{ext}}\ne\varnothing$}{Eq.~\eqref{eq:agentic_evsi} \quad Cor.~\ref{cor:active_break}}
\axisCard{273.75}{AcadAmber}{IV. Video\\Reasoning}
  {Stream $V_{1:L}$ \& Memory}{Prop.~\ref{prop:video_dpi}}
\axisCard{365}{AcadTeal}{V. Efficient\\Reasoning}
  {Prices $(\lambda_{\mathrm{in}},\lambda_{\mathrm{think}})$}{Lem.~\ref{lem:overthinking} \quad Eq.~\eqref{eq:3d_scaling}}

\begin{scope}[shift={(42.5,0)}]
  \path[step=AcadBlue] (-34,-241) rectangle (-5,-254);
  \path[step=AcadAmber] (5,-241) rectangle (34,-254);
  \node[axistext] at (-19.5,-247.5) {Orig. $X$};
  \node[axistext] at (19.5,-247.5) {Neg. $\tilde{X}$};
  \draw[arrow] (-19.5,-255.5) -- (-12,-260);
  \draw[arrow] (19.5,-255.5) -- (12,-260);
  \node[feature] at (0,-265) {Verifier / RelPRM};
  \node[axistext, text=AcadTeal!75!black] at (0,-275) {Grounded $\Delta_{\mathrm{cf}}>0$};
  \node[axistext, text=AcadAmber!75!black] at (0,-284) {Blind $\nabla_{\theta_{\mathrm{vis}}}=\mathbf{0}$};
  \node[feature] at (0,-302) {Grounded Credit\\Assignment};
  \node[copy] at (0,-326.5) {Module RLVR and\\synthetic gyms\\restore visual credit};
\end{scope}

\begin{scope}[shift={(133.75,0)}]
  \node[axistext] at (-19,-243) {Vocab $\Vocab^*$};
  \node[axistext, text=AcadPlum] at (19,-243) {$\mathbb R^d\cup\Feat$};
  \foreach \x in {-31,-23,-15}{
    \foreach \y in {-255,-263}{
      \filldraw[fill=AcadGray!17, draw=AcadGray!75, rounded corners=.5pt, line width=.45pt]
        (\x,\y) rectangle ++(6,6);
    }
  }
  \draw[arrow] (-7,-256) -- (-1,-256);
  \path[step=AcadPlum] (0.5,-248) rectangle (39,-265);
  \node[axistext, text=AcadPlum] at (20,-256.5) {$h_t^{(D)}\!\to\!x_{t+1}$};
  \draw[icon, draw=LightRule] (-30,-278) -- (31,-278);
  \draw[AcadPlum, line width=.95pt] (-30,-277) .. controls (-18,-265) and (13,-278) .. (31,-270);
  \fill[AcadPlum] (-30,-277) circle (1.25pt) (31,-270) circle (1.25pt);
  \node[axistext, text=AcadPlum] at (0,-285.5) {Visual anchor $\gamma>0$};
  \node[feature] at (0,-302) {Continuous\\Spatial Fidelity};
  \node[copy] at (0,-326.5) {Bypasses quantization\\for robotic VLAs\\at 10--50\,Hz};
\end{scope}

\begin{scope}[shift={(225,0)}]
  \path[step=AcadBlue] (-31,-242) rectangle (20,-264);
  \draw[icon] (-24,-259) -- (-13,-253) -- (-2,-255) -- (12,-247);
  \draw[AcadAmber!75!black, dashed, line width=.65pt] (1,-245) rectangle (16,-256);
  \path[icon, fill=white, draw=AcadAmber!75!black] (22,-255) circle (7.2pt);
  \draw[icon, draw=AcadAmber!75!black, line width=1.1pt] (27.5,-260.5) -- (33,-266);
  \node[axistext, text=AcadBlue] at (0,-274.5) {$I(y^*;o_t\mid z,q,a)$\\$>\lambda_{\mathrm{act}}C_{\mathrm{act}}$};
  \node[axistext] at (0,-286) {Zoom/Sketch/RAG/GUI};
  \node[feature, font=\sffamily\bfseries\fontsize{7.8pt}{9pt}\selectfont] at (0,-302) {Epistemic\\Information Seeking};
  \node[copy] at (0,-326.5) {Acquires fresh pixels\\and checks UI sync\\and prompt safety};
\end{scope}

\begin{scope}[shift={(316.25,0)}]
  \foreach \x in {-31,-18,-5,8,21}{
    \filldraw[fill=AcadGray!13, draw=AcadGray!68, rounded corners=1pt, line width=.45pt]
      (\x,-242) rectangle ++(10,-8);
  }
  \foreach \x in {-18,8}{
    \filldraw[fill=AcadAmber!32, draw=AcadAmber!80!black, rounded corners=1pt, line width=.55pt]
      (\x,-242) rectangle ++(10,-8);
  }
  \draw[arrow] (-13,-252) -- (-20,-257);
  \draw[arrow] (13,-252) -- (20,-257);
  \path[step=AcadAmber] (-38.5,-258) rectangle (-4,-277);
  \path[step=AcadBlue] (4,-258) rectangle (38.5,-277);
  \node[axistext] at (-21.5,-267.5) {Index $M_L$\\System 1};
  \node[axistext] at (21.5,-267.5) {HD recall\\System 2};
  \draw[arrow, {Stealth[length=3pt,width=2.3pt]}-{Stealth[length=3pt,width=2.3pt]}] (-3.5,-267.5) -- (3.5,-267.5);
  \node[axistext, text=AcadAmber!75!black] at (0,-285) {$H(M_L)\leq B_{\mathrm{mem}}$};
  \node[feature] at (0,-302) {Query-Conditioned\\Recall};
  \node[copy] at (0,-326.5) {A two-system search\\recovers details\\on demand};
\end{scope}

\begin{scope}[shift={(407.5,0)}]
  \node[axistext] at (-18,-243) {Dense};
  \node[axistext, text=AcadTeal!75!black] at (18,-243) {Pruned $B_{\mathrm{vis}}$};
  \foreach \x in {-27,-20,-13}{
    \foreach \y in {-254,-261}{\fill[AcadGray!44] (\x,\y) rectangle ++(5,5);}
  }
  \foreach \x in {10,17,24}{
    \foreach \y in {-254,-261}{\fill[AcadGray!13] (\x,\y) rectangle ++(5,5);}
  }
  \foreach \x/\y in {10/-254,17/-261,24/-254}{\fill[AcadTeal!83] (\x,\y) rectangle ++(5,5);}
  \draw[arrow] (-5,-255) -- (7,-255);
  \draw[icon, draw=LightRule] (-24,-285) -- (31,-285) (-24,-285) -- (-24,-269);
  \draw[AcadTeal!85!black, line width=.95pt] (-22,-283) .. controls (-12,-276) and (-6,-271) .. (4,-271);
  \draw[AcadAmber!80!black, dashed, line width=.75pt] (4,-271) .. controls (13,-271) and (22,-275) .. (30,-281);
  \fill[AcadTeal!90!black] (4,-271) circle (1.3pt);
  \node[axistext, anchor=east] at (-26,-271) {$p_t$};
  \node[axistext, anchor=west] at (33,-285) {$t$};
  \node[axistext, text=AcadTeal!75!black, anchor=west] at (8,-267.5) {Stop $T^*$};
  \node[feature] at (0,-302) {3D Compute\\Budget};
  \node[copy] at (0,-326.5) {Cuts $T\,c_{\mathrm{dec}}(B_{\mathrm{vis}})$\\and halts before\\reasoning drift};
\end{scope}

\node[axistext] at (225,-372) {%
  \textbf{Couplings}\quad Latent $\leftrightarrow$ Agentic (duality)
  \quad\textcolor{AcadGray}{\textbullet}\quad Agentic $\leftrightarrow$ Video (recall)};
\end{tikzpicture}%
}
\par\vspace*{4pt}\endgroup
\caption{Visual reasoning combines perceptual compression, deliberation, and active observation under a shared objective that balances accuracy, grounding, and compute. The framework identifies five composable design dimensions.}
\label{fig:architecture}
\end{figure}

%% file: figures/fig_computational_graph.tex
\begin{figure}[!htb]
\centering
\resizebox{\textwidth}{!}{%
\begin{tikzpicture}[
    every node/.style={font=\sffamily},
    colhdr/.style={font=\sffamily\tiny\bfseries, text=AcadGray, align=center},
    rowlbl/.style={font=\sffamily\footnotesize\bfseries, text=AcadNavy, align=left, text width=3.1cm},
    op/.style={rectangle, rounded corners=2pt, draw=#1!75, fill=white, line width=0.85pt, align=center, inner xsep=4pt, inner ysep=4pt, minimum height=0.80cm, font=\sffamily\scriptsize, text=AcadNavy},
    io/.style={rectangle, rounded corners=2pt, draw=AcadGray!70, fill=SubtleBg, line width=0.7pt, align=center, inner xsep=3pt, inner ysep=4pt, minimum height=0.74cm, font=\sffamily\scriptsize, text=AcadSlate},
    arr/.style={-{Stealth[length=1.9mm,width=1.35mm]}, line width=0.8pt, draw=AcadSlate!85},
    darr/.style={-{Stealth[length=1.9mm,width=1.35mm]}, line width=0.8pt, dashed, draw=#1},
    fblbl/.style={rectangle, rounded corners=1.5pt, fill=white, inner xsep=3pt, inner ysep=1pt, font=\sffamily\tiny, text=#1}
]

\draw[white, line width=0.2pt] (-0.75, 1.15) rectangle (16.05, -8.85);

\node[colhdr, anchor=west] at (-0.52, 0.92) {PARADIGM};
\node[colhdr] at (4.15, 0.92) {INPUT};
\node[colhdr] at (6.55, 0.92) {PERCEPTUAL STAGE};
\node[colhdr] at (9.60, 0.92) {CORE DELIBERATION / POLICY};
\node[colhdr] at (12.75, 0.92) {VERIFIER / ORACLE / GATE};
\node[colhdr] at (15.15, 0.92) {OUTPUT};
\draw[draw=AcadNavy!45, line width=0.7pt] (-0.65, 0.72) -- (15.95, 0.72);

\begin{scope}[on background layer]
    \fill[SubtleBg!65] (-0.65,  0.65) rectangle (15.95, -1.10);
    \fill[white]       (-0.65, -1.10) rectangle (15.95, -2.95);
    \fill[SubtleBg!65] (-0.65, -2.95) rectangle (15.95, -4.80);
    \fill[white]       (-0.65, -4.80) rectangle (15.95, -6.65);
    \fill[SubtleBg!65] (-0.65, -6.65) rectangle (15.95, -8.15);
    \draw[LightRule!80, line width=0.4pt] (-0.65,-1.10) -- (15.95,-1.10);
    \draw[LightRule!80, line width=0.4pt] (-0.65,-2.95) -- (15.95,-2.95);
    \draw[LightRule!80, line width=0.4pt] (-0.65,-4.80) -- (15.95,-4.80);
    \draw[LightRule!80, line width=0.4pt] (-0.65,-6.65) -- (15.95,-6.65);
    \draw[AcadNavy!45, line width=0.6pt]  (-0.65,-8.15) -- (15.95,-8.15);
\end{scope}

\fill[AcadNavy] (-0.65, 0.42) rectangle (-0.53, -0.42);
\node[rowlbl, anchor=west] (R1) at (-0.42, 0.0) {(a) Grounded RLVR\\[-1pt]\tiny\normalfont\color{AcadGray} $\Zspace=\Vocab^*,\; \Act_{\mathrm{ext}}=\varnothing$};
\node[io, minimum width=1.52cm] (r1_in) at (4.15, 0.0) {Image $X$\\[-1pt]\tiny Query $q$};
\node[op=AcadNavy, minimum width=2.25cm] (r1_enc) at (6.55, 0.0) {Encoder $\Phi_{\theta_{\mathrm{vis}}}$\\[-1pt]\tiny Static Visual Tokens};
\node[op=AcadNavy, minimum width=2.65cm] (r1_dec) at (9.60, 0.0) {LLM $f_{\theta_{\mathrm{dec}}}$\\[-1pt]\tiny Discrete CoT $z_{1:T}\in\Vocab^*$};
\node[op=AcadBlue, minimum width=2.45cm] (r1_prm) at (12.75, 0.0) {Verifier / PRM\\[-1pt]\tiny $R_{\mathrm{out}} + \Delta_{\mathrm{cf}} / R_{\mathrm{vis}}$};
\node[io, minimum width=1.25cm] (r1_out) at (15.15, 0.0) {Answer $\hat{y}$};
\draw[arr] (r1_in) -- (r1_enc);
\draw[arr] (r1_enc) -- node[above=1pt, font=\tiny, text=AcadSlate] {$\tilde{o}$} (r1_dec);
\draw[arr] (r1_dec) -- (r1_prm);
\draw[arr] (r1_prm) -- (r1_out);
\draw[darr=AcadBlue, rounded corners=3pt] (r1_prm.south) -- ++(0,-0.38) -| node[pos=0.25, fblbl=AcadBlue] {module-aware credit \textit{(Prop.\ \ref{prop:rlvr}: breaks $\nabla_{\theta_{\mathrm{vis}}}=\mathbf{0}$)}} (r1_enc.south);

\fill[AcadPlum] (-0.65, -1.43) rectangle (-0.53, -2.27);
\node[rowlbl, anchor=west] (R2) at (-0.42, -1.85) {(b) Latent Reasoning\\[-1pt]\tiny\normalfont\color{AcadGray} $\Zspace=\mathbb{R}^d \cup \Feat$};
\node[io, minimum width=1.52cm] (r2_in) at (4.15, -1.85) {Image $X$\\[-1pt]\tiny Query $q$};
\node[op=AcadPlum, minimum width=2.25cm] (r2_enc) at (6.55, -1.85) {Encoder $\Phi_{\theta_{\mathrm{vis}}}$\\[-1pt]\tiny Visual Feature Anchor};
\node[op=AcadPlum, minimum width=2.65cm] (r2_dec) at (9.60, -1.85) {Backbone $f_{\theta_{\mathrm{dec}}}$\\[-1pt]\tiny Hidden $h_t^{(D)}$ / Visual $\Feat$};
\node[op=AcadPlum, minimum width=2.45cm] (r2_head) at (12.75, -1.85) {Decode / Audit Head\\[-1pt]\tiny Verbalize or Action};
\node[io, minimum width=1.25cm] (r2_out) at (15.15, -1.85) {Answer $\hat{y}$};
\draw[arr] (r2_in) -- (r2_enc);
\draw[arr] (r2_enc) -- node[above=1pt, font=\tiny, text=AcadSlate] {$\tilde{o}$} (r2_dec);
\draw[arr] (r2_dec) -- (r2_head);
\draw[arr] (r2_head) -- (r2_out);
\draw[arr, draw=AcadPlum, rounded corners=3pt] ([xshift=0.55cm]r2_dec.south) -- ++(0,-0.38) -| node[pos=0.25, fblbl=AcadPlum] {$h_t^{(D)} \to x_{t+1}$ \textit{(Prop.\ \ref{prop:latent_dilemma}: $\gamma>0$ discourages collapse)}} ([xshift=-0.55cm]r2_dec.south);

\fill[AcadBlue] (-0.65, -3.28) rectangle (-0.53, -4.12);
\node[rowlbl, anchor=west] (R3) at (-0.42, -3.70) {(c) Agentic Vision\\[-1pt]\tiny\normalfont\color{AcadGray} $\Act_{\mathrm{ext}}\ne\varnothing$ (POMDP)};
\node[io, minimum width=1.52cm] (r3_in) at (4.15, -3.70) {Env $\Obs$\\[-1pt]\tiny Query $q$};
\node[op=AcadBlue, minimum width=2.25cm] (r3_enc) at (6.55, -3.70) {Encoder $\Phi_{\theta_{\mathrm{vis}}}$\\[-1pt]\tiny Incremental Crop / UI};
\node[op=AcadBlue, minimum width=2.65cm] (r3_dec) at (9.60, -3.70) {Policy $f_{\theta_{\mathrm{dec}}}, \pi_{\theta_{\mathrm{pol}}}$\\[-1pt]\tiny Select $a_t \in \Act$};
\node[op=AcadBlue, minimum width=2.45cm] (r3_env) at (12.75, -3.70) {Oracle / GUI $\Env(\cdot\mid s_{t-1},a_t)$\\[-1pt]\tiny Zoom / Tool / Click};
\node[io, minimum width=1.25cm] (r3_out) at (15.15, -3.70) {Action / $\hat{y}$};
\draw[arr] (r3_in) -- (r3_enc);
\draw[arr] (r3_enc) -- node[above=1pt, font=\tiny, text=AcadSlate] {$\tilde{o}_t$} (r3_dec);
\draw[arr] (r3_dec) -- node[above=1pt, font=\tiny, text=AcadSlate] {$a_t$} (r3_env);
\draw[arr] (r3_env) -- (r3_out);
\draw[arr, draw=AcadBlue, rounded corners=3pt] (r3_env.south) -- ++(0,-0.38) -| node[pos=0.25, fblbl=AcadBlue] {incremental observation $o_t$ \textit{($I(y^*;o_t\mid\cdot) > \lambda_{\mathrm{act}}C_{\mathrm{act}}$; Cor.\ \ref{cor:active_break})}} (r3_enc.south);

\fill[AcadAmber] (-0.65, -5.13) rectangle (-0.53, -5.97);
\node[rowlbl, anchor=west] (R4) at (-0.42, -5.55) {(d) Dual-System Video\\[-1pt]\tiny\normalfont\color{AcadGray} $\Obs=V_{1:L},\; H(M_L)\le B_{\mathrm{mem}}$};
\node[io, minimum width=1.52cm] (r4_in) at (4.15, -5.55) {Stream $V_{1:L}$\\[-1pt]\tiny Query $q$};
\node[op=AcadAmber, minimum width=2.25cm] (r4_sys1) at (6.55, -5.55) {System-1 Index\\[-1pt]\tiny Event / JSON $M_L$};
\node[op=AcadAmber, minimum width=2.65cm] (r4_ret) at (9.60, -5.55) {Active Recall\\[-1pt]\tiny Query-Guided Frames};
\node[op=AcadAmber, minimum width=2.45cm] (r4_sys2) at (12.75, -5.55) {System-2 Reasoner\\[-1pt]\tiny Causal Temporal $f_{\theta_{\mathrm{dec}}}$};
\node[io, minimum width=1.25cm] (r4_out) at (15.15, -5.55) {Answer $\hat{y}$};
\draw[arr] (r4_in) -- (r4_sys1);
\draw[arr] (r4_sys1) -- (r4_ret);
\draw[arr] (r4_ret) -- (r4_sys2);
\draw[arr] (r4_sys2) -- (r4_out);
\draw[darr=AcadAmber!85!black, rounded corners=3pt] (r4_sys2.south) -- ++(0,-0.38) -| node[pos=0.25, fblbl=AcadAmber!85!black] {archive re-query \textit{(Prop.\ \ref{prop:video_dpi} \& Rem.\ \ref{rem:video_bypass}: overcomes $B_{\mathrm{mem}}/N_{\mathrm{ev}}$ floor)}} (r4_ret.south);

\fill[AcadTeal] (-0.65, -6.98) rectangle (-0.53, -7.82);
\node[rowlbl, anchor=west] (R5) at (-0.42, -7.40) {(e) Efficient Reasoning\\[-1pt]\tiny\normalfont\color{AcadGray} Pareto $(B_{\mathrm{vis}}, T^*, K)$};
\node[io, minimum width=1.52cm] (r5_in) at (4.15, -7.40) {Input $o$\\[-1pt]\tiny Budget $B_{\mathrm{total}}$};
\node[op=AcadTeal, minimum width=2.25cm] (r5_comp) at (6.55, -7.40) {Compression $\Phi_{\theta_{\mathrm{vis}}}$\\[-1pt]\tiny Prune / Param.\ ($B_{\mathrm{vis}}$)};
\node[op=AcadTeal, minimum width=2.65cm] (r5_kv) at (9.60, -7.40) {KV-Aware Decode\\[-1pt]\tiny $T\cdot c_{\mathrm{dec}}(B_{\mathrm{vis}})$ (Eq.~\eqref{eq:3d_scaling})};
\node[op=AcadTeal, minimum width=2.45cm] (r5_stop) at (12.75, -7.40) {Stopping Gate $T^*$\\[-1pt]\tiny\textit{Lem.\ \ref{lem:overthinking}: halt before cliff}};
\node[io, minimum width=1.25cm] (r5_out) at (15.15, -7.40) {Answer $\hat{y}$};
\draw[arr] (r5_in) -- (r5_comp);
\draw[arr] (r5_comp) -- (r5_kv);
\draw[arr] (r5_kv) -- (r5_stop);
\draw[arr] (r5_stop) -- (r5_out);

\draw[arr] (2.4, -8.55) -- (3.0, -8.55);
\node[font=\sffamily\tiny, text=AcadSlate, anchor=west] at (3.05, -8.55) {Forward tensor / observation flow};
\draw[darr=AcadSlate] (6.45, -8.55) -- (7.05, -8.55);
\node[font=\sffamily\tiny, text=AcadSlate, anchor=west] at (7.10, -8.55) {Feedback credit or active re-query};
\draw[draw=AcadNavy!75, fill=white, rounded corners=1pt, line width=0.7pt] (10.55, -8.67) rectangle (10.95, -8.43);
\node[font=\sffamily\tiny, text=AcadSlate, anchor=west] at (11.02, -8.55) {Paradigm operator};
\draw[draw=AcadGray!70, fill=SubtleBg, rounded corners=1pt, line width=0.7pt] (13.20, -8.67) rectangle (13.60, -8.43);
\node[font=\sffamily\tiny, text=AcadSlate, anchor=west] at (13.67, -8.55) {Input / output};

\end{tikzpicture}%
}
\caption{Aligned computational graph anatomy across the five visual reasoning paradigms under unified notation from Definition~\ref{def:pomdp}, explicitly anchoring each paradigm's feedback or gating mechanism to Propositions~\ref{prop:rlvr}, \ref{prop:latent_dilemma}, and~\ref{prop:video_dpi}, Lemma~\ref{lem:overthinking}, and Corollary~\ref{cor:active_break}.}
\label{fig:comp_graph}
\end{figure}
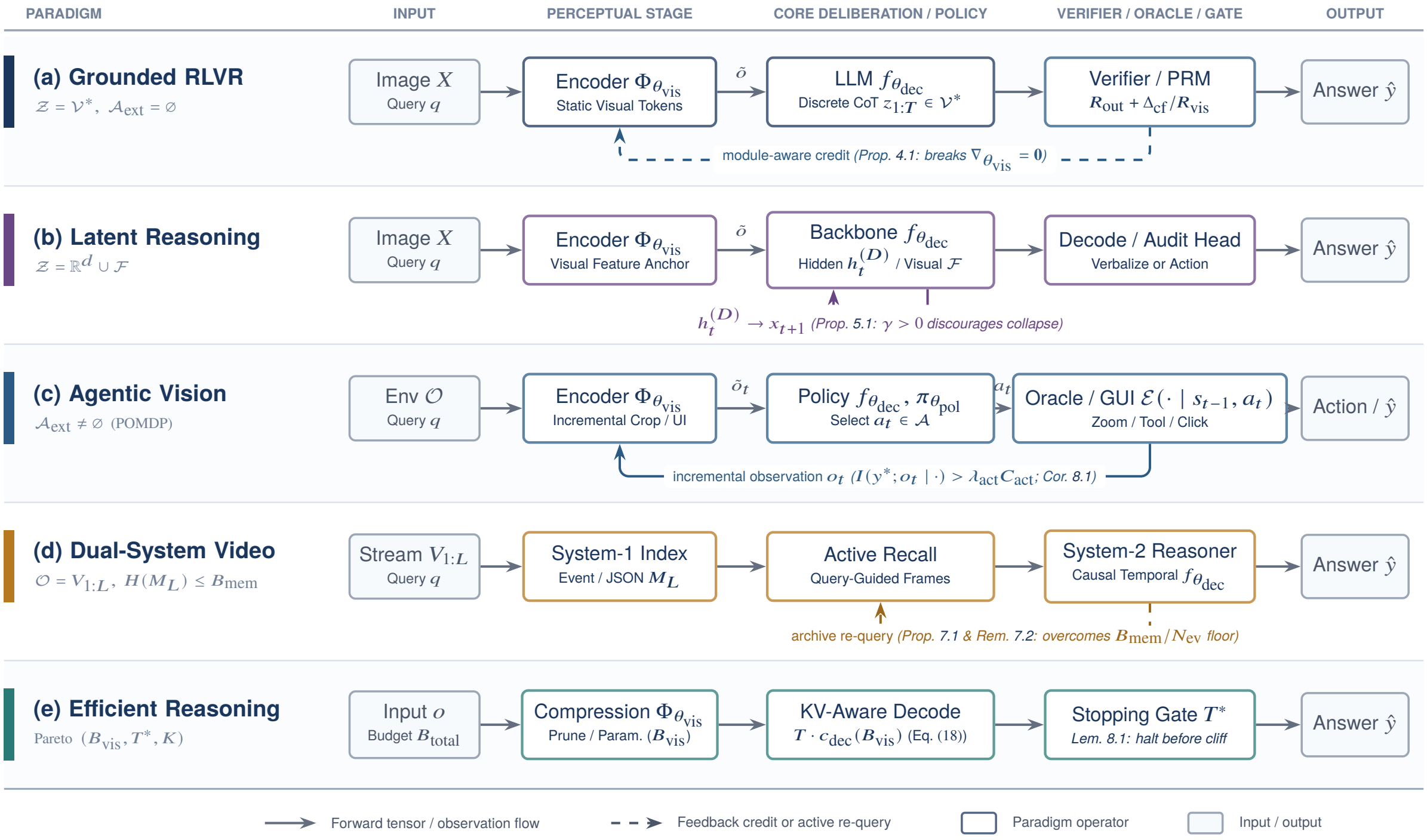

%% file: sections/03_empirical_landscape.tex
\section[Empirical Analysis]{Quantitative Bibliometric and Ecosystem Analysis}
\label{sec:empirical}

\begin{intuition}[Summary of Empirical Findings]
Auditing 1,039 curated and indexed papers alongside 127 open-source repositories surfaces three empirical patterns: (1)~\emph{uneven expansion across complete months}---submissions doubled in raw count ($2.03\times$, or $1.55\times$ normalized against monthly arXiv submission-sequence volume, though a five-month log-linear 95\% CI spans zero), with pronounced shifts toward Agentic Vision ($13 \to 62$) and Efficient Reasoning ($3 \to 38$); (2)~\emph{elevated robotics representation in low-latency tracks}---\texttt{cs.RO} accounts for 14.1\% of Latent and 8.5\% of Efficient preprints (vs.\ 1.6\%--2.1\% elsewhere); and (3)~\emph{skewed open-source infrastructure}---Agentic Vision captures 70.2\% of track-attributed GitHub stars while Latent (0.54\%) and Efficient (0.05\%) combined hold 0.59\%.
\end{intuition}

We combine two sources from the project repository. The November 26, 2026 snapshot (\texttt{6f16e81}) contains 991 indexed preprints dated May 29 through November 25 and 127 repositories. The expanded reading list (\texttt{42ade26}) contributes 48 foundational papers from 2023--2025. Of the 1,039 works in Table~\ref{tab:taxonomy_overview}, the curated papers provide historical context, while the monthly counts and subject comparisons use only the 991 indexed preprints. Appendix~\ref{app:methodology} specifies how we count papers and repositories that span multiple tracks.

\begin{table}[!htb]
\centering
\caption{Quantitative summary of the audited corpus (indexed data from \texttt{6f16e81}, foundational list from \texttt{42ade26}). Score statistics report mean $\pm$ population standard deviation and median [IQR] of the deterministic relevance score $S(p, c)$ (Appendix~\ref{app:methodology}); ``Code'' reports linked public code repositories among displayed track-document rows ($n=801$). Because two repositories (\texttt{FocusGUI}, 96 stars; \texttt{WeMM-Video}, 194 stars) span two tracks each, track-attributed sums total 129 repos and 353,153 stars, whereas unique corpus totals are 127 repos and 352,863 stars.}
\label{tab:taxonomy_overview}
\footnotesize
\setlength{\tabcolsep}{4.5pt}
\renewcommand{\arraystretch}{1.15}
\begin{tabularx}{\textwidth}{Y r r c r r r}
\toprule
\thdr{Research Track} & \thdr{Found.} & \thdr{2026} & \thdr{Score Mean$\pm$SD / Med [IQR]} & \thdr{Code} & \thdr{Repos} & \thdr{Stars (Med.)} \\
\midrule
\trackdot{AcadNavy}Multimodal Foundations & 12 & 321 & $6.96\pm 2.69$ / $6.5\,[5.0, 8.5]$ & 10.0\% & 24 & 82,475 (382.5) \\
\trackdot{AcadBlue}Agentic Vision & 11 & 239 & $7.07\pm 2.22$ / $7.0\,[5.0, 8.5]$ & 11.0\% & 61 & 247,948 (877) \\
\trackdot{AcadAmber}Video Reasoning & 9 & 230 & $7.36\pm 2.75$ / $7.5\,[4.5, 9.0]$ & 2.5\% & 38 & 20,634 (190) \\
\trackdot{AcadTeal}Efficient Reasoning & 8 & 130 & $6.17\pm 2.01$ / $6.0\,[4.5, 7.5]$ & 0.8\% & 2 & 192 (96) \\
\trackdot{AcadPlum}Latent Visual Reasoning & 8 & 71 & $6.88\pm 3.07$ / $6.0\,[4.5, 9.0]$ & 2.8\% & 4 & 1,904 (138.5) \\
\midrule
\textbf{\color{AcadNavy}Total (Unique)} & \textbf{48} & \textbf{991} & --- & \textbf{6.2\%} & \textbf{127}$^\dagger$ & \textbf{352,863}$^\dagger$ (421) \\
\bottomrule
\end{tabularx}
\end{table}

\input{figures/fig_bibliometrics}

\subsection{Temporal Growth Dynamics (June--October 2026)}
To avoid boundary-truncation distortion from partial ingestion months (May~29--31: 13 papers; November~1--25: 183 papers), we evaluate growth over the five complete calendar months from June through October 2026 (Figure~\ref{fig:bib_monthly}). The acquisition script retains the highest recorded score for each paper. We use those stored scores throughout. Because the snapshot omits full abstracts, it does not support a retrospective check that every paper would receive the same score under a single configuration. Unique monthly submissions moved from 119 (June) to 85 (July), then climbed to 141 (August), 208 (September), and 242 (October)---a $2.03\times$ net endpoint increase ($19.4\%$ endpoint CMGR). Because CMGR depends only on endpoints and $n = 5$ months is short, an ordinary log-linear regression over June--October yields $\hat{b} = 0.232$ ($\mathrm{SE} = 0.077$, $R^2 = 0.749$), corresponding to an estimated $+26.0\%$ monthly trend with a wide small-sample 95\% $t$-interval of $[-1.5\%, +61.2\%]$ that includes zero, reflecting the July dip. Crucially, this V-shaped July-to-October rise also coincides with seasonal conference-deadline cycles in computer vision and AI: maximum monthly arXiv sequence indices observed in our index rose from $28.6\text{k}$ in July to $42.1\text{k}$ in October. Normalizing our monthly counts by this observed monthly arXiv sequence proxy yields \textbf{3.72} (June), \textbf{2.97} (July), \textbf{4.55} (August), \textbf{5.16} (September), and \textbf{5.75} (October) indexed visual-reasoning papers per $1{,}000$ monthly arXiv submissions---a moderated \textbf{$1.55\times$} June-to-October increase (vs.\ $2.03\times$ raw; exact subject-level normalization via arXiv OAI-PMH totals for \texttt{cs.CV}/\texttt{cs.AI} would refine this estimate further). Across individual tracks, \emph{Agentic Vision} grew from 13 to 62 papers/month ($4.77\times$) and \emph{Efficient Visual Reasoning} rose from a small base of 3 papers in June to 38 in both September and October ($3 \to 38$; we emphasize absolute counts given small-base sensitivity), whereas \emph{Video Reasoning} ($35 \to 46$, $1.31\times$) and \emph{Multimodal Foundations} ($54 \to 79$, $1.46\times$) expanded from larger baselines.

\subsection{Disciplinary Stratification and Robotics Convergence}
To test whether the five tracks draw from distinct academic communities, we construct the $5 \times 6$ contingency table of Track $\times$ Primary arXiv Subject (\texttt{cs.CV}, \texttt{cs.AI}, \texttt{cs.CL}, \texttt{cs.LG}, \texttt{cs.RO}, and \texttt{Other}; Figure~\ref{fig:bib_subjects}). Each of the 991 preprints contributes to one cell. Pearson's test indicates an association between track and primary subject ($\chi^2 = 254.15$, $\mathrm{df} = 20$, asymptotic $p < 10^{-40}$). Four of the 30 expected counts fall below five. As a sensitivity check, we sampled 10,000 permutations. None produced a statistic greater than the observed value. The effect size is Cram\'er's $V = 0.2532$, which corresponds to a large association for $\mathrm{df}^* = \min(R-1, C-1) = 4$ under \citet{cohen1988statistical}'s benchmark ($V \ge 0.25$). Adjusted standardized residuals ($z$) pinpoint three substantive patterns:
\begin{enumerate}[leftmargin=1.6em, itemsep=2pt]
    \item \textbf{Vision-Centric vs.\ AI-Interdisciplinary Split:} \emph{Video Reasoning} (88.3\% \texttt{cs.CV}, $z = +10.16$) and \emph{Efficient Visual Reasoning} (77.7\% \texttt{cs.CV}, $z = +4.55$) remain anchored in computer vision, whereas \emph{Agentic Vision} splits evenly between \texttt{cs.AI} (36.0\%, $z = +8.73$) and \texttt{cs.CV} (35.6\%, $z = -8.63$) while exhibiting the largest interdisciplinary tail (13.8\% \texttt{Other}, $z = +4.09$, led by \texttt{cs.CR} security with 10 papers and \texttt{cs.HC} human--computer interaction with 8 papers).
    \item \textbf{Multi-Disciplinary Substrate:} \emph{Multimodal Foundations} exhibits the broadest subject dispersion (52.0\% \texttt{cs.CV}, 16.8\% \texttt{cs.AI}, 11.8\% \texttt{cs.CL} with $z = +4.65$, 8.1\% \texttt{cs.LG} with $z = +2.54$, plus 6 \texttt{cs.SD} omni-modal speech/audio papers).
    \item \textbf{Elevated Embodied Robotics (\texttt{cs.RO}) Share in Latent and Efficient Tracks:} In the default snapshot, \texttt{cs.RO} accounts for 14.1\% of \emph{Latent Visual Reasoning} ($10/71$, Wilson 95\% CI $[7.8\%, 24.0\%]$, $z = +5.00$) and 8.5\% of \emph{Efficient Visual Reasoning} ($11/130$, Wilson 95\% CI $[4.8\%, 14.5\%]$, $z = +3.27$), compared with 1.6\%--2.1\% in the other three tracks. Although small subgroup sample sizes yield wide confidence intervals (and Latent \texttt{cs.RO} attenuates to 6.9\% at the strictest cutoff in Appendix Table~\ref{tab:sensitivity}), this over-representation is consistent with real-time control-loop constraints in Vision-Language-Action (VLA) policies, which cannot absorb verbose textual CoT decoding or uncompressed multi-camera token streams.
\end{enumerate}

\input{figures/fig_ecosystem_metrics}

\subsection{Concentration Indices and the Infrastructure Reproducibility Gap}
Comparing research volume against open-source ecosystem adoption reveals a pronounced structural asymmetry (Figure~\ref{fig:ecosystem_metrics}). Quantifying track-level concentration via the Herfindahl--Hirschman Index ($\mathrm{HHI} = \sum_{c=1}^5 s_c^2$, where $0.200$ denotes perfect uniformity across five tracks), using track-attributed shares ($353{,}153$ track-attributed stars across $129$ track attributions, reflecting two multi-track repositories), we observe:
\begin{equation}
\label{eq:hhi}
    \mathrm{HHI}_{\mathrm{papers}} = 0.239 \qquad \text{vs.} \qquad \mathrm{HHI}_{\mathrm{stars}} = 0.551 \quad (2.31\times \text{ higher concentration}).
\end{equation}
Of the 127 repositories, 115 were last observed on November 26 and 12 between October 27 and November 22. Across repositories, the latest recorded counts sum to 352,863 stars. The star distribution is heavily skewed ($\mathrm{Gini} = 0.798$; median 421 stars, IQR $[142,\; 1{,}829]$). \emph{Agentic Vision} accounts for 24.1\% of indexed papers yet captures \textbf{70.2\%} of track-attributed GitHub stars (247,948 stars across 61 repositories; median 877), whereas \emph{Latent Visual Reasoning} (0.54\%, 4 repos) and \emph{Efficient Visual Reasoning} (0.05\%, 2 repos) account for small shares of recorded stars. Whether their tools are harder to reuse requires a separate evaluation (OP6). Within Agentic Vision, the top 10 repositories alone account for \textbf{80.3\%} of track stars (199,154 / 247,948), driven predominantly by developer-facing desktop and browser automation stacks (\texttt{UI-TARS-desktop}, \texttt{cua}, \texttt{page-agent}, \texttt{agent-desktop}, \texttt{OmniParser}).

For descriptive reference, we also inspect ingestion-time code URLs and \emph{HF Daily Featured} badges (papers highlighted on HuggingFace Daily Papers at ingestion time; 24/801 = 3.0\% across displayed track rows: 17 Multimodal [8.5\%], 4 Agentic [2.0\%], 2 Latent [2.8\%], 1 Video [0.5\%], 0 Efficient [0.0\%]) logged in the display-capped Markdown track tables (up to 200 most recent rows per track; $n = 801$ rows total, Figure~\ref{fig:eco_code}). Across all 801 displayed rows, detected code links stand at 11.0\% in Agentic (22/200), 10.0\% in Multimodal (20/200), 2.8\% in Latent (2/71), 2.5\% in Video (5/200), and 0.8\% in Efficient (1/130). However, stratifying by month exposes a decisive \emph{ingestion-window artifact}: 49 of the 50 detected links come from October (28/242, 11.6\%) and November (21/183, 11.5\%) live daily captures after October 26, whereas May--September backfilled entries contain virtually no extracted code metadata ($0.0\%$--$0.5\%$). Because the 200-row display cap gives Multimodal, Agentic, and Video a higher fraction of October--November rows than Latent (71) and Efficient (130), full-table code percentages are confounded by recency and cannot be treated as independent confirmation of the star gap. Restricting strictly to the \textbf{October--November live-capture window} ($n = 425$ papers, overall 49/425 = 11.5\%, Wilson 95\% CI $[8.8\%, 14.9\%]$) removes this recency confound and yields: Agentic \textbf{18.3\%} ($21/115$, CI $[12.3\%, 26.3\%]$), Multimodal \textbf{15.5\%} ($20/129$, CI $[10.3\%, 22.7\%]$), Latent \textbf{7.1\%} ($2/28$, CI $[2.0\%, 22.6\%]$), Video \textbf{5.8\%} ($5/86$, CI $[2.5\%, 12.9\%]$), and Efficient \textbf{1.5\%} ($1/67$, CI $[0.3\%, 8.0\%]$). While Agentic and Multimodal still lead Efficient in the live window, wide confidence intervals in Latent ($n=28$) preclude strong cross-track claims from code-link metadata alone.

\subsection{Threats to Validity and Sensitivity Verification}
Interpreting these empirical findings requires noting three methodological threats to validity:
\begin{itemize}[leftmargin=1.5em, itemsep=1.5pt]
    \item \textbf{Construct validity.} The phrase \emph{thinking with images} can refer to internal visual states or to an external tool. Raising the minimum score from 3.0 to 7.5 changes the share of robotics papers in the Latent track from 14.1\% to 6.9\% (Table~\ref{tab:sensitivity}). In a separate check, keyword assignments and AI suggestions agreed on 84 of 100 sampled papers (Table~\ref{tab:audit_confusion}). Eleven of the 16 disagreements involved papers assigned to Multimodal Foundations. Of these eleven, the AI suggested a more specialized track for nine and marked two as out of scope. Both methods draw on overlapping textual evidence and can share errors. Their agreement cannot establish classification accuracy. Independent review should cover agreements as well as disagreements.
    \item \textbf{Internal Validity (Temporal Coverage Window, Seasonality, and Asymmetric Code Detection):} Continuous automated indexing covers May 29--November 25, 2026; preprints from late 2025 through May 2026 are not systematically enumerated beyond our 48 curated foundational milestones (2023--2025). Although arXiv sequence-proxy normalization moderates June--October growth from $2.03\times$ to $1.55\times$, exact \texttt{cs.CV}/\texttt{cs.AI} submission denominators are needed to isolate subfield velocity fully from fall conference deadlines. Likewise, code-link rates reflect ingestion-time metadata extraction active only from late October onward and should be interpreted strictly within the October--November live window ($n=425$) rather than across the recency-skewed 801-row display tables.
    \item \textbf{External Validity (GitHub Stars as Ecosystem Proxy):} GitHub stars conflate academic research utility with broader developer enthusiasm (especially for desktop and browser agents in Agentic Vision). Accordingly, our primary evidence for uneven infrastructure maturity rests on repository concentration ($\mathrm{HHI}_{\mathrm{stars}} = 0.551$, $\mathrm{Gini} = 0.798$), with live-window October--November code-link rates providing only a noisy supplementary signal subject to wide small-sample intervals.
\end{itemize}

%% file: figures/fig_bibliometrics.tex
\begin{figure}[!htb]
\centering
\begin{subfigure}[t]{0.49\textwidth}
\centering
\begin{tikzpicture}
\begin{axis}[
    ybar stacked,
    axis lines*=left,
    width=0.985\linewidth,
    height=5.9cm,
    bar width=12pt,
    enlarge x limits=0.11,
    ymin=0, ymax=305,
    ylabel={\scriptsize Monthly Indexed Preprints},
    ylabel style={font=\sffamily, text=AcadSlate, yshift=-2pt},
    symbolic x coords={May*,Jun,Jul,Aug,Sep,Oct,Nov*},
    xtick=data,
    xticklabel style={font=\sffamily\scriptsize, text=AcadSlate},
    yticklabel style={font=\sffamily\scriptsize, text=AcadSlate},
    ymajorgrids=true,
    grid style={dashed, gray!22},
    legend style={
        at={(0.5,1.03)}, anchor=south, legend columns=3,
        font=\sffamily\tiny, text=AcadSlate, draw=none, fill=none, column sep=5pt
    },
    legend image code/.code={
        \draw[#1, draw=none, rounded corners=0.7pt] (0cm,-0.07cm) rectangle (0.21cm,0.09cm);
    },
    axis line style={draw=AcadSlate!75, line width=0.6pt},
    tick style={draw=AcadSlate!75, line width=0.5pt}
]
\addplot+[ybar, fill=AcadPlum!90, draw=white, line width=0.35pt] coordinates {
    (May*,3) (Jun,14) (Jul,8) (Aug,4) (Sep,14) (Oct,17) (Nov*,11)
};
\addplot+[ybar, fill=AcadBlue!90, draw=white, line width=0.35pt] coordinates {
    (May*,1) (Jun,13) (Jul,19) (Aug,35) (Sep,56) (Oct,62) (Nov*,53)
};
\addplot+[ybar, fill=AcadAmber!90, draw=white, line width=0.35pt] coordinates {
    (May*,5) (Jun,35) (Jul,25) (Aug,35) (Sep,44) (Oct,46) (Nov*,40)
};
\addplot+[ybar, fill=AcadNavy!90, draw=white, line width=0.35pt] coordinates {
    (May*,3) (Jun,54) (Jul,29) (Aug,50) (Sep,56) (Oct,79) (Nov*,50)
};
\addplot+[ybar, fill=AcadTeal!90, draw=white, line width=0.35pt] coordinates {
    (May*,1) (Jun,3) (Jul,4) (Aug,17) (Sep,38) (Oct,38) (Nov*,29)
};

\node[font=\sffamily\tiny\bfseries, text=AcadGray, above=1pt] at (axis cs:May*,13) {13};
\node[font=\sffamily\tiny\bfseries, text=AcadNavy, above=1pt] at (axis cs:Jun,119) {119};
\node[font=\sffamily\tiny\bfseries, text=AcadNavy, above=1pt] at (axis cs:Jul,85) {85};
\node[font=\sffamily\tiny\bfseries, text=AcadNavy, above=1pt] at (axis cs:Aug,141) {141};
\node[font=\sffamily\tiny\bfseries, text=AcadNavy, above=1pt] at (axis cs:Sep,208) {208};
\node[font=\sffamily\tiny\bfseries, text=AcadNavy, above=1pt] at (axis cs:Oct,242) {242};
\node[font=\sffamily\tiny\bfseries, text=AcadGray, above=1pt] at (axis cs:Nov*,183) {183};

\draw[-{Stealth[length=1.7mm,width=1.2mm]}, dashed, line width=0.7pt, draw=AcadNavy!80]
    (axis cs:Jun,155) -- (axis cs:Oct,282);
\node[
    rectangle, rounded corners=1.5pt, fill=white, draw=AcadNavy!40, line width=0.45pt,
    font=\sffamily\tiny\bfseries, text=AcadNavy, inner xsep=3.5pt, inner ysep=1.2pt
] at (axis cs:Jul,258) {$2.03\times$ (+19.4\% CMGR)};

\legend{Latent, Agentic, Video, Multimodal, Efficient}
\end{axis}
\end{tikzpicture}
\caption{Monthly volume by track (2026; *partial months).}
\label{fig:bib_monthly}
\end{subfigure}
\hfill
\begin{subfigure}[t]{0.49\textwidth}
\centering
\begin{tikzpicture}
\begin{axis}[
    xbar stacked,
    axis lines*=left,
    width=0.985\linewidth,
    height=5.9cm,
    bar width=12.5pt,
    enlarge y limits=0.14,
    xmin=0, xmax=100,
    xlabel={\scriptsize Primary arXiv Subject Share (\%)},
    xlabel style={font=\sffamily, text=AcadSlate, yshift=2pt},
    symbolic y coords={Efficient,Multimodal,Video,Agentic,Latent},
    ytick=data,
    yticklabel style={font=\sffamily\scriptsize, text=AcadSlate},
    xticklabel style={font=\sffamily\scriptsize, text=AcadSlate},
    xmajorgrids=true,
    grid style={dashed, gray!22},
    legend style={
        at={(0.5,1.03)}, anchor=south, legend columns=3,
        font=\sffamily\tiny, text=AcadSlate, draw=none, fill=none, column sep=5pt
    },
    legend image code/.code={
        \draw[#1, draw=none, rounded corners=0.7pt] (0cm,-0.07cm) rectangle (0.21cm,0.09cm);
    },
    axis line style={draw=AcadSlate!75, line width=0.6pt},
    tick style={draw=AcadSlate!75, line width=0.5pt},
    after end axis/.code={
        \node[font=\sffamily\tiny\bfseries, text=white] at (axis cs:23.24,Latent) {46.5};
        \node[font=\sffamily\tiny\bfseries, text=white] at (axis cs:53.52,Latent) {14.1};
        \node[font=\sffamily\tiny\bfseries, text=white] at (axis cs:67.60,Latent) {14.1};
        \node[font=\sffamily\tiny\bfseries, text=white] at (axis cs:17.78,Agentic) {35.6};
        \node[font=\sffamily\tiny\bfseries, text=white] at (axis cs:53.55,Agentic) {36.0};
        \node[font=\sffamily\tiny\bfseries, text=AcadNavy] at (axis cs:93.09,Agentic) {13.8};
        \node[font=\sffamily\tiny\bfseries, text=white] at (axis cs:44.13,Video) {88.3};
        \node[font=\sffamily\tiny\bfseries, text=white] at (axis cs:26.01,Multimodal) {52.0};
        \node[font=\sffamily\tiny\bfseries, text=white] at (axis cs:60.43,Multimodal) {16.8};
        \node[font=\sffamily\tiny\bfseries, text=white] at (axis cs:76.32,Multimodal) {11.8};
        \node[font=\sffamily\tiny\bfseries, text=white] at (axis cs:38.85,Efficient) {77.7};
        \node[font=\sffamily\tiny\bfseries, text=white] at (axis cs:88.07,Efficient) {8.5};
    }
]
\addplot+[xbar, fill=AcadNavy!88, draw=white, line width=0.35pt] coordinates {
    (46.48,Latent) (35.56,Agentic) (88.26,Video) (52.02,Multimodal) (77.69,Efficient)
};
\addplot+[xbar, fill=AcadBlue!82, draw=white, line width=0.35pt] coordinates {
    (14.08,Latent) (35.98,Agentic) (6.09,Video) (16.82,Multimodal) (6.15,Efficient)
};
\addplot+[xbar, fill=AcadAmber!88, draw=white, line width=0.35pt] coordinates {
    (14.08,Latent) (2.09,Agentic) (1.74,Video) (1.56,Multimodal) (8.46,Efficient)
};
\addplot+[xbar, fill=AcadPlum!82, draw=white, line width=0.35pt] coordinates {
    (8.45,Latent) (6.69,Agentic) (0.87,Video) (11.84,Multimodal) (2.31,Efficient)
};
\addplot+[xbar, fill=AcadTeal!82, draw=white, line width=0.35pt] coordinates {
    (8.45,Latent) (5.86,Agentic) (0.87,Video) (8.10,Multimodal) (4.62,Efficient)
};
\addplot+[xbar, fill=AcadGray!45, draw=white, line width=0.35pt] coordinates {
    (8.46,Latent) (13.82,Agentic) (2.17,Video) (9.66,Multimodal) (0.77,Efficient)
};

\legend{\texttt{cs.CV}, \texttt{cs.AI}, \texttt{cs.RO}, \texttt{cs.CL}, \texttt{cs.LG}, Other}
\end{axis}
\end{tikzpicture}
\caption{Primary arXiv subject distribution ($\chi^2 = 254.15$).}
\label{fig:bib_subjects}
\end{subfigure}
\caption{Temporal dynamics and disciplinary structure of the 991-paper 2026 tracked corpus (strictly unique primary track assignments). \textbf{(a)}~Across the five complete calendar months (June--October 2026), unique monthly submissions moved from 119 (June) to 85 (July), then climbed to 141, 208, and 242 ($2.03\times$, $19.4\%$ endpoint CMGR; $1.55\times$ after arXiv sequence-proxy normalization); May* covers May 29--31 and Nov* covers November 1--25. \textbf{(b)}~Contingency analysis ($N=991$) rejects track--subject independence ($\chi^2 = 254.15$, $\mathrm{df}=20$, $p < 10^{-40}$, no larger statistic in 10,000 permutations, Cram\'er's $V = 0.253$), showing elevated \texttt{cs.RO} shares in Latent (14.1\%, $z=+5.00$) and Efficient (8.5\%, $z=+3.27$) tracks.}
\label{fig:bibliometrics}
\end{figure}

%% file: figures/fig_ecosystem_metrics.tex
\begin{figure}[!htb]
\centering
\begin{subfigure}[t]{0.51\textwidth}
\centering
\begin{tikzpicture}
\begin{axis}[
    ybar=2.5pt,
    axis lines*=left,
    width=\textwidth,
    height=5.6cm,
    bar width=8.5pt,
    enlarge x limits=0.14,
    ymin=0, ymax=84,
    ylabel={\scriptsize Relative Share (\%)},
    ylabel style={font=\sffamily, text=AcadSlate, yshift=-2pt},
    symbolic x coords={Multi.,Agentic,Video,Effic.,Latent},
    xtick=data,
    xticklabel style={font=\sffamily\scriptsize, text=AcadSlate},
    yticklabel style={font=\sffamily\scriptsize, text=AcadSlate},
    ymajorgrids=true,
    grid style={dashed, gray!22},
    nodes near coords={\pgfmathprintnumber[fixed,fixed zerofill,precision=1]{\pgfplotspointmeta}},
    nodes near coords style={font=\sffamily\tiny, text=AcadSlate, anchor=south, yshift=0.8pt},
    legend style={
        at={(0.5,1.03)}, anchor=south, legend columns=2,
        font=\sffamily\tiny, text=AcadSlate, draw=none, fill=none, column sep=6pt
    },
    legend image code/.code={
        \draw[#1, draw=none, rounded corners=0.7pt] (0cm,-0.07cm) rectangle (0.21cm,0.09cm);
    },
    axis line style={draw=AcadSlate!75, line width=0.6pt},
    tick style={draw=AcadSlate!75, line width=0.5pt}
]
\addplot+[fill=AcadNavy!88, draw=none, rounded corners=0.8pt] coordinates {
    (Multi.,32.4) (Agentic,24.1) (Video,23.2) (Effic.,13.1) (Latent,7.2)
};
\addplot+[fill=AcadAmber!90, draw=none, rounded corners=0.8pt,
    point meta=explicit symbolic,
    nodes near coords={\pgfplotspointmeta}
] coordinates {
    (Multi.,23.4) [23.4] (Agentic,70.2) [70.2] (Video,5.8) [5.8] (Effic.,0.05) [0.05] (Latent,0.54) [0.54]
};

\node[
    rectangle, rounded corners=1.5pt, fill=AcadAmber!10, draw=AcadAmber!55, line width=0.45pt,
    font=\sffamily\tiny\bfseries, text=AcadAmber!90!black, inner xsep=3.5pt, inner ysep=1.5pt,
    align=center
] at (axis cs:Effic.,50) {$2.31\times$ HHI gap\\[-1pt]\normalfont Latent+Effic.\ $=0.59\%$ stars};

\legend{Papers ($\mathrm{HHI}=0.239$), GitHub Stars ($\mathrm{HHI}=0.551$)}
\end{axis}
\end{tikzpicture}
\caption{Paper share vs.\ GitHub star share across tracks.}
\label{fig:eco_stars}
\end{subfigure}
\hfill
\begin{subfigure}[t]{0.47\textwidth}
\centering
\begin{tikzpicture}
\begin{axis}[
    ybar=2.5pt,
    axis lines*=left,
    width=\textwidth,
    height=5.6cm,
    bar width=8.5pt,
    enlarge x limits=0.14,
    ymin=0, ymax=14.2,
    ylabel={\scriptsize Share of Indexed Papers (\%)},
    ylabel style={font=\sffamily, text=AcadSlate, yshift=-2pt},
    symbolic x coords={Multi.,Agentic,Video,Effic.,Latent},
    xtick=data,
    xticklabel style={font=\sffamily\scriptsize, text=AcadSlate},
    yticklabel style={font=\sffamily\scriptsize, text=AcadSlate},
    ymajorgrids=true,
    grid style={dashed, gray!22},
    nodes near coords={\pgfmathprintnumber[fixed,fixed zerofill,precision=1]{\pgfplotspointmeta}},
    nodes near coords style={font=\sffamily\tiny, text=AcadSlate, anchor=south, yshift=0.8pt},
    legend style={
        at={(0.5,1.03)}, anchor=south, legend columns=2,
        font=\sffamily\tiny, text=AcadSlate, draw=none, fill=none, column sep=6pt
    },
    legend image code/.code={
        \draw[#1, draw=none, rounded corners=0.7pt] (0cm,-0.07cm) rectangle (0.21cm,0.09cm);
    },
    axis line style={draw=AcadSlate!75, line width=0.6pt},
    tick style={draw=AcadSlate!75, line width=0.5pt}
]
\addplot+[fill=AcadTeal!88, draw=none, rounded corners=0.8pt] coordinates {
    (Multi.,10.0) (Agentic,11.0) (Video,2.5) (Effic.,0.8) (Latent,2.8)
};
\addplot+[fill=AcadPlum!78, draw=none, rounded corners=0.8pt] coordinates {
    (Multi.,8.5) (Agentic,2.0) (Video,0.5) (Effic.,0.0) (Latent,2.8)
};

\draw[dashed, line width=0.65pt, draw=AcadTeal!85] (axis cs:Multi.,6.2) -- (axis cs:Latent,6.2);
\node[
    rectangle, rounded corners=1.2pt, fill=white, inner xsep=2.5pt, inner ysep=0.8pt,
    font=\sffamily\tiny, text=AcadTeal!90!black, anchor=south east
] at (axis cs:Latent,6.4) {Corpus avg.\ (6.2\%)};

\legend{Linked Code URL, HF Daily Featured}
\end{axis}
\end{tikzpicture}
\caption{Public code-link and HF Daily rates (801 doc rows).}
\label{fig:eco_code}
\end{subfigure}
\caption{Open-source star concentration and ingestion-time metadata rates. \textbf{(a)}\hspace{0.3em}Track-level star concentration ($\mathrm{HHI}_{\mathrm{stars}} = 0.551$; repository $\mathrm{Gini} = 0.798$) is $2.31\times$ higher than publication concentration ($\mathrm{HHI}_{\mathrm{papers}} = 0.239$), with Agentic Vision absorbing 70.2\% of track-attributed stars while Latent (0.54\%) and Efficient (0.05\%) lag sharply. \textbf{(b)}\hspace{0.3em}Descriptive ingestion-time code-link and HF Daily Featured rates across displayed track-table rows ($n=801$; dashed line shows 6.2\% display mean). Because live metadata extraction began on October 26, these display-table percentages are confounded by recency; live-window October--November rates ($n=425$) are reported with Wilson 95\% CIs in Section~\ref{sec:empirical}.}
\label{fig:ecosystem_metrics}
\end{figure}
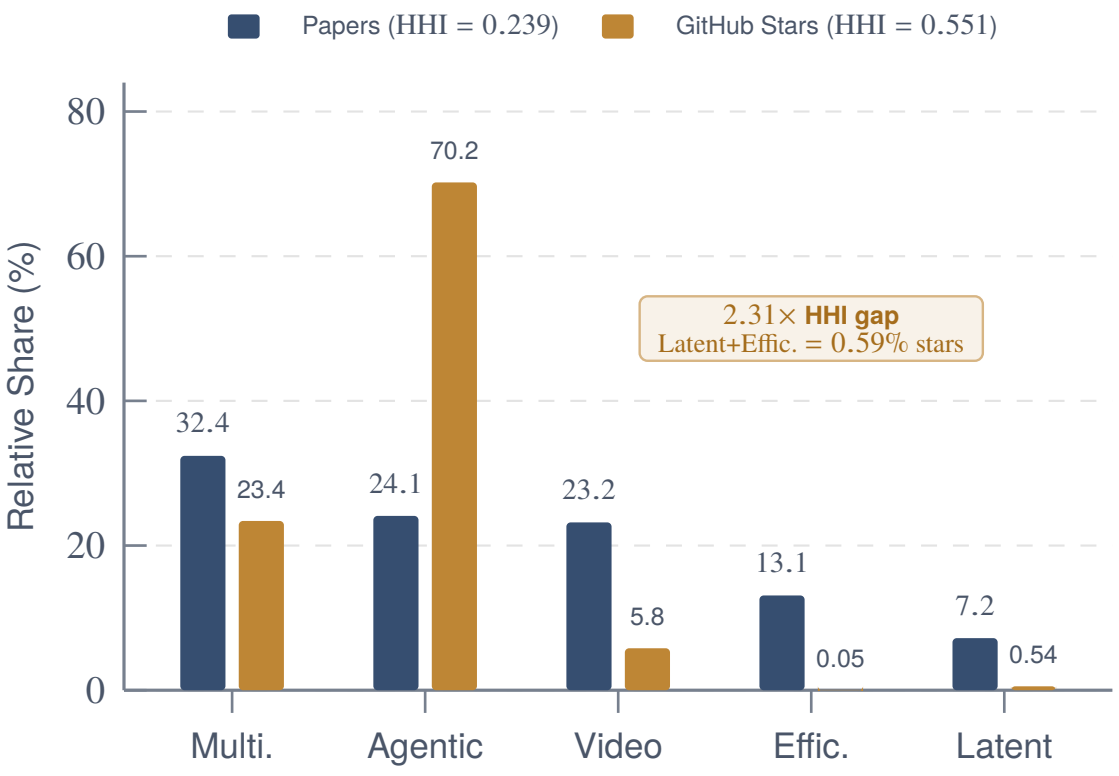
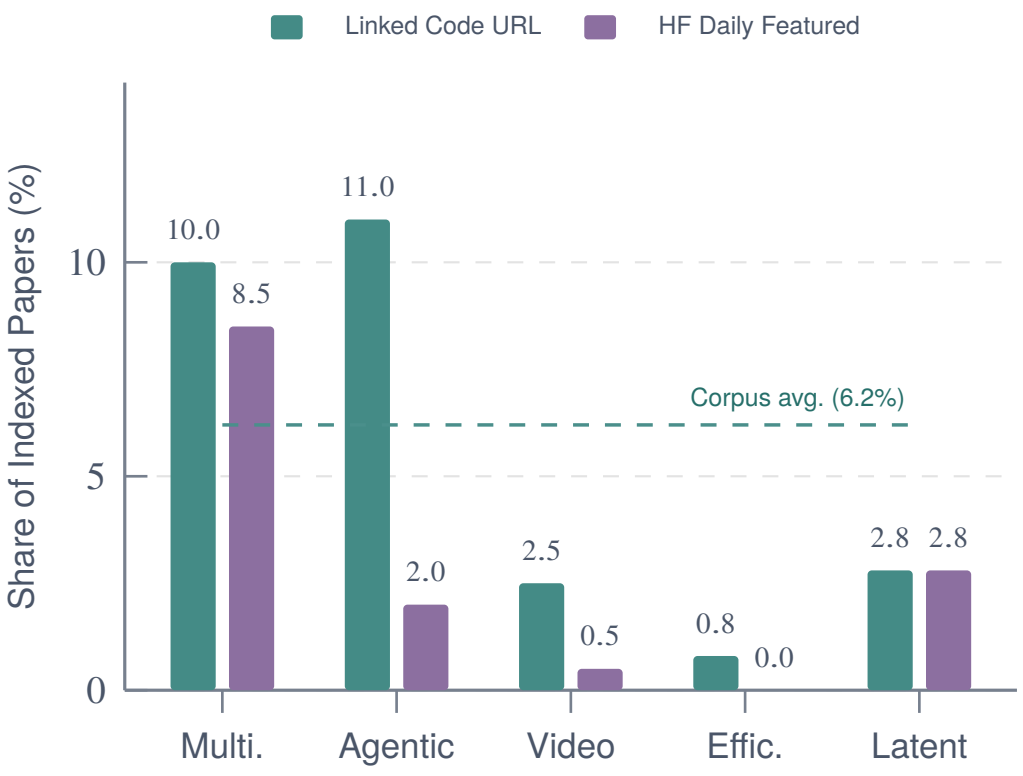

%% file: sections/04_multimodal_foundations.tex
\section[Multimodal Foundations]{Multimodal Reasoning Foundations: Credit Assignment and Grounded Post-Training}
\label{sec:multimodal}

Stage~I of the visual reasoning progression tackles the most fundamental question: \textbf{how do we ensure a model both encodes fine-grained visual evidence cleanly and learns from genuine pixel cues rather than linguistic guessing?} Multimodal Reasoning Foundations (321 tracked 2026 papers, 32.4\%) supply the pretrained architectures, post-training algorithms, and verification models that populate $R_{\mathrm{out}}$ and $R_{\mathrm{vis}}$ in Equation~\eqref{eq:unified_obj}. Following chain-of-thought prompting~\cite{wei2022cot}, process supervision~\cite{lightman2024verify}, systematic pre-training ablations (\textsc{MM1}~\cite{mckinzie2024mm1}), and scaled open-weight backbones with dynamic high-resolution and native temporal encoding (\textsc{InternVL2.5}~\cite{chen2024internvl25}, \textsc{Qwen2.5-VL}~\cite{bai2025qwen25vl}), the early-2025 post-training wave ported Reinforcement Learning with Verifiable Rewards (RLVR)~\cite{lambert2024tulu3,deepseek2025r1} and Group Relative Policy Optimization (GRPO)~\cite{shao2024deepseekmath} to vision---spanning verifiable open-vocabulary perception rewards (\textsc{Visual-RFT}~\cite{liu2025visualrft}), cold-start CoT with progressive thinking suppression (\textsc{Vision-R1}~\cite{huang2025visionr1}), large-scale multimodal rule-based RL (\textsc{MM-Eureka}~\cite{meng2025mmeureka}), cross-modal formalization (\textsc{R1-Onevision}~\cite{yang2025r1onevision}), and slow-thinking forced reflection (\textsc{VL-Rethinker}~\cite{wang2025vlrethinker}).

\paragraph{Pre-Encoder Perceptual Bottlenecks: Vision Backbones and Resolution Scaling.}
Before post-training or decoding even begins, upstream visual encoding imposes a hard perceptual ceiling on $I(\hat{y}; X \mid q)$ (Figure~\ref{fig:pre_encoder}). Two architectural choices dominate this front-end bottleneck: (i) \emph{pretraining objective mismatch}---language-aligned contrastive encoders (\textsc{CLIP}~\cite{radford2021clip}, \textsc{SigLIP}~\cite{zhai2023siglip}) optimize global caption similarity and discard fine-grained spatial orientation, low-level geometry, and dense local texture (contributing to \textsc{BLINK}-style perceptual failures~\cite{fu2024blink}), prompting hybrid fusion with self-supervised dense visual representations (\textsc{DINOv2}~\cite{oquab2024dinov2}, iterative refinement in \textsc{loopxDINO}~\cite{an2026loopxdino}) and hybrid convolutional--attention encoders (\textsc{FastVLM}~\cite{vasu2024fastvlm}); and (ii) \emph{resolution scaling geometry}---dynamic multi-crop tiling (\textsc{InternVL2.5}~\cite{chen2024internvl25}) elevates local pixel acuity but introduces \emph{cross-tile boundary fragmentation} that severs global chart axes and multi-object layouts across patch seams, whereas native dynamic-resolution ViTs with windowed attention and 2D Rotary Position Embeddings (\textsc{Qwen2.5-VL}~\cite{bai2025qwen25vl}) preserve contiguous spatial topology without tile-seam artifacts. Even with high-acuity front-end encoding, however, transferring text-domain outcome-only RLVR directly to visual tasks exposes a structural credit-assignment failure.

\input{figures/fig_pre_encoder}

\subsection{Gradient Attribution Imbalance Under Outcome-Only Multimodal RLVR}

\begin{intuition}[Why Outcome-Only RLVR Fails on Vision (Proposition~\ref{prop:rlvr})]
Rewarding a lucky guess reinforces guessing, not seeing. On multiple-choice or prior-heavy visual questions, whenever a model's trajectory is insensitive to visual features and guesses right at a rate exceeding its baseline accuracy ($p_{\mathrm{prior}} > \bar{r}$), outcome-only RLVR assigns net positive advantage to language-prior trajectories while those ungrounded rollouts contribute zero first-order gradient to the visual pathway.
\end{intuition}

\begin{proposition}[Gradient Attribution Imbalance in Outcome-Only RLVR]
\label{prop:rlvr}
Fix a prompt $(X, q)$ and consider a factored multimodal policy $\pi_\theta(z, \hat{y} \mid X, q) = p_{\theta_{\mathrm{dec}}}\bigl(z, \hat{y} \mid \phi_{\theta_{\mathrm{vis}}}(X), q\bigr)$ optimized with binary outcome-only reward $r(\hat{y}, y^*) = \mathbb{I}[\hat{y} = y^*]$ ($R_{\mathrm{vis}} \equiv 0$) and prompt-centered advantage $\hat{A}(\xi) = r(\hat{y}, y^*) - \bar{r}_q$, where $\bar{r}_q = \E_{\xi \sim \pi_\theta(\cdot \mid X, q)}[r(\hat{y}, y^*)] \in (0, 1)$. Let $\mathcal{U}$ denote the event that a trajectory $\xi$ is \emph{locally visually insensitive}---formally,
\[
    \nabla_{\phi} \log p_{\theta_{\mathrm{dec}}}(z, \hat{y} \mid \phi, q)\Big|_{\phi = \phi_{\theta_{\mathrm{vis}}}(X)} \;=\; \mathbf{0}
\]
---assuming $\PP(\mathcal{U} \mid X, q) > 0$, and let $p_{\mathrm{prior}}(q) = \PP(r = 1 \mid \mathcal{U}, X, q) \in [0, 1]$ denote its conditional guessing accuracy. Then:
\begin{enumerate}[leftmargin=1.6em, itemsep=1pt]
    \item For every trajectory $\xi \in \mathcal{U}$, the score-function gradient vanishes identically for visual encoder parameters ($\nabla_{\theta_{\mathrm{vis}}} \log \pi_\theta(\xi) = \mathbf{0}$), whereas language decoder parameters may retain non-zero score gradients $\nabla_{\theta_{\mathrm{dec}}} \log p_{\theta_{\mathrm{dec}}}(z, \hat{y} \mid \phi, q)$;
    \item Combining correct ($\mathcal{U} \cap \{r=1\}$) and incorrect ($\mathcal{U} \cap \{r=0\}$) rollouts given $(X, q)$, the net expected advantage mass carried by visually insensitive trajectories equals
    \begin{equation}
    \label{eq:rlvr_net_mass}
        \E\bigl[\hat{A}(\xi)\,\mathbb{I}[\xi \in \mathcal{U}] \mid X, q\bigr] \;=\; \PP(\mathcal{U} \mid X, q)\,\bigl(p_{\mathrm{prior}}(q) - \bar{r}_q\bigr).
    \end{equation}
    Under idealized replicator dynamics or a tabular natural policy-gradient update satisfying $\Delta \pi(\xi) \propto \pi(\xi)\hat{A}(\xi)$, the probability mass change of the fixed trajectory subset $\mathcal{U}$ satisfies $\Delta \PP(\mathcal{U} \mid X, q) \propto \mathrm{Cov}(\mathbb{I}[\xi \in \mathcal{U}],\,\allowbreak \hat{A}(\xi) \mid X, q) = \PP(\mathcal{U} \mid X, q)(p_{\mathrm{prior}}(q) - \bar{r}_q)$ (since $\E[\hat{A} \mid X, q] = 0$), strictly increasing $\PP(\mathcal{U} \mid X, q)$ whenever $p_{\mathrm{prior}}(q) > \bar{r}_q$, while trajectories in $\mathcal{U}$ contribute zero first-order gradient to $\theta_{\mathrm{vis}}$. For a general shared-parameter neural decoder ($\theta_{\mathrm{dec}}$) (or unpreconditioned Euclidean softmax updates), each trajectory's scalar advantage $\hat{A}(\xi)$ is weighted by its parameter-space score vector $\nabla_{\theta_{\mathrm{dec}}} \log \pi_\theta(\xi \mid X, q)$ (which can reweight, cancel, or misalign across trajectories), so Proposition~\ref{prop:rlvr} strictly establishes positive net advantage mass on $\mathcal{U}$ and zero first-order visual-gradient contribution from $\xi \in \mathcal{U}$, while actual shortcut reinforcement in deep decoders remains an empirically documented risk~\cite{liu2026ablatednegatives,bi2026persistence}.
\end{enumerate}
\end{proposition}

\begin{proof}
By the chain rule on the factored policy, the score-function gradient decomposes into two parameter blocks:
\[
    \nabla_{\theta_{\mathrm{vis}}} \log \pi_\theta(\xi) = \Bigl(\frac{\partial \phi_{\theta_{\mathrm{vis}}}(X)}{\partial \theta_{\mathrm{vis}}}\Bigr)^\top \nabla_{\phi} \log p_{\theta_{\mathrm{dec}}}(z, \hat{y} \mid \phi, q),
    \qquad
    \nabla_{\theta_{\mathrm{dec}}} \log \pi_\theta(\xi) = \nabla_{\theta_{\mathrm{dec}}} \log p_{\theta_{\mathrm{dec}}}(z, \hat{y} \mid \phi, q).
\]
On the locally insensitive event $\mathcal{U}$, $\nabla_{\phi} \log p_{\theta_{\mathrm{dec}}} = \mathbf{0}$ immediately implies $\nabla_{\theta_{\mathrm{vis}}} \log \pi_\theta(\xi) = \mathbf{0}$. Conditioning on $(X, q)$ and decomposing over $r \in \{0, 1\}$ gives
\begin{align*}
    \E\bigl[\hat{A}(\xi)\,\mathbb{I}[\xi \in \mathcal{U}] \mid X, q\bigr]
    &= \PP(\mathcal{U} \cap \{r=1\} \mid X, q)(1 - \bar{r}_q) \;+\; \PP(\mathcal{U} \cap \{r=0\} \mid X, q)(-\bar{r}_q) \\
    &= \PP(\mathcal{U} \mid X, q)\Bigl[p_{\mathrm{prior}}(q)(1 - \bar{r}_q) - \bigl(1 - p_{\mathrm{prior}}(q)\bigr)\bar{r}_q\Bigr]
    \;=\; \PP(\mathcal{U} \mid X, q)\,\bigl(p_{\mathrm{prior}}(q) - \bar{r}_q\bigr).
\end{align*}
Because $\E[\hat{A}(\xi) \mid X, q] = 0$, this expectation equals $\mathrm{Cov}(\mathbb{I}[\xi \in \mathcal{U}], \hat{A}(\xi) \mid X, q)$. Under idealized replicator dynamics or a tabular natural policy-gradient update satisfying $\Delta \pi(\xi) \propto \pi(\xi)\hat{A}(\xi)$, summing over the fixed subset $\xi \in \mathcal{U}$ yields $\Delta \PP(\mathcal{U} \mid X, q) \propto \PP(\mathcal{U} \mid X, q)(p_{\mathrm{prior}}(q) - \bar{r}_q) > 0$ whenever $p_{\mathrm{prior}}(q) > \bar{r}_q$, while $\nabla_{\theta_{\mathrm{vis}}}\log\pi_\theta(\xi) = \mathbf{0}$ for every $\xi \in \mathcal{U}$ (contributing zero first-order gradient to $\theta_{\mathrm{vis}}$).
\end{proof}

\paragraph{Diagnostic implication.}
For a chart, compare the same answer trace under an original and a label-swapped legend. The local derivative in Proposition~\ref{prop:rlvr} concerns an infinitesimal change in features. A finite edit can cross a decision boundary even when that derivative vanishes. Report both the gradient diagnostic and paired correctness before attributing a training effect to grounding.

\begin{remark}[Weak Visual Sensitivity, High-Prior Subsets, Frozen Encoders, Early-Fusion Native MLLMs, and Practical GRPO]
\label{rem:weak_vis}
Proposition~\ref{prop:rlvr} highlights five practical subtleties: (i)~\emph{high-prior shortcut subsets}---even when aggregate blind guessing sits below baseline accuracy ($p_{\mathrm{prior}} < \bar{r}$, e.g., $0.25$ on 4-way multiple choice vs.\ $\bar{r}=0.60$, making total net mass on $\mathcal{U}$ negative), any positive-mass visually insensitive subset $\mathcal{U}_s \subset \mathcal{U}$ whose textual shortcut rate satisfies $p_{\mathrm{prior}}(\mathcal{U}_s) > \bar{r}$ still carries strictly positive net expected advantage mass while contributing zero first-order gradient to $\theta_{\mathrm{vis}}$; (ii)~\emph{weak dependence}---when $\|\nabla_\phi \log p_{\theta_{\mathrm{dec}}}(\xi)\|_2 \le \varepsilon$ with bounded encoder Jacobian $\|\partial \phi / \partial \theta_{\mathrm{vis}}\|_{\mathrm{op}} \le L_\phi$, visual updates satisfy $\|\nabla_{\theta_{\mathrm{vis}}} \log \pi_\theta(\xi)\|_2 \le L_\phi \varepsilon$, biasing first-order updates toward language-prior trajectories whenever $L_\phi \varepsilon \ll \|\nabla_{\theta_{\mathrm{dec}}} \log \pi_\theta(\xi)\|_2$; (iii)~\emph{frozen encoders}---many RLVR pipelines freeze $\theta_{\mathrm{vis}}$ intentionally and learn grounding via decoder cross-attention, yet local insensitivity to $\phi$ still deprives visual-attention pathways inside $\theta_{\mathrm{dec}}$ of grounding credit; (iv)~\emph{early-fusion native MLLMs}---even in monolithic early-fusion or any-to-any architectures without a separate vision encoder (where raw patches or discrete visual tokens enter a shared Transformer directly), the same structural imbalance persists: whenever a trajectory has vanishing sensitivity to the input visual patch/token embeddings ($\nabla_{e_{\mathrm{vis}}} \log \pi_\theta(\xi) = \mathbf{0}$), visual patch-projection weights and image-attending pathways receive zero first-order credit from those insensitive trajectories while text-conditioned pathways still absorb positive net advantage mass whenever $p_{\mathrm{prior}}(q) > \bar{r}_q$; and (v)~\emph{finite-group GRPO}---practical GRPO replaces population $\bar{r}$ with an empirical group mean, normalizes by within-group standard deviation, and adds importance-ratio clipping plus KL regularization~\cite{shao2024deepseekmath}; the directional sign of Equation~\eqref{eq:rlvr_net_mass} persists whenever blind shortcut rollouts outperform the group average.
\end{remark}

Proposition~\ref{prop:rlvr} and Remark~\ref{rem:weak_vis} organize three empirical diagnoses reported in late-2026 literature. \citet{cho2026wrongmodule} show empirically that standard GRPO misallocates policy updates across vision encoders, projectors, and language backbones, resolving this through \emph{module-specific policy optimization}. \citet{bi2026persistence} further show that visual sensitivity alone does not guarantee \emph{claim retractability}: models frequently persist in hallucinated claims even when visual evidence contradicts them, motivating persistence-aware credit assignment. Meanwhile, \textsc{TIGER}~\cite{lau2026tiger} identifies the \emph{reasoning-access gap}, showing that visual features may encode task-relevant facts internally yet remain inaccessible to language decoding during multi-step reasoning.

\subsection{Principled Mechanisms for Visually Grounded Optimization}
To restore non-zero visual credit ($R_{\mathrm{vis}} \neq 0$) and counter the ungrounded regime of Proposition~\ref{prop:rlvr}, post-training has progressed from grading only final answers (outcome-only GRPO), to contrasting predictions against counterfactual images, to weighting tokens and intermediate steps against visual evidence. Recent methods pair counterfactual data synthesis (Figure~\ref{fig:data_flywheel}) with these three generations of RLVR advantage estimators (contrasted alongside visual token pruning operators in Section~\ref{sec:efficient}, Figure~\ref{fig:operators}(A)):
\begin{equation}
\label{eq:rlvr_operators}
    \underbrace{\hat{A}(\xi) = r - \bar{r}}_{\text{Outcome-Only GRPO}}
    \;\;\longrightarrow\;\;
    \underbrace{\hat{A}(\xi) + \alpha\,\Delta_{\mathrm{cf}}(\xi)}_{\text{Counterfactual Grounding}}
    \;\;\longrightarrow\;\;
    \underbrace{w_t^{\mathrm{vis}}(\xi)\,\hat{A}(\xi) + \beta\,r_t^{\mathrm{PRM}}(z_t, o_t)}_{\text{Token-Level \& Relational PRM Credit}},
\end{equation}
where $\Delta_{\mathrm{cf}}(\xi)$ contrasts log-likelihoods against image-ablated counterfactuals, $w_t^{\mathrm{vis}}(\xi)$ reweights individual tokens by perceptual grounding attribution, and $r_t^{\mathrm{PRM}}$ supplies step-level relational verification. Across the corpus, these algorithmic advances organize into five complementary pillars (Table~\ref{tab:multimodal_methods}):

\paragraph{1. Counterfactual Visual Regularization and On-Policy Distillation.}
A direct implication of Proposition~\ref{prop:rlvr} is that ungrounded trajectories $\mathcal{U}$ can be penalized by contrasting policy likelihoods under original versus counterfactual visual inputs, $\Delta_{\mathrm{cf}}(\xi) = \log \pi_\theta(\xi \mid X, q) - \log \pi_\theta(\xi \mid \tilde{X}, q)$. Recent works operationalize this principle via evidence-ablated negative images~\cite{liu2026ablatednegatives}, deceptive contextual augmentations (\textsc{MIRA}~\cite{yin2026mira}), visual counterfactual on-policy distillation (\textsc{VC-OPD}~\cite{feng2026vcopd}), observation-aligned multi-teacher distillation (\textsc{Reframe}~\cite{yuan2026reframe}), and dual-level visual cue anchoring~\cite{song2026anchoring}.

\begin{table}[!htb]
\centering
\caption{Comparative synthesis of post-training and architectural paradigms within Multimodal Reasoning Foundations.}
\label{tab:multimodal_methods}
\footnotesize
\setlength{\tabcolsep}{4.5pt}
\renewcommand{\arraystretch}{1.14}
\begin{tabularx}{\textwidth}{L{2.65cm} L{3.55cm} L{3.55cm} Y}
\toprule
\thdr{Paradigm} & \thdr{Mechanism Addressing $R_{\mathrm{vis}}$} & \thdr{Representative Works} & \thdr{Remaining Limitations} \\
\midrule
Module-Aware \& Counterfactual RLVR & Separate $(\theta_{\mathrm{vis}}, \theta_{\mathrm{dec}})$ updates; penalize image-ablated invariance & \citet{cho2026wrongmodule}, \citet{bi2026persistence}, \citet{liu2026ablatednegatives}, \textsc{MIRA}~\cite{yin2026mira}, \mbox{\textsc{VC-OPD}}~\cite{feng2026vcopd} & Cost of generating faithful counterfactual visual negatives \\
\addlinespace[2pt]
Token / Evidence Credit Assignment & Per-token visual grounding weights and reward-gated distillation & \citet{zhang2026tokenadvantage}, \citet{zhang2026pairwiserlvr}, \textsc{ViCARD}~\cite{huang2026vicard}, \textsc{RAVEC}~\cite{yang2026ravec} & Sensitivity to noisy visual attribution estimators \\
\addlinespace[2pt]
Relational \& Calibrated PRMs & Step-level relational verification and ambiguity abstention & \textsc{RelPRM}~\cite{zhang2026relprm}, \textsc{HumblePRM}~\cite{reddy2026humbleprm}, \citet{sathish2026selfverif} & Verifier compute overhead; reward model distribution shift \\
\addlinespace[2pt]
Interleaved \& Omni-Modal Reasoning & Sparse mid-chain visual updates, visual imagination, audio--video unification & \textsc{VAPOR}~\cite{su2026vapor}, \textsc{ThinkMorph-SSL}~\cite{gu2026thinkmorph}, \textsc{AVTR}~\cite{shen2026avtr}, \textsc{WeMM-Video}~\cite{tang2026wemmvideo} & Generative error propagation~\cite{yu2026imggenreasoning}; omni-modal alignment cost \\
\addlinespace[2pt]
Verifiable Data \& Gym Synthesis & Drive $I(y^*; q) \to 0$ via code rendering, OS state checks \& scene-graph QA & \mbox{\textsc{VBVR-Pro}}~\cite{xu2026vbvrpro}, \textsc{DeskForge}~\cite{gurbuz2026deskforge}, \mbox{\textsc{MAI-GYM}~\cite{tong2026maigym}} & Sim-to-real visual gap; sandbox maintenance cost \\
\bottomrule
\end{tabularx}
\end{table}

\paragraph{2. Token-Level and Evidence-Aligned Credit Assignment.}
Rather than assigning a uniform scalar advantage $\hat{A}(\xi)$ to every token in a trajectory, \citet{zhang2026tokenadvantage} weight updates by token-level perception-grounded advantage estimation, while \citet{zhang2026pairwiserlvr} combine pairwise token contrast with adaptive trajectory confidence. \textsc{ViCARD}~\cite{huang2026vicard} implements reward-gated visual credit distillation, \textsc{RAVEC}~\cite{yang2026ravec} aligns rewards with explicit visual evidence correction, and \citet{jiang2026structuredgrounding} apply perceptual RL over structured chart and tabular groundings.

\paragraph{3. Relational and Calibrated Process Reward Models.}
Conventional visual PRMs often detect arithmetic slips while endorsing perceptually false premises. \textsc{RelPRM}~\cite{zhang2026relprm} grounds step-level verification in relational visual evidence, whereas \textsc{HumblePRM}~\cite{reddy2026humbleprm} trains PRMs for calibrated abstention when visual evidence is genuinely ambiguous. Complementarily, \citet{sathish2026selfverif} use RL to elicit native self-verification directly within multimodal reasoning policies.

\paragraph{4. Interleaved Refocusing, Native Unified Architectures, and Synthetic Data Flywheels.}
A complementary architectural thread relaxes single-pass encoding by enabling mid-chain visual updates: \textsc{VAPOR}~\cite{su2026vapor} performs sparse visual updates during reasoning, \citet{yu2026stagestostates} and \citet{chen2026lookbefore} unify state-based iterative and implicit visual pre-thinking, \citet{wang2026lookahead} use lookahead prediction for adaptive visual refocusing, and \textsc{DRT}~\cite{xu2026drt} constructs dense grounded traces. Interleaved image--text reasoners such as \textsc{ThinkMorph-SSL}~\cite{gu2026thinkmorph} and \textsc{AVTR}~\cite{shen2026avtr} incorporate visual imagination, while \citet{luo2026mentalimagery} diagnose and cure latent collapse in mental imagery. Importantly, \citet{yu2026imggenreasoning} provide a disciplined empirical boundary: auxiliary image generation reliably improves spatial and geometric manipulation tasks, yet often degrades fine-grained recognition due to generative error propagation. Across broader modalities, \textsc{WeMM-Video}~\cite{tang2026wemmvideo}, text-centric omni-modal post-training~\cite{cheng2026omnitext}, \textsc{ReMo} token compression~\cite{yoo2026remo}, cross-modal visual reasoning distillation~\cite{yang2026distilling}, and difficulty-aware metacognitive routing (\textsc{ThinkWise}~\cite{zhou2026thinkwise}) extend these foundations toward omni-modal deployment.

\paragraph{5. Verifiable Data and Gym Synthesis Kernels.}
At the pretraining and data-engine level, two structural shifts condition downstream visual reasoning: (i) \emph{native unified multimodal architectures}---contrasting discrete visual-token autoregressive backbones against hybrid continuous-feature and diffusion backbones---determine whether continuous visual states $\Feat$ can be manipulated without quantization loss (Section~\ref{sec:latent}); and (ii) \emph{verifiable synthetic data and environment flywheels} attack linguistic prior dominance (Equation~\eqref{eq:grounding_deficit}) at its source by constructing training distributions where query-only mutual information approaches zero ($I(y^*; q) \approx 0$). Operationally, high-signal visual RLVR corpora converge on three synthesis kernels (Figure~\ref{fig:data_flywheel}):
\begin{itemize}[leftmargin=1.5em, itemsep=1pt]
    \item \emph{Programmatic Rendering Engines:} Specifying charts, geometric proofs, or visual puzzles in executable code (Python/Matplotlib/3D renderers) prior to pixel rendering yields exact intermediate step truth and zero-cost counterfactual negative images $\tilde{X}$ via single-parameter mutations (\textsc{VBVR-Pro}~\cite{xu2026vbvrpro});
    \item \emph{Executable State Sandboxes:} Evaluating interactive GUI or workspace trajectories directly against live OS filesystems, DOM trees, or simulator states eliminates fallible LLM-as-a-judge noise (\textsc{OSWorld}~\cite{xie2024osworld}, \textsc{DeskForge}~\cite{gurbuz2026deskforge}, \textsc{MAI-GYM}~\cite{tong2026maigym}, \textsc{MedUIGym}~\cite{qiao2026meduigym}); and
    \item \emph{Perception-to-Reasoning Reverse Synthesis:} Extracting dense bounding boxes, OCR spans, and relational scene graphs to reverse-construct multi-hop grounded questions and hard perceptual negatives (\textsc{MIRA}~\cite{yin2026mira}, \textsc{DRT}~\cite{xu2026drt}).
\end{itemize}

\input{figures/fig_data_flywheel}

\begin{remark}[Multimodal Reasoning Alignment Tax]
\label{rem:alignment_tax}
Scaling domain-specific visual RLVR (e.g., on mathematical diagrams or scientific plots) frequently induces an \emph{alignment tax}: heavy outcome-driven post-training can degrade general-purpose VQA, fine-grained visual recognition, and instruction following, while encouraging reward hacking against brittle string or bounding-box verifiers~\cite{huang2025visionr1,wang2026vericua,yu2026imggenreasoning}. Preserving broad perceptual competence alongside deep reasoning requires balancing mixed-domain multi-task RL curricula, KL-divergence anchoring to base visual-instruction policies, proactive learned verifiers (\textsc{VeriCUA}~\cite{wang2026vericua}), and disciplined trade-offs between cold-start SFT and pure RL from base checkpoints~\cite{meng2025mmeureka,zheng2025deepeyes}.
\end{remark}

\paragraph{Scope, Trade-Offs, and Alternatives.}
Grounded post-training targets \emph{decoder under-utilization and credit-assignment failure} (when visual facts survive front-end encoding yet fail to steer policy updates), requires \emph{retraining or verifier deployment} rather than inference-only edits, and operates under single-pass static access. Returning to the dense-chart running example (Table~\ref{tab:diagnostic_matrix}), counterfactual RLVR and relational PRMs are preferred over repeated zooming once fine print is already legible yet mis-reasoned; they outperform passive SFT or outcome-only GRPO when paired counterfactual supervision is faithful, at the cost of synthesis/verifier compute and potential general-VQA alignment tax (Remark~\ref{rem:alignment_tax}). When failure instead stems from source blur, encoder resolution limits, or excessive token pruning, retraining $R_{\mathrm{vis}}$ cannot recover lost pixels and practitioners should switch to higher-resolution/native-2D-RoPE encoding or active cropping (Section~\ref{sec:agentic}). \emph{Evidence strength:} module-specific RLVR and counterfactual gains are supported by within-study controlled comparisons~\cite{cho2026wrongmodule,liu2026ablatednegatives,feng2026vcopd}, whereas optimal trade-offs against alignment tax across unseen edit families remain an active empirical question.

%% file: figures/fig_pre_encoder.tex
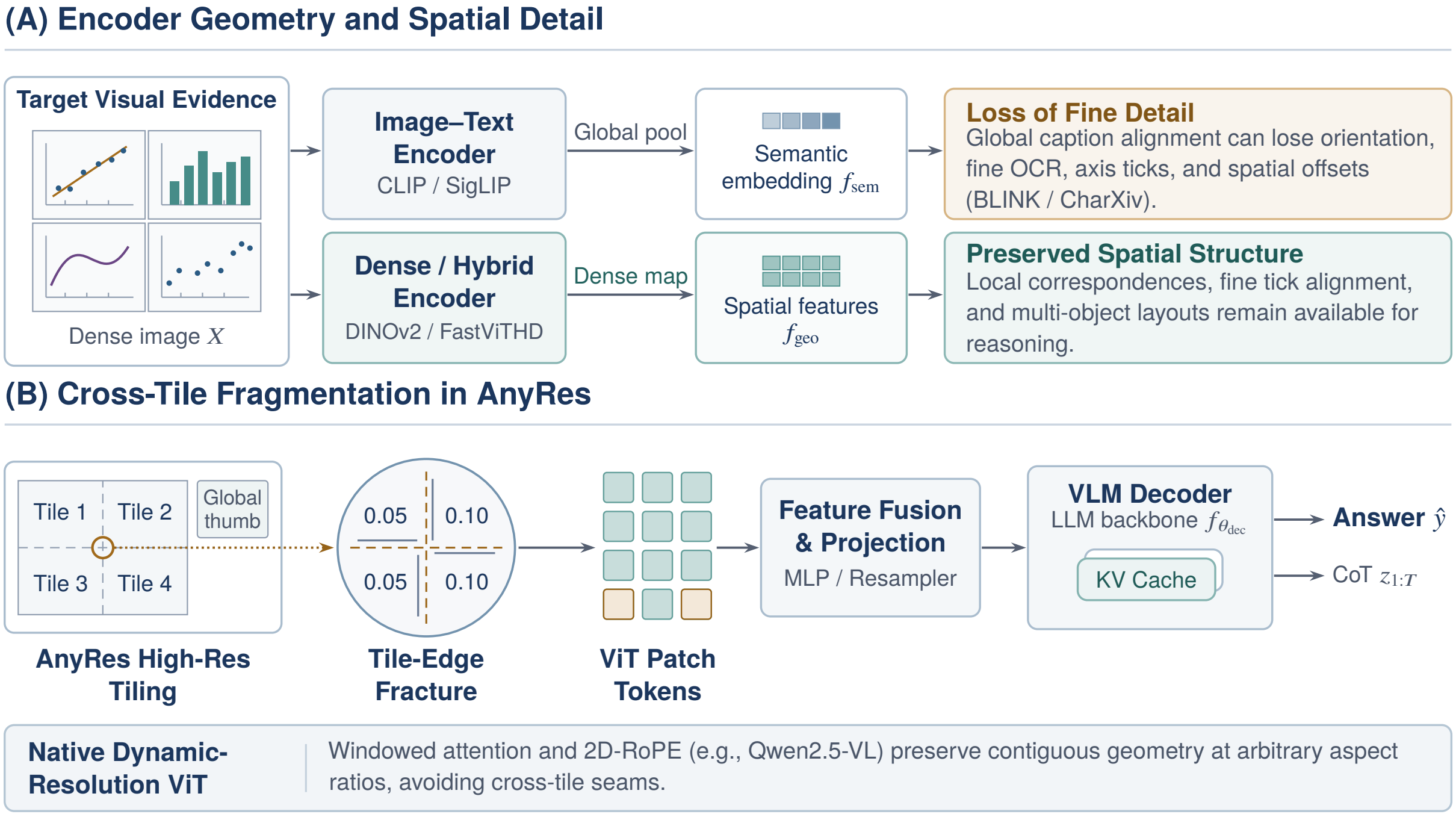
\begin{figure}[!htb]
\centering
\resizebox{\textwidth}{!}{%
\begin{tikzpicture}[
    every node/.style={font=\sffamily\fontsize{7.8}{9.3}\selectfont, text=AcadSlate},
    panel/.style={anchor=west, inner sep=0pt, font=\sffamily\fontsize{10.4}{12}\selectfont\bfseries, text=AcadNavy},
    stage/.style={draw=AcadBlue!40, fill=AcadBlue!5, rounded corners=3pt, line width=0.65pt},
    title/.style={align=center, inner sep=0pt, font=\sffamily\fontsize{8.6}{9.8}\selectfont\bfseries, text=AcadNavy},
    smalllabel/.style={align=center, inner sep=0pt, font=\sffamily\fontsize{7.5}{8.6}\selectfont},
    edge label/.style={anchor=south, inner sep=0pt, outer sep=0pt, font=\sffamily\fontsize{7.5}{8.6}\selectfont},
    arrow/.style={-{Stealth[length=1.65mm,width=1.12mm]}, draw=AcadSlate!94, line width=0.72pt},
    grid line/.style={draw=AcadNavy!48, line width=0.42pt}
]

\node[panel] at (0,0) {(A) Encoder Geometry and Spatial Detail};
\draw[LightRule, line width=0.65pt] (0,-0.31) -- (15.99,-0.31);

\draw[stage, fill=white] (0,-0.61) rectangle (3.14,-3.80);
\node[title, font=\sffamily\fontsize{8.0}{9.3}\selectfont\bfseries] at (1.57,-0.88) {Target Visual Evidence};
\node[smalllabel] at (1.57,-3.49) {Dense image $X$};
\begin{scope}[shift={(0.31,-3.20)}, scale=0.92]
    \foreach \ox/\oy in {0/1.11,1.39/1.11,0/0,1.39/0}{
        \draw[grid line, fill=AcadBlue!3] (\ox,\oy) rectangle (\ox+1.35,\oy+1.06);
        \draw[grid line] (\ox+0.16,\oy+0.17) -- (\ox+1.21,\oy+0.17);
        \draw[grid line] (\ox+0.16,\oy+0.17) -- (\ox+0.16,\oy+0.91);
        \foreach \tick in {0.39,0.65,0.91}{
            \draw[grid line] (\ox+\tick,\oy+0.17) -- ++(0,0.055);
        }
    }
    \draw[AcadAmber!90!black, line width=0.65pt] (0.24,1.38) -- (1.13,1.98);
    \foreach \px/\py in {0.31/1.48,0.45/1.47,0.61/1.67,0.79/1.77,0.95/1.82,1.09/1.93}{
        \fill[AcadBlue] (\px,\py) circle (0.94pt);
    }
    \foreach \bx/\bh in {1.65/0.28,1.82/0.47,1.99/0.64,2.16/0.39,2.33/0.51,2.50/0.58}{
        \fill[AcadTeal!87] (\bx,1.28) rectangle ++(0.11,\bh);
    }
    \draw[AcadPlum, line width=0.75pt] (0.22,0.31) .. controls (0.59,1.16) and (0.78,0.18) .. (1.15,0.78);
    \foreach \px/\py in {1.64/0.34,1.76/0.49,1.98/0.46,2.10/0.57,2.26/0.49,2.41/0.70,2.51/0.81,2.61/0.76}{
        \fill[AcadBlue] (\px,\py) circle (0.94pt);
    }
\end{scope}

\foreach \row in {-1.425,-3.015}{
    \draw[arrow] (3.16,\row) -- (3.50,\row);
    \draw[arrow] (6.22,\row) -- (7.62,\row);
    \draw[arrow] (9.99,\row) -- (10.37,\row);
}
\node[edge label] at (6.92,-1.355) {Global pool};
\node[edge label, text=AcadTeal!80!black] at (6.92,-2.945) {Dense map};

\draw[stage] (3.52,-2.18) rectangle (6.20,-0.74);
\node[title] at (4.86,-1.28) {Image--Text\\Encoder};
\node[smalllabel] at (4.86,-1.83) {CLIP / SigLIP};
\draw[stage, draw=AcadTeal!55, fill=AcadTeal!7] (3.52,-3.77) rectangle (6.20,-2.33);
\node[title] at (4.86,-2.87) {Dense / Hybrid\\Encoder};
\node[smalllabel, font=\sffamily\fontsize{7.2}{8.6}\selectfont] at (4.86,-3.42) {DINOv2 / FastViTHD};

\draw[stage, fill=white] (7.64,-2.18) rectangle (9.97,-0.74);
\draw[stage, draw=AcadTeal!55, fill=AcadTeal!3] (7.64,-3.77) rectangle (9.97,-2.33);
\foreach \x/\tone in {8.38/30,8.60/42,8.82/54,9.04/66}{
    \filldraw[draw=AcadBlue!62, fill=AcadBlue!\tone, line width=0.34pt]
        (\x,-1.18) rectangle ++(0.19,0.17);
}
\foreach \x in {8.38,8.60,8.82,9.04}{
    \foreach \y in {-2.74,-2.92}{
        \filldraw[draw=AcadTeal!82, fill=AcadTeal!45, line width=0.34pt]
            (\x,\y) rectangle ++(0.19,0.15);
    }
}
\node[smalllabel, text=AcadNavy] at (8.805,-1.45) {Semantic};
\node[smalllabel, text=AcadNavy] at (8.805,-1.78) {embedding $f_{\mathrm{sem}}$};
\node[smalllabel, text=AcadNavy] at (8.805,-3.16) {Spatial features};
\node[smalllabel, text=AcadNavy] at (8.805,-3.46) {$f_{\mathrm{geo}}$};

\draw[stage, draw=AcadAmber!55, fill=AcadAmber!8] (10.39,-2.18) rectangle (15.99,-0.74);
\node[anchor=west, inner sep=0pt, text=AcadAmber!70!black, font=\sffamily\fontsize{8.6}{9.8}\selectfont\bfseries]
    at (10.62,-1.00) {Loss of Fine Detail};
\node[anchor=north west, inner sep=0pt, text width=5.15cm, align=flush left]
    at (10.62,-1.17) {Global caption alignment can lose orientation, fine OCR, axis ticks, and spatial offsets (BLINK / CharXiv).};
\draw[stage, draw=AcadTeal!53, fill=AcadTeal!7] (10.39,-3.77) rectangle (15.99,-2.33);
\node[anchor=west, inner sep=0pt, text=AcadTeal!74!black, font=\sffamily\fontsize{8.6}{9.8}\selectfont\bfseries]
    at (10.62,-2.59) {Preserved Spatial Structure};
\node[anchor=north west, inner sep=0pt, text width=5.15cm, align=flush left]
    at (10.62,-2.76) {Local correspondences, fine tick alignment, and multi-object layouts remain available for reasoning.};

\node[panel] at (0,-4.14) {(B) Cross-Tile Fragmentation in AnyRes};
\draw[LightRule, line width=0.65pt] (0,-4.45) -- (15.99,-4.45);

\begin{scope}[yshift=-1.4mm]
\draw[stage, fill=white] (0,-6.61) rectangle (3.06,-4.72);
\draw[grid line, fill=AcadBlue!5] (0.15,-6.41) rectangle (2.02,-4.93);
\draw[grid line, densely dashed] (1.085,-6.41) -- (1.085,-4.93);
\draw[grid line, densely dashed] (0.15,-5.67) -- (2.02,-5.67);
\foreach \x/\y/\tile in {0.62/-5.27/1,1.55/-5.27/2,0.62/-6.06/3,1.55/-6.06/4}{
    \node[smalllabel, text=AcadNavy] at (\x,\y) {Tile \tile};
}
\draw[grid line, fill=AcadTeal!8, rounded corners=1pt] (2.13,-5.56) rectangle (2.91,-4.93);
\node[smalllabel, font=\sffamily\fontsize{6.8}{7.2}\selectfont] at (2.52,-5.24) {Global\\thumb};
\draw[AcadAmber!88!black, line width=0.8pt] (1.085,-5.67) circle (0.115);
\node[title, anchor=north] at (1.53,-6.78) {AnyRes High-Res\\Tiling};

\draw[arrow, densely dotted, draw=AcadAmber!82!black] (1.21,-5.67) -- (3.64,-5.67);
\begin{scope}[shift={(4.66,-5.67)}]
    \filldraw[draw=AcadBlue!66, fill=AcadBlue!4, line width=0.7pt] (0,0) circle (0.98);
    \draw[AcadNavy!64, line width=0.62pt] (-0.76,0.08) -- (-0.10,0.08) (0.09,-0.06) -- (0.76,-0.06);
    \draw[AcadNavy!64, line width=0.62pt] (-0.09,-0.76) -- (-0.09,-0.08) (0.07,0.08) -- (0.07,0.76);
    \draw[AcadAmber!85!black, densely dashed, line width=0.58pt] (0,-0.84) -- (0,0.84);
    \draw[AcadAmber!85!black, densely dashed, line width=0.58pt] (-0.84,0) -- (0.84,0);
    \foreach \x/\y/\value in {-0.45/0.36/0.05,0.45/0.36/0.10,-0.45/-0.37/0.05,0.45/-0.37/0.10}{
        \node[smalllabel, text=AcadNavy] at (\x,\y) {\value};
    }
\end{scope}
\node[title, anchor=north] at (4.66,-6.78) {Tile-Edge\\Fracture};

\draw[arrow] (5.68,-5.67) -- (6.53,-5.67);
\begin{scope}[shift={(6.62,-6.46)}]
    \foreach \r in {0,1,2,3}{
        \foreach \c in {0,1,2}{
            \filldraw[fill=AcadTeal!26, draw=AcadTeal!73, rounded corners=1pt, line width=0.45pt]
                (\c*0.43,\r*0.43) rectangle ++(0.33,0.33);
        }
    }
    \foreach \c in {0,2}{
        \filldraw[fill=AcadAmber!17, draw=AcadAmber!82!black, rounded corners=1pt, line width=0.45pt]
            (\c*0.43,0) rectangle ++(0.33,0.33);
    }
\end{scope}
\node[title, anchor=north] at (7.22,-6.78) {ViT Patch\\Tokens};

\draw[arrow] (7.87,-5.67) -- (8.34,-5.67);
\draw[stage] (8.36,-6.43) rectangle (10.78,-4.91);
\node[title] at (9.57,-5.46) {Feature Fusion\\\& Projection};
\node[smalllabel] at (9.57,-6.03) {MLP / Resampler};

\draw[arrow] (10.80,-5.67) -- (11.29,-5.67);
\draw[stage] (11.31,-6.57) rectangle (14.01,-4.77);
\node[title] at (12.66,-5.07) {VLM Decoder};
\node[smalllabel] at (12.66,-5.39) {LLM backbone $f_{\theta_{\mathrm{dec}}}$};
\draw[stage, fill=white] (11.94,-6.15) rectangle (13.46,-5.69);
\draw[stage, draw=AcadTeal!57, fill=AcadTeal!9] (11.86,-6.25) rectangle (13.38,-5.79);
\node[smalllabel, text=AcadTeal!74!black] at (12.62,-6.02) {KV Cache};

\draw[arrow] (14.03,-5.36) -- (14.59,-5.36);
\draw[arrow] (14.03,-5.98) -- (14.59,-5.98);
\node[title, anchor=west] at (14.67,-5.36) {Answer $\hat{y}$};
\node[smalllabel, anchor=west] at (14.67,-5.98) {CoT $z_{1:T}$};

\draw[stage, draw=AcadBlue!35, fill=AcadBlue!6] (0,-8.58) rectangle (15.99,-7.63);
\node[title, anchor=west, align=left] at (0.25,-8.105) {Native Dynamic-\\Resolution ViT};
\draw[AcadBlue!28, line width=0.6pt] (3.33,-7.84) -- (3.33,-8.37);
\node[anchor=west, inner sep=0pt, text width=11.95cm, align=flush left]
    at (3.58,-8.105) {Windowed attention and 2D-RoPE (e.g., Qwen2.5-VL) preserve contiguous geometry at arbitrary aspect ratios, avoiding cross-tile seams.};

\end{scope}
\end{tikzpicture}%
}
\caption{Global pooling can erase fine spatial details, and image tiling can break structures across tile boundaries. Dense features preserve local detail, while native dynamic-resolution encoders avoid tile seams.}
\label{fig:pre_encoder}
\end{figure}

%% file: figures/fig_data_flywheel.tex
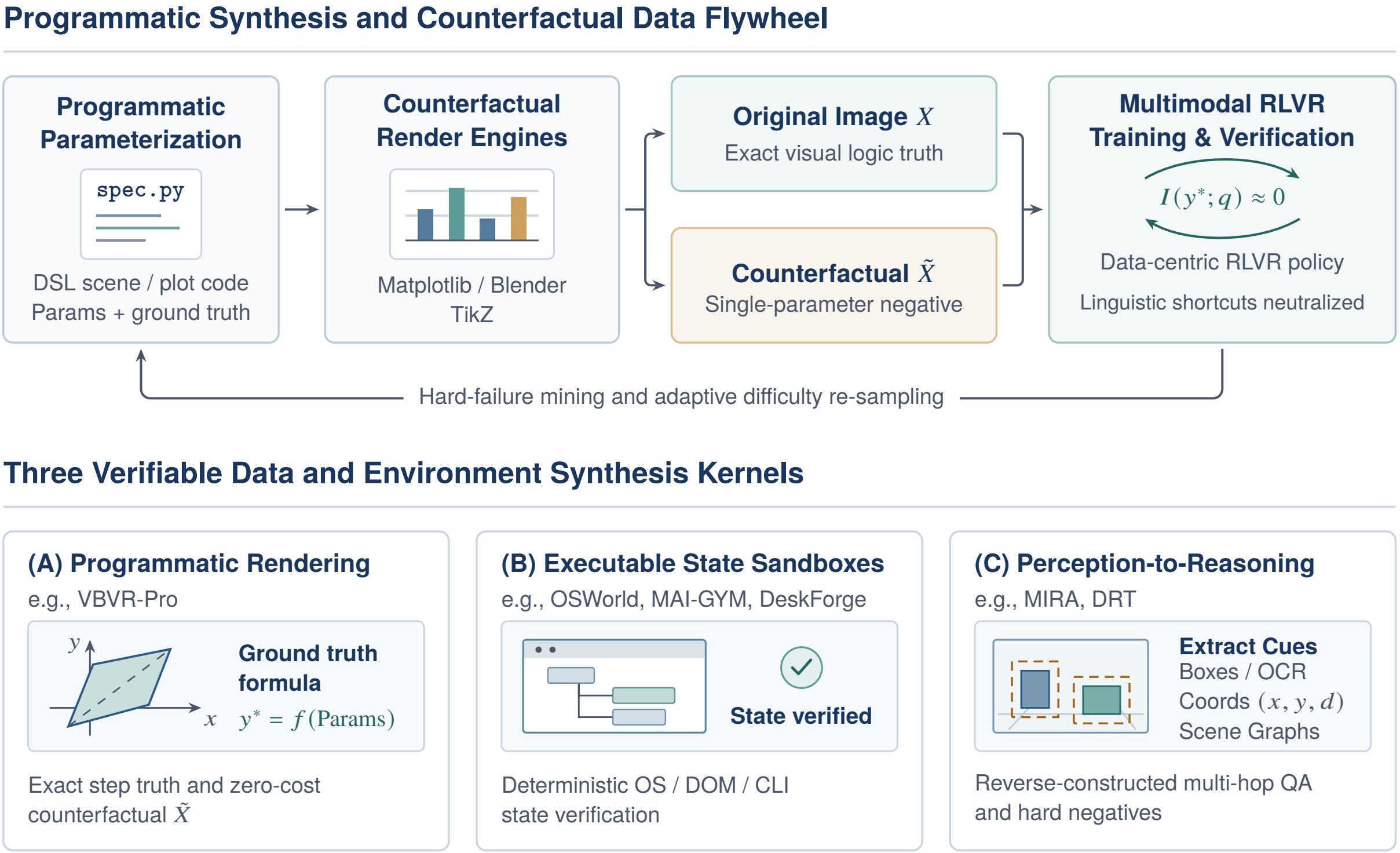
\begin{figure}[!htb]
\centering
\resizebox{\linewidth}{!}{%
\begin{tikzpicture}[
    x=1pt, y=1pt,
    every node/.style={
        font=\sffamily\fontsize{7.6pt}{9.1pt}\selectfont,
        text=AcadSlate, inner sep=0pt, outer sep=0pt, align=center
    },
    section title/.style={
        anchor=west, text=AcadNavy,
        font=\sffamily\bfseries\fontsize{10.1pt}{12pt}\selectfont
    },
    stage title/.style={
        text=AcadNavy,
        font=\sffamily\bfseries\fontsize{8.65pt}{10.25pt}\selectfont
    },
    detail title/.style={
        text=AcadNavy,
        font=\sffamily\bfseries\fontsize{7.8pt}{9.2pt}\selectfont
    },
    card/.style={draw=LightRule, rounded corners=3pt, line width=.65pt, fill=white},
    inset/.style={draw=LightRule, rounded corners=2pt, line width=.55pt, fill=SubtleBg},
    flow/.style={-{Stealth[length=4.2pt,width=3.4pt]}, draw=AcadSlate, line width=.75pt},
    connector/.style={draw=AcadSlate, line width=.75pt},
    separator/.style={draw=LightRule, line width=.65pt}
]

\node[section title] at (0,0) {Programmatic Synthesis and Counterfactual Data Flywheel};
\draw[separator] (0,-10) -- (450,-10);

\draw[card,fill=AcadBlue!3,draw=AcadBlue!32] (0,-18) rectangle (89,-104);
\node[stage title] at (44.5,-33) {Programmatic\\Parameterization};
\begin{scope}[shift={(25,-77)}]
    \draw[inset,fill=white] (0,0) rectangle (39,29);
    \node[detail title,anchor=west] at (5,21) {\texttt{spec.py}};
    \draw[AcadBlue!68,line width=.85pt] (5,14) -- (26,14);
    \draw[AcadTeal!72,line width=.85pt] (5,10) -- (32,10);
    \draw[AcadSlate!66,line width=.85pt] (5,6) -- (21,6);
\end{scope}
\node at (44.5,-90) {DSL scene / plot code\\Params + ground truth};

\draw[card,fill=AcadBlue!3,draw=AcadBlue!32] (104,-18) rectangle (199,-104);
\node[stage title] at (151.5,-33) {Counterfactual\\Render Engines};
\begin{scope}[shift={(125,-77)}]
    \draw[inset,fill=white] (0,0) rectangle (53,29);
    \draw[separator] (5,14) -- (48,14) (5,22) -- (48,22);
    \fill[AcadBlue!80] (9,6) rectangle (14,16);
    \fill[AcadTeal!76] (19,6) rectangle (24,23);
    \fill[AcadBlue!80] (29,6) rectangle (34,13);
    \fill[AcadAmber!72] (39,6) rectangle (44,20);
    \draw[connector,line width=.55pt] (5,6) -- (48,6);
\end{scope}
\node at (151.5,-90) {Matplotlib / Blender\\TikZ};
\draw[flow] (91,-61) -- (102,-61);

\draw[card,fill=AcadTeal!6,draw=AcadTeal!42] (216,-18) rectangle (321,-55);
\draw[card,fill=AcadAmber!7,draw=AcadAmber!48] (216,-67) rectangle (321,-104);
\node[stage title] at (268.5,-31.75) {Original Image $X$};
\node at (268.5,-43.25) {Exact visual logic truth};
\node[stage title] at (268.5,-80.75) {Counterfactual $\tilde{X}$};
\node at (268.5,-92.25) {Single-parameter negative};

\draw[connector] (201,-61) -- (207.5,-61);
\draw[flow,rounded corners=1.8pt] (207.5,-61) |- (214,-36.5);
\draw[flow,rounded corners=1.8pt] (207.5,-61) |- (214,-85.5);
\draw[connector,rounded corners=1.8pt] (323,-36.5) -| (329.5,-61) |- (323,-85.5);
\draw[flow] (329.5,-61) -- (336,-61);

\draw[card,draw=AcadTeal!45,fill=AcadTeal!5] (338,-18) rectangle (450,-104);
\node[stage title] at (394,-33) {Multimodal RLVR\\Training \& Verification};
\node[detail title,text=AcadTeal!82!black] at (394,-57.5) {$I(y^*;q) \approx 0$};
\draw[flow,draw=AcadTeal!82!black] (369,-51) .. controls (382,-43) and (406,-43) .. (419,-51);
\draw[flow,draw=AcadTeal!82!black] (419,-64) .. controls (406,-72) and (382,-72) .. (369,-64);
\node at (394,-78.5) {Data-centric RLVR policy};
\node[font=\sffamily\fontsize{7.15pt}{9.1pt}\selectfont] at (394,-91.5) {Linguistic shortcuts neutralized};

\draw[flow,rounded corners=3pt] (394,-106) -- (394,-122)
    -- node[fill=white,inner xsep=5pt] {Hard-failure mining and adaptive difficulty re-sampling}
    (44.5,-122) -- (44.5,-106);

\node[section title] at (0,-147) {Three Verifiable Data and Environment Synthesis Kernels};
\draw[separator] (0,-157) -- (450,-157);

\draw[card] (0,-165) rectangle (144,-268);
\node[stage title,anchor=west] at (8,-176) {(A) Programmatic Rendering};
\node[anchor=west] at (8,-187.5) {e.g., VBVR-Pro};
\begin{scope}[shift={(8,-236)}]
    \draw[inset] (0,0) rectangle (128,42);
    \draw[flow,line width=.55pt] (7,14) -- (56,14);
    \draw[flow,line width=.55pt] (20,5) -- (20,36);
    \filldraw[fill=AcadTeal!25,draw=AcadBlue,line width=.7pt]
        (13,8) -- (21,28) -- (46,33) -- (39,15) -- cycle;
    \draw[AcadSlate,dashed,line width=.5pt] (13,8) -- (46,33);
    \node[text=AcadSlate] at (59,10) {$x$};
    \node[text=AcadSlate] at (15,34) {$y$};
    \node[detail title,anchor=west,align=left] at (68,27) {Ground truth\\formula};
    \node[text=AcadTeal!82!black,anchor=west] at (68,10) {$y^* = f(\mathrm{Params})$};
\end{scope}
\node[anchor=west,align=left] at (8,-251.5) {Exact step truth and zero-cost\\counterfactual $\tilde{X}$};

\draw[card] (153,-165) rectangle (297,-268);
\node[stage title,anchor=west] at (161,-176) {(B) Executable State Sandboxes};
\node[anchor=west] at (161,-187.5) {e.g., OSWorld, MAI-GYM, DeskForge};
\begin{scope}[shift={(161,-236)}]
    \draw[inset] (0,0) rectangle (128,42);
    \filldraw[fill=white,draw=AcadBlue!75,line width=.6pt,rounded corners=1pt]
        (7,6) rectangle (66,36);
    \fill[AcadBlue!17] (7.4,30) rectangle (65.6,35.6);
    \fill[AcadSlate] (12,32.8) circle (1pt) (16.5,32.8) circle (1pt);
    \draw[connector,line width=.55pt] (25,23) |- (36,18) (25,23) |- (36,11);
    \filldraw[fill=AcadBlue!21,draw=AcadBlue!66,line width=.45pt,rounded corners=.7pt]
        (15,22) rectangle (30,27)
        (36,8.5) rectangle (53,13.5);
    \filldraw[fill=AcadTeal!28,draw=AcadTeal!78,line width=.45pt,rounded corners=.7pt]
        (36,15.5) rectangle (56,20.5);
    \filldraw[fill=AcadTeal!12,draw=AcadTeal!75,line width=.6pt]
        (97,27) circle (6.6pt);
    \draw[AcadTeal!83!black,line width=.9pt,line cap=round,line join=round]
        (94,27) -- (96,25) -- (100,29.5);
    \node[detail title] at (97,11.5) {State verified};
\end{scope}
\node[anchor=west,align=left] at (161,-251.5) {Deterministic OS / DOM / CLI\\state verification};

\draw[card] (306,-165) rectangle (450,-268);
\node[stage title,anchor=west] at (314,-176) {(C) Perception-to-Reasoning};
\node[anchor=west] at (314,-187.5) {e.g., MIRA, DRT};
\begin{scope}[shift={(314,-236)}]
    \draw[inset] (0,0) rectangle (128,42);
    \filldraw[fill=AcadBlue!6,draw=AcadBlue!62,line width=.6pt,rounded corners=1pt]
        (6,6) rectangle (56,36);
    \draw[AcadBlue!32,line width=.5pt]
        (7.5,12) -- (54.5,12) (11,7) -- (23,20) (52,7) -- (42,20);
    \filldraw[fill=AcadBlue!63,draw=AcadBlue,line width=.55pt]
        (15,14) rectangle (24,26);
    \filldraw[fill=AcadTeal!62,draw=AcadTeal!90!black,line width=.55pt]
        (35,12) rectangle (47,21);
    \draw[AcadAmber!85!black,densely dashed,line width=.65pt]
        (12,11) rectangle (27,29) (32,9) rectangle (50,24);
    \node[detail title,anchor=west] at (66,34) {Extract Cues};
    \node[anchor=west,align=left] at (66,15.5) {Boxes / OCR\\Coords $(x,y,d)$\\Scene Graphs};
\end{scope}
\node[anchor=west,align=left] at (314,-251.5) {Reverse-constructed multi-hop QA\\and hard negatives};

\end{tikzpicture}%
}
\caption{Controlled counterfactual image pairs reduce reliance on language shortcuts. Programmatic rendering, executable sandboxes, and tasks built from visual cues support verifiable training.}
\label{fig:data_flywheel}
\end{figure}

%% file: sections/05_latent_reasoning.tex
\section[Latent Visual Reasoning]{Latent Visual Reasoning: Representational Geometry, Collapse, and Faithfulness}
\label{sec:latent}

Once perceptual grounding is restored in Stage~I, a second bottleneck emerges: \textbf{many continuous spatial relations and 3D motor actions are slow and lossy to describe in natural language.} Verbally spelling out a robot's 3D grasp pose or mental object rotation token-by-token wastes latency while quantizing smooth geometry. Latent Visual Reasoning (71 tracked 2026 papers, 7.2\%) optimizes the internal state geometry $\Zspace$ in Equation~\eqref{eq:unified_obj}. While discrete natural-language reasoning ($\Zspace = \Vocab^*$) provides human interpretability and compatibility with language-only pre-training, projecting continuous visual geometry through a finite vocabulary introduces three structural costs: (i) \emph{quantization loss} on continuous spatial relations, (ii) \emph{non-differentiability} across sampled tokens blocking end-to-end backpropagation, and (iii) \emph{linear autoregressive decode latency} $O(T)$~\cite{hao2024coconut,li2025latentvisual,su2025thinkingwithimages}.

\subsection{Representational Geometry and the Quantization--Collapse Trade-Off}
Formally, contrasting the three candidate state spaces---discrete text $\Vocab^*$, continuous transformer hidden states $\mathbb{R}^d$, and rendered visual feature states $\Feat$---reveals a structural trade-off captured by a \emph{grounding-regularized objective} (note the sign contrast with the classical Information Bottleneck~\cite{tishby2000ib}, which penalizes $I(z; o)$, whereas visual reasoning rewards visual anchoring $+\gamma\,I(z; o \mid q)$):
\begin{equation}
\label{eq:latent_ib}
    \max_{\theta}\; \Bigl[\, I(z_{1:T};\, y^* \mid q) \;+\; \gamma\, I(z_{1:T};\, o \mid q) \;-\; \mu\, C_{\mathrm{delib}}(z_{1:T}) \,\Bigr], \qquad z_t \in \Zspace.
\end{equation}

\begin{intuition}[Why Neither Pure Text Nor Unanchored Latents Suffice (Proposition~\ref{prop:latent_dilemma})]
Each discrete text token carries at most $\log_2 |\Vocab| \approx 17$ bits, so verbalizing high-dimensional continuous geometry requires many sequential tokens; conversely, replacing words with high-bandwidth continuous vectors without visual anchoring ($\gamma = 0$) admits degenerate stationary points where latent states decouple from the image altogether.
\end{intuition}

The structural tension between discrete token bandwidth and unanchored latent collapse is formalized below:

\begin{proposition}[Feedback-Bandwidth vs.\ Collapse Trade-Off in Visual State Geometry]
\label{prop:latent_dilemma}
Consider transmitting an intermediate visual state $u \in [0, 1]^{d_s}$ (e.g., $d_s$-dimensional continuous spatial geometry required as a task-sufficient statistic) across sequential reasoning steps in space $\Zspace$:
\begin{enumerate}[leftmargin=1.6em, itemsep=1pt]
    \item \textbf{Top-to-Input Feedback Bandwidth of Discrete Language ($\Zspace = \Vocab^*$):} Although autoregressive Transformers retain prior layer activations in the KV cache, deep final-layer computations can feed back into the shallow input layer only through sampled tokens. Assume that at most $2^{T h_{\mathrm{lang}}}$ distinct feedback messages are available in a fixed block of $T$ tokens, with $0<h_{\mathrm{lang}}\le\log_2|\Vocab|$, and that the receiver has no other information about $u$. This is a bound on codebook size, which need not follow from average token entropy. Feeding back $u$ to uniform $\ell_\infty$ precision $\varepsilon_{\mathrm{q}} \in (0, 1/2)$ requires at least $T \ge \frac{d_s \log_2(1/(2\varepsilon_{\mathrm{q}}))}{h_{\mathrm{lang}}}$ sequential tokens (and blocks gradient flow across discrete sampling); by contrast, a $d$-dimensional \texttt{bf16} continuous hidden state offers a raw capacity ceiling of $16d$ bits per step (a capacity comparison rather than an achievability guarantee, as realized information depends on training) while remaining end-to-end differentiable.
    \item \textbf{Unanchored Continuous Collapse ($\Zspace = \mathbb{R}^d, \gamma = 0$):} Conversely, when $\gamma = 0$ in Equation~\eqref{eq:latent_ib} and we minimize the variational cross-entropy surrogate $\mathcal{L}(\theta) = \E[-\log p_{\theta_{\mathrm{dec}}}(y^* \mid z_{1:T}, q)]$ at a fixed deliberation budget ($\nabla_{\theta_{\mathrm{lat}}} C_{\mathrm{delib}} = \mathbf{0}$), three distinct conditions govern representation presence, decoder reading, and joint stationarity: (a) on any data subset where $H(y^* \mid q) = 0$, a universal decoder $p_{\theta_{\mathrm{dec}}}(y \mid z_{1:T}, q)$ achieves zero excess cross-entropy with any query-only map $z_t = g(q)$ satisfying $I(z_{1:T}; o \mid q) = 0$ (shared by discrete CoT when images carry zero information); and (b) even when $H(y^* \mid q) > 0$ and $z_{1:T}$ still carries visual information ($I(z_{1:T}; o \mid q) > 0$), whenever the decoder currently ignores $z_{1:T}$ ($\nabla_z \log p_{\theta_{\mathrm{dec}}} = \mathbf{0}$ almost surely), first-order gradients into the latent encoder vanish identically ($\nabla_{\theta_{\mathrm{lat}}} \mathcal{L} = \mathbf{0}$). Note that encoder zero-gradient alone does \emph{not} imply joint stationarity (for a latent-input projection $h = W_z z + u(q)$, decoder input weights $W_z$ and other decoder parameters may retain non-zero gradients). Joint stationarity additionally requires vanishing gradients with respect to all decoder parameters; such degenerate stationary configurations can arise when the latent pathway is inactive (e.g., $z_{1:T} \equiv \mathbf{0}$ with $W_z = \mathbf{0}$) and the query-only decoder is itself at a stationary point, motivating explicit visual anchoring ($\gamma > 0$) to encourage visual dependence.
\end{enumerate}
\end{proposition}

\begin{proof}
For (1), we cover $[0, 1]^{d_s}$ with $\ell_\infty$-balls of radius $\varepsilon_{\mathrm{q}}$. This requires at least $(2\varepsilon_{\mathrm{q}})^{-d_s}$ codewords, i.e., $d_s \log_2(1/(2\varepsilon_{\mathrm{q}}))$ bits. By the assumed codebook bound, achieving precision $\varepsilon_{\mathrm{q}}$ requires $T \ge d_s \log_2(1/(2\varepsilon_{\mathrm{q}})) / h_{\mathrm{lang}}$ feedback tokens, whereas a $d$-dimensional \texttt{bf16} vector has raw representational capacity $16d$ bits per step plus differentiability. For (2a), when $H(y^* \mid q) = 0$ and $\gamma = 0$, setting $z_t = g(q)$ attains zero cross-entropy without reading $o$. For (2b), writing per-sample loss $\ell = -\log p_{\theta_{\mathrm{dec}}}(y^* \mid z_{\theta_{\mathrm{lat}}}(o, q), q)$ and $\mathcal{L}(\theta) = \E[\ell]$ under $\nabla_{\theta_{\mathrm{lat}}} C_{\mathrm{delib}} = \mathbf{0}$, the chain rule gives $\nabla_{\theta_{\mathrm{lat}}} \mathcal{L} = -\E[(\partial z / \partial \theta_{\mathrm{lat}})^\top \nabla_z \log p_{\theta_{\mathrm{dec}}}] = \mathbf{0}$ whenever $\nabla_z \log p_{\theta_{\mathrm{dec}}} = \mathbf{0}$ almost surely; while for $h = W_z z + u(q)$ the input weights $W_z$ can retain non-zero expected gradient $\nabla_{W_z}\mathcal{L} = \E[(\nabla_h \ell)\,z^\top]$ in general, joint stationarity additionally requires vanishing gradients with respect to all decoder parameters. Such degenerate stationary configurations can arise when the latent pathway is inactive (e.g., $z \equiv \mathbf{0}$ with $W_z = \mathbf{0}$) and the query-only decoder is itself at a stationary point, motivating explicit visual grounding ($\gamma > 0$) to discourage collapse.
\end{proof}

\paragraph{Diagnostic implication.}
For the slope comparison, swap intermediate states across charts with different correct answers. Match the control swaps on layer, state norm, and task difficulty while preserving the correct answer. If the decoder can also attend directly to the original chart, an unchanged answer may reflect that alternative pathway. Measure its contribution separately before inferring collapse.

Proposition~\ref{prop:latent_dilemma} clarifies why unanchored continuous training readily suffers \textbf{latent representation collapse}---diagnosed by vanishing conditional visual mutual information $I(z_t; o \mid q) \to 0$ or vanishing sensitivity $\mathrm{Var}_{o \mid q}(z_t) \to 0$ across image perturbations (noting that conditional entropy $H(z_t \mid o, q)$ is trivially zero for any deterministic encoder regardless of visual grounding)~\cite{qiu2026latenttaxonomy,xiao2026rethinkinglatent,luo2026mentalimagery}---and complements the information-theoretic supervision analysis of \citet{chen2026infotheoretic}. Crucially, explicit visual anchoring ($\gamma > 0$) \emph{aims to discourage} decoupling between latent states and visual evidence; its realized effect depends on the surrogate anchor objective, optimization dynamics, and whether the decoder causally reads $z_t$, and does not constitute a global no-collapse guarantee.

\subsection{Three Architectural Loci and Six Methodological Lineages}
Across the 2023--2026 literature, latent visual reasoning architectures partition along three primary structural loci---recurrent/parallel hidden-state feedback, supervised latent token slots, and visual intermediate spaces---which expand into six methodological lineages in Table~\ref{tab:latent_taxonomy} once auditing/hybrid switching and embodied/video specializations are included:

\paragraph{1. Recurrent and Parallel Hidden-State Reasoning (Lineage~1 in Table~\ref{tab:latent_taxonomy}).}
Pioneered by \textsc{Coconut}~\cite{hao2024coconut}, hidden-state recurrence bypasses the language modeling head by feeding final-layer representations (at depth $D$) directly back as input embeddings ($x_{t+1} = h_t^{(D)}$), while \textsc{SoftCoT}~\cite{xu2025softcot} generates continuous soft thought tokens via a lightweight assistant projection to avoid catastrophic forgetting in frozen LLM backbones. To overcome the sequential bottleneck and gradient instability of deep recurrence, 2026 architectures introduce parallel latent visual reasoning (\textsc{DeepLatent}~\cite{lu2026deeplatent}), variational and continuous latent thought flows (\textsc{VaME}~\cite{wu2026vame}, \cite{zou2026latentflow}), and iterative dense visual refinement (\textsc{loopxDINO}~\cite{an2026loopxdino}).

\paragraph{2. Process-Supervised Latent Tokens and Mixture of Latent Experts (Lineages~2--3).}
To prevent unconstrained latent slots from collapsing into empty padding, \textsc{LVR}~\cite{li2025latentvisual}, \textsc{CoLT}~\cite{hu2026colt}, \textsc{ProLaViT}~\cite{li2026prolavit}, \textsc{SLVR}~\cite{gao2026slvr}, and \citet{li2026structuralprocess} apply structured stage-wise or process-level supervision aligning distinct latent slots with planning, localization, and evidence aggregation. \textsc{MoLE}~\cite{liu2026mole} extends this paradigm via a mixture of specialized latent experts capturing complementary visual features.

\paragraph{3. Visual Intermediates and Rendered Thought Compression (Lineage~4; with Lineages~5--6 detailed in Sections~5.3--5.4).}
A third locus preserves inspectability by executing intermediate reasoning in pixel, sketch, or visual-feature space: \textsc{Visual Sketchpad}~\cite{hu2024sketchpad} draws auxiliary lines and markings directly onto images, \textsc{MVoT}~\cite{li2025mvot} and \citet{chern2025generatedimages} natively generate intermediate visual hypotheses during reasoning, and \textsc{MIRAGE}~\cite{yang2025mirage} interleaves continuous machine mental imagery tokens grounded in visual feature space without pixel-rendering latency. Late-2026 methods remove explicit coordinate annotation requirements~\cite{cao2026nocoords}, self-distill latent visual reasoning from unified image-generation backbones (\textsc{Oddin}~\cite{ko2026oddin}), compress rendered thought traces into discrete or anchored latent codes (\textsc{CALR}~\cite{wei2026calr}, \citet{chang2026discretelatent}), and embed recursive latent reasoning inside generative diffusion models~\cite{skiers2026thinkbeforepaint}.

\begin{table}[!htb]
\centering
\caption{Comparative taxonomy of Latent Visual Reasoning across six methodological lineages, representational spaces, indexed corpus works, and open failure modes.}
\label{tab:latent_taxonomy}
\footnotesize
\setlength{\tabcolsep}{4.5pt}
\renewcommand{\arraystretch}{1.14}
\begin{tabularx}{\textwidth}{L{2.55cm} L{1.35cm} L{3.25cm} L{3.40cm} Y}
\toprule
\thdr{Lineage} & \thdr{Space $\Zspace$} & \thdr{Core Mechanism} & \thdr{Representative Works} & \thdr{Primary Risk / Trade-Off} \\
\midrule
Recurrent / Parallel Hidden CoT & $\mathbb{R}^d$ & Feedback $h_t^{(D)} \to x_{t+1}$; soft assistant or parallel loops & \textsc{Coconut}~\cite{hao2024coconut}, \textsc{SoftCoT}~\cite{xu2025softcot}, \textsc{DeepLatent}~\cite{lu2026deeplatent}, \textsc{LatentFlow}~\cite{zou2026latentflow}, \textsc{loopxDINO}~\cite{an2026loopxdino} & Representation collapse without curriculum or anchor \\
\addlinespace[2pt]
Supervised Latent Tokens & $\mathbb{R}^{k\times d}$ & Typed latent slots with staged or process supervision & \textsc{LVR}~\cite{li2025latentvisual}, \textsc{CoLT}~\cite{hu2026colt}, \textsc{ProLaViT}~\cite{li2026prolavit}, \textsc{SLVR}~\cite{gao2026slvr}, \citet{li2026structuralprocess} & High annotation/supervision design overhead \\
\addlinespace[2pt]
Mixture of Latent Experts & $\mathbb{R}^d$ & Expert-specific latent projections extracting complementary cues & \textsc{MoLE}~\cite{liu2026mole} & Routing complexity; requires diversity regularization \\
\addlinespace[2pt]
Visual Intermediates \& Rendered CoT & $\Feat$ & Sketching, mental imagery, or compressed rendered traces & \textsc{Sketchpad}~\cite{hu2024sketchpad}, \textsc{MVoT}~\cite{li2025mvot}, \citet{chern2025generatedimages}, \textsc{MIRAGE}~\cite{yang2025mirage}, \textsc{Oddin}~\cite{ko2026oddin}, \textsc{CALR}~\cite{wei2026calr} & Generative artifacts propagate into final predictions \\
\addlinespace[2pt]
Auditable \& Hybrid Switching & $\mathbb{R}^d \cup \Vocab^*$ & On-demand verbal decoding, reconstruction, dynamic routing & \citet{zhao2026selfexplainlatent}, \citet{yuan2026reconstruction}, \citet{kang2026switchlatent}, \citet{zhou2026thinkaloud} & Calibration of routing boundary; dual-head overhead \\
\addlinespace[2pt]
Embodied VLA \& Video Latent & $\mathbb{R}^d \times \Act_{\mathrm{rob}}$ & Real-time physical-action or spatiotemporal latent flows & \textsc{LaST0.5}~\cite{zhang2026last05}, \textsc{Physical Words}~\cite{liu2026physicalwords}, \citet{zhang2026motionlatent}, \textsc{VideoLVR}~\cite{li2026videolvr} & Real-time latency budgets and safety certification \\
\bottomrule
\end{tabularx}
\end{table}

\subsection{The Faithfulness Crisis and Four Auditing Mechanisms}
As accuracy gains from latent models accumulated, late-2026 research confronted a decisive scientific question: \emph{do continuous latent vectors actually execute multi-step visual reasoning, or merely act as extra ungrounded compute capacity?} \citet{qiu2026latenttaxonomy} synthesize this critique into a unifying analytical taxonomy, while \citet{xiao2026rethinkinglatent} and \citet{park2026reasonthroughlatent} demonstrate that without explicit visual-evidence anchoring or structural necessity constraints, latent trajectories frequently ignore image content. Diagnosing faithfulness requires separating \emph{representation presence} (whether $z_t$ encodes visual facts) from \emph{decoder utilization} (whether $p_{\theta_{\mathrm{dec}}}$ causally relies on them) via paired same-question image swaps, key-evidence perturbations, and compute-matched latent-slot replacement. Four concrete auditing and stabilization paradigms have emerged:
\begin{enumerate}[leftmargin=1.6em, itemsep=1.5pt]
    \item \textbf{On-Demand Self-Explanation:} Training latent models to decode internal trajectories back into natural language when queried for auditability~\cite{zhao2026selfexplainlatent};
    \item \textbf{Closed-Loop Test-Time Reconstruction:} ReLAT reconstructs the input specification in mathematical reasoning, knowledge QA, and code tasks~\cite{yuan2026reconstruction}. Whether reconstruction improves visual grounding remains open;
    \item \textbf{Mechanistic Intervention and Adversarial Probing:} Directly perturbing or replacing latent pathways under matched compute to establish causal necessity and measure adversarial vulnerability~\cite{chang2026blackboxlatent,chen2026advlatent};
    \item \textbf{Adaptive Explicit--Latent Switching and Quantization:} Combining training-free attention-guided switching~\cite{kang2026switchlatent} and learned policies for \emph{when to think aloud}~\cite{zhou2026thinkaloud} with dynamics-aware quantization and distillation for deployment~\cite{li2026quantlatent}.
\end{enumerate}

\subsection[Embodied Robotics, 3D Spatial, and World--Action Models]{Embodied Robotics, 3D Spatial Intelligence, and Unified World--Action Models}
Consistent with our contingency analysis showing an elevated 14.1\% \texttt{cs.RO} share (Section~\ref{sec:empirical}), robotic manipulation and 3D spatial intelligence have become compelling forcing functions for latent visual reasoning. Dedicated 3D spatial evaluations such as \textsc{VSI-Bench}~\cite{yang2025vsibench} expose severe limitations of 2D token-by-token textual reasoning on cognitive mapping, metric distance estimation, and egocentric-to-allocentric perspective taking across $SE(3)$ camera-pose transformations and occlusions. At the architectural level, unified understanding--generation models illustrate an important representational split: discrete visual-token autoregressive backbones quantize intermediate imagined views into finite visual codebooks, whereas hybrid continuous-feature and diffusion/flow heads (\cite{chern2025generatedimages,skiers2026thinkbeforepaint,ko2026oddin}) preserve continuous geometry at higher sampling cost (and risk generative hallucination propagation~\cite{yu2026imggenreasoning}). Because closed-loop motor control (10--50\,Hz) precludes multi-second textual CoT decoding and verbalizing continuous 3D poses incurs high rate overhead (Proposition~\ref{prop:latent_dilemma}), emerging world--action models inject explicit geometric priors (depth maps, dense 3D pointmaps, and camera-ray/3D positional encodings) directly into continuous latent deliberation states: \textsc{LaST0.5}~\cite{zhang2026last05} introduces interaction-centric latent reasoning, \textsc{LiLa-WAM}~\cite{yang2026lilawam} and \citet{lei2026thinklessactearly} pair lightweight latent world--action modeling with early-exit VLA control, \textsc{Physical Words}~\cite{liu2026physicalwords} structures robotic latent trajectories over a physical vocabulary, \citet{zhang2026motionlatent} formulate motion-oriented latent reasoning for generalizable manipulation, and \textsc{loopxDINO}~\cite{an2026loopxdino} iteratively refines dense geometric visual representations. Parallel efforts bring dynamic latent trajectories to video understanding (\textsc{VideoLVR}~\cite{li2026videolvr}, \citet{xia2026perceptionbefore}, \citet{liu2026jointlatentvideo}).

\paragraph{Scope, Trade-Offs, and Alternatives.}
Latent visual reasoning targets the \emph{internal verbalization and decode-latency bottleneck} rather than missing raw pixels, generally requiring specialized \emph{post-training or auxiliary projection heads} under single-pass or streaming visual access. It is best suited to continuous 3D spatial transformations, mental simulation, and 10--50\,Hz robotic manipulation where verbal CoT is slow or lossy, trading human legibility and auditability for lower sequential decode latency. On our dense-chart running example (Table~\ref{tab:diagnostic_matrix}), continuous latent states cannot recover unreadable fine print and should yield to active cropping (Section~\ref{sec:agentic}) or auditable text CoT whenever regulatory or scientific verification demands step-by-step human inspection. \emph{Evidence strength:} end-task accuracy gains over matched base models are empirical observations~\cite{li2025latentvisual,yang2025mirage}, while whether continuous states execute genuinely grounded multi-step visual reasoning rather than acting as extra compute layers remains a contested design hypothesis pending standardized compute-matched causal swaps~\cite{qiu2026latenttaxonomy,xiao2026rethinkinglatent}.

%% file: sections/06_agentic_vision.tex
\section[Agentic Vision]{Agentic Vision: Active Epistemic Information Seeking and Environmental Control}
\label{sec:agentic}

A system that cannot read a chart legend from its initial tokens may still recover the label by requesting a crop. Agentic Vision (239 tracked 2026 papers, 24.1\%; 70.2\% of track-attributed GitHub stars) activates the external action kernel $\pi_{\theta_{\mathrm{pol}}}(a_t \mid z_{t-1}, q)$ in Equation~\eqref{eq:pomdp_act}, replacing static single-turn encoding with an iterative perception--decision--action cycle.

\subsection{Myopic Value of Information and Implicit--Explicit Duality}
We distinguish four classes of external actions in $\Act_{\mathrm{ext}}$. Attentional actions change the view, annotations add marks to a canvas, retrieval accesses other images or frames, and environmental actions change the state of an interface or workspace.

For a fixed target, consider a restricted choice between stopping and acquiring one observation before answering. Let $h=(z_{t-1},q)$ and let $O_a$ denote the evidence available after encoding the result of action $a$. Assume a calibrated Bayesian predictor scored by log probability, with $R_{\mathrm{vis}}=0$. Its expected log score increases from $-H(y^*\mid h)$ to $-H(y^*\mid h,O_a)$, averaging over possible observations at this history. Thus the one-step choice is
\begin{equation}
\label{eq:agentic_evsi}
 a_t^*\in\argmax_{a\in\Act_{\mathrm{ext}}\cup\{a_{\mathrm{stop}}\}}
 \left[I(y^*;O_a\mid h)-\boldsymbol{\lambda}^{\top}\E[\Delta C_a\mid h]\right],
\end{equation}
where $\Delta C_a$ includes incremental encoding, deliberation, and interaction costs relative to stopping. Stopping yields zero gain and zero incremental cost. Under accuracy scoring, use the expected change in the largest posterior class probability. An observation can reduce entropy while leaving the same answer optimal for every possible outcome, in which case expected accuracy is unchanged.

\begin{intuition}[When should an agent invoke a visual tool?]
A crop that sharpens an already decisive label may have little value for accuracy. Compare the expected benefit of the crop with that of further reasoning using Equation~\eqref{eq:routing_gain}. For a sequence of clicks that changes the task state, evaluate the resulting task reward over the sequence.
\end{intuition}

Equation~\eqref{eq:agentic_evsi} illuminates an important \textbf{implicit--explicit duality} linking Section~\ref{sec:latent} and Section~\ref{sec:agentic}. Attentional and annotational actions externalize intermediate visual computation into inspectable environmental operations at latency cost $C_{\mathrm{act}}(a) \gg C_{\mathrm{delib}}$, whereas latent visual reasoning executes analogous transformations internally at minimal latency but reduced observability. Consequently, empirical progress in 2026 moves simultaneously in both directions: \textsc{Tool-to-Self}~\cite{cui2026tooltoself} uses scaffolded reinforcement learning to internalize external visual tools into native model parameters; $R^2$~\cite{zhao2026r2redundant} explicitly suppresses redundant tool invocations when marginal information gain falls below $\lambda_{\mathrm{act}} C_{\mathrm{act}}$; and conversely, \textsc{RISE}~\cite{liu2026rise} and \citet{wu2026recurrentsearch} embed implicit state representations and recurrent latent search inside GUI grounding policies.

\begin{table}[!htb]
\centering
\caption{Comparative taxonomy of Agentic Vision sub-tracks, foundational milestones, 2026 systems/benchmarks, and unresolved systems/algorithmic challenges.}
\label{tab:agentic_subtracks}
\footnotesize
\setlength{\tabcolsep}{4.5pt}
\renewcommand{\arraystretch}{1.14}
\begin{tabularx}{\textwidth}{L{2.42cm} L{3.82cm} L{3.70cm} Y}
\toprule
\thdr{Sub-Track} & \thdr{Foundational Milestones} & \thdr{2026 Frontier Works} & \thdr{Unresolved Technical Bottleneck} \\
\midrule
GUI / Computer-Use Agents & \textsc{CogAgent}~\cite{hong2023cogagent}, \textsc{OSWorld}~\cite{xie2024osworld}, \textsc{VisualWebArena}~\cite{koh2024visualwebarena}, \textsc{AndroidWorld}~\cite{rawles2025androidworld}, \textsc{OmniParser}~\cite{lu2024omniparser}, \textsc{ShowUI}~\cite{lin2024showui}, \mbox{\textsc{UI-TARS}}~\cite{qin2025uitars}, \textsc{Agent S2}~\cite{agashe2025agents2}, \mbox{\textsc{UI-R1}}~\cite{lu2025uir1}, \mbox{\textsc{GUI-R1}}~\cite{luo2025guir1} & \textsc{MintAct}~\cite{gao2026mintact}, \textsc{RISE}~\cite{liu2026rise}, \textsc{HybridCUA}~\cite{chen2026hybridcua}, \mbox{\textsc{UI-Mate}}~\cite{ding2026uimate}, \textsc{ScienceCUA}~\cite{li2026sciencecua} & Spatial credit assignment, asynchronous UI drift, long-horizon recovery \\
\addlinespace[2pt]
Evidence-Seeking Visual Search & \textsc{V$^*$}~\cite{wu2024vstar}, \textsc{Chain-of-Spot}~\cite{liu2024chainofspot}, \textsc{DeepEyes}~\cite{zheng2025deepeyes}, \textsc{Pixel Reasoner}~\cite{su2025pixelreasoner} & \textsc{EVA}~\cite{lei2026eva}, \textsc{ToolSmith}~\cite{sun2026toolsmith}, \textsc{PyraFault}~\cite{wang2026trustzoom} & Optimal stopping, multi-crop provenance, conflicting evidence fusion \\
\addlinespace[2pt]
Visual Tool Orchestration & \textsc{Visual Sketchpad}~\cite{hu2024sketchpad} & \citet{cui2026datacentrictool}, \textsc{Tool-to-Self}~\cite{cui2026tooltoself}, $R^2$~\cite{zhao2026r2redundant}; bench: \textsc{Paint What You See}~\cite{liu2026paintwhatyousee} & Data-centric RL vs.\ brittle reward shaping; redundant tool latency \\
\addlinespace[2pt]
Verification, Speed \& Security & \textsc{ScreenSpot-Pro}~\cite{li2025screenspotpro} & \textsc{VeriCUA}~\cite{wang2026vericua}, \textsc{NightWatch}~\cite{su2026nightwatch}, \mbox{\textsc{MAI-GYM}}~\cite{tong2026maigym}, \citet{zhang2026promptinj} & Adaptive visual prompt injection, verifier reliability, P95 latency \\
\bottomrule
\end{tabularx}
\end{table}

\subsection[GUI and Computer-Use Agents: Parsing to Verifiable Gyms]{GUI and Computer-Use Agents: From Screen Parsing to Verifiable RL Gyms}
Early GUI agents established high-resolution screen perception (\textsc{CogAgent}~\cite{hong2023cogagent}), pure-vision element parsing replacing brittle DOM accessibility trees (\textsc{OmniParser}~\cite{lu2024omniparser}), UI-guided token selection (\textsc{ShowUI}~\cite{lin2024showui}), realistic operating-system, web, mobile, and high-resolution desktop evaluations (\textsc{OSWorld}~\cite{xie2024osworld}, \textsc{VisualWebArena}~\cite{koh2024visualwebarena}, \textsc{AndroidWorld}~\cite{rawles2025androidworld}, \textsc{ScreenSpot-Pro}~\cite{li2025screenspotpro}), and unified end-to-end grounding--action policies (\textsc{UI-TARS}~\cite{qin2025uitars}). During 2025, this foundation expanded through compositional generalist--specialist Mixture-of-Grounding and hierarchical planning (\textsc{Agent S2}~\cite{agashe2025agents2}) alongside rule-based GUI reinforcement learning (\textsc{UI-R1}~\cite{lu2025uir1}, cross-platform \textsc{GUI-R1}~\cite{luo2025guir1}). Throughout 2026, GUI research progressed along three major axes (Table~\ref{tab:agentic_subtracks}):
\begin{itemize}[leftmargin=1.5em, itemsep=1.5pt]
    \item \textbf{Interactive RL Sandboxes and Domain Verticals:} Moving past offline human-trajectory cloning, \textsc{MAI-GYM}~\cite{tong2026maigym} provides unified mobile/desktop RL environments, \textsc{DeskForge}~\cite{gurbuz2026deskforge} synthesizes dense desktop supervision, \textsc{MedUIGym}~\cite{qiao2026meduigym} and \textsc{MedImageOSWorld}~\cite{long2026medimageosworld} target clinical GUI workflows, and \textsc{ScienceCUA}~\cite{li2026sciencecua} introduces execution-guided skill evolution for scientific software.
    \item \textbf{Credit Assignment, Replayable Memory, and Training-Free Adaptation:} \textsc{SCA}~\cite{yang2026sca} performs spatial credit assignment over action coordinates, \textsc{GroundGUI}~\cite{xie2026groundgui} bridges distillation to RL grounding, \citet{li2026nextscreenshot} apply gated hindsight distillation from subsequent screenshots, \textsc{EchoPath}~\cite{zhao2026echopath} and \textsc{NorthCUA}~\cite{zhang2026northcua} scale execution-level replayable memory and experience learning, \textsc{Bel}~\cite{fan2026bel} achieves training-free step-level policy improvement, and \citet{yang2026marginreward} alongside \textsc{UI-Mate}~\cite{ding2026uimate} advance self-evolving margin rewards and in-context demonstration transfer.
    \item \textbf{Hybrid Execution and Latency Compression:} \textsc{HybridCUA}~\cite{chen2026hybridcua} learns to combine visual GUI interaction with deterministic CLI calls when available, \textsc{MintAct}~\cite{gao2026mintact} unifies digital visual interaction, and \textsc{STP-GUI}~\cite{wang2026stpgui} introduces spatially aware token pruning specifically tailored to web-GUI agents.
\end{itemize}

\subsection{Active Visual Search, Synchronization, and Adversarial Security}
Beyond OS automation, active perception mitigates hallucinations in general multimodal reasoning. Following guided visual search (\textsc{V$^*$}~\cite{wu2024vstar}) and interactive region-zooming (\textsc{Chain-of-Spot}~\cite{liu2024chainofspot}), 2025 RL frameworks explored two contrasting training recipes for incentivizing pixel-space actions: \textsc{DeepEyes}~\cite{zheng2025deepeyes} elicits autonomous crop/zoom behavior directly via end-to-end RL without supervised cold-start trajectories, whereas \textsc{Pixel Reasoner}~\cite{su2025pixelreasoner} employs a two-stage pipeline---first performing cold-start instruction tuning on synthesized pixel-operation traces to familiarize the backbone with tool syntax, followed by curiosity-driven RL to balance visual operations against text reasoning (leaving open under what conditions active evidence gathering requires demonstration warm-start versus pure RL). Building on this wave, 2026 systems advance evidence-seeking visual search (\textsc{EVA}~\cite{lei2026eva}), automated search-tool synthesis (\textsc{ToolSmith}~\cite{sun2026toolsmith}), and data-centric RL outperforming hand-tuned reward shaping~\cite{cui2026datacentrictool}, evaluated on dedicated visual-tool benchmarks such as \textsc{Paint What You See}~\cite{liu2026paintwhatyousee}.

At the same time, real-world deployment exposed critical systems and security vulnerabilities reflected in the \texttt{cs.CR} and \texttt{cs.HC} tails of Figure~\ref{fig:bib_subjects}:
\begin{enumerate}[leftmargin=1.6em, itemsep=1.5pt]
    \item \textbf{Asynchronous Environment Synchronization:} \citet{srinivasan2026stalescreen} analyzes how stale screenshots and asynchronous UI loads invalidate static turn-based assumptions, motivating proactive continuous observation (\textsc{NightWatch}~\cite{su2026nightwatch}) and standardized wall-clock speed benchmarking (\textsc{cua-speedrun}~\cite{aggarwal2026cuaspeedrun}).
    \item \textbf{Proactive Verification and Cross-Magnification Provenance:} \textsc{VeriCUA}~\cite{wang2026vericua} learns proactive verification to guard against reward hacking in GUI RL, while \textsc{PyraFault}~\cite{wang2026trustzoom} demonstrates that whole-slide pathology agents require cross-magnification provenance verification to detect alignment failures across zoom levels.
    \item \textbf{Adversarial Visual Threats:} \citet{zhang2026promptinj} systematically benchmark web-agent defenses against adaptive visual prompt injection, while \citet{zhang2026motioncaptcha} introduce motion-only CAPTCHAs exposing temporal blind spots in screenshot-driven GUI agents.
\end{enumerate}

\paragraph{Scope, Trade-Offs, and Alternatives.}
Agentic vision targets \emph{incomplete initial observation or interactive state transitions}, requiring \emph{re-access to high-resolution source images, tools, or live environments} (implementable either via inference-time tool scaffolding or multi-turn RL training). On the dense-chart running example (Table~\ref{tab:diagnostic_matrix}), local crop/zoom competes directly against raising global resolution, switching to a native 2D-RoPE/dense encoder, or relaxing token pruning: active cropping is preferred when informative fine print occupies a small fraction of a very large canvas (e.g., pathology slides or cluttered high-res screens) so the round-trip action cost $C_{\mathrm{act}}$ is lower than globally encoding all pixels, whereas passive high-resolution encoding or lower pruning ratios are preferable under strict single-turn latency limits or when global cross-panel context is needed simultaneously. Active tools should not be invoked when the raw image itself lacks legible detail or when visual facts are already read accurately. \emph{Evidence strength:} large gains on small-target search and live GUI suites are cross-study and within-study empirical observations~\cite{wu2024vstar,su2025pixelreasoner,agashe2025agents2}, whereas whether active cropping dominates equal-budget passive high-resolution encoding across general benchmarks remains a design hypothesis requiring same-backbone, wall-clock-matched comparisons.

%% file: sections/07_video_reasoning.tex
\section[Video Reasoning]{Video Reasoning: Bounded Memory Sufficiency and Temporal Causality}
\label{sec:video}

In Stage~IV, static images give way to hours-long continuous streams where raw pixel volume scales linearly with duration $L$ while decisive causal cues occupy only seconds. Video Reasoning (230 tracked 2026 papers, 23.2\%; 88.3\% \texttt{cs.CV}) instantiates Definition~\ref{def:pomdp} over a temporal stream $\Obs = V_{1:L}$ under explicit memory limits.

\subsection[Information-Theoretic Floor on Video Compression]{An Information-Theoretic Error Floor on Query-Agnostic Video Compression}
A central architectural debate in long-video modeling pits \emph{query-agnostic compressed neural memory} (compressing the entire video into a fixed token budget before seeing $q$) against \emph{two-stage indexed retrieval / active search}.

\begin{intuition}[Why Fixed Summaries Fail on Multi-Hour Video (Proposition~\ref{prop:video_dpi})]
Compressing a 100-hour video into a fixed one-page summary before knowing the question discards fine details: information theory implies that arbitrary retrospective questions cannot be answered reliably from that summary alone. A practical alternative is to retain external access to the raw stream, maintain a lightweight index (System~1), and re-encode high-resolution frames on demand once the query arrives (System~2).
\end{intuition}

Formalizing the standard data-processing and Fano inequalities~\cite{cover2006elements} in the long-video setting yields an explicit lower bound separating these regimes:

\begin{proposition}[Error Floor of Query-Agnostic Bounded-Memory Video Compression]
\label{prop:video_dpi}
Let a video stream $V_{1:L}$ contain $N_{\mathrm{ev}}$ mutually independent discrete temporal events $\{E_1, \dots, E_{N_{\mathrm{ev}}}\}$ taking values in a finite event alphabet $\Vocab_{\mathrm{ev}}$ ($|\Vocab_{\mathrm{ev}}| \ge 2$), each with entropy $H(E_m) \ge h_0 > 0$ bits, and let $M_L = \Psi(V_{1:L})$ be any discrete (or quantized) query-agnostic memory representation with bounded entropy $H(M_L) \le B_{\mathrm{mem}}$ bits. For a retrospective query $Q \sim \mathrm{Unif}\{1, \dots, N_{\mathrm{ev}}\}$ drawn independently of the stream and requesting $E_Q$, the average conditional uncertainty over the target event satisfies
\begin{equation}
\label{eq:video_lower_bound}
    \frac{1}{N_{\mathrm{ev}}}\sum_{m=1}^{N_{\mathrm{ev}}} H(E_m \mid M_L) \;\ge\; h_0 \;-\; \frac{B_{\mathrm{mem}}}{N_{\mathrm{ev}}},
\end{equation}
and any decoder predicting $\hat{E}_Q$ solely from $(M_L, Q)$ incurs an average error probability $\bar{P}_e = \frac{1}{N_{\mathrm{ev}}}\sum_{m=1}^{N_{\mathrm{ev}}} \PP(\hat{E}_m \neq E_m)$ constrained by the unrelaxed Fano inequality
\begin{equation}
\label{eq:video_fano}
    H_2(\bar{P}_e) \;+\; \bar{P}_e \log_2\bigl(|\Vocab_{\mathrm{ev}}| - 1\bigr) \;\ge\; h_0 \;-\; \frac{B_{\mathrm{mem}}}{N_{\mathrm{ev}}},
\end{equation}
where $H_2(\cdot)$ is the binary entropy function. In particular, whenever $N_{\mathrm{ev}}\,h_0 > B_{\mathrm{mem}}$, $\bar{P}_e$ is strictly bounded away from zero for \emph{any} $h_0 > 0$ (including binary events $|\Vocab_{\mathrm{ev}}| = 2$ with $h_0 \le 1$, where $\bar{P}_e \ge H_2^{-1}(h_0 - B_{\mathrm{mem}}/N_{\mathrm{ev}}) > 0$ with $H_2^{-1}: [0, 1] \to [0, 1/2]$ denoting the lower-branch inverse).
\end{proposition}

\begin{proof}
Because $M_L$ is a discrete (or quantized) deterministic or stochastic function of $V_{1:L}$ independent of $Q$, non-negativity of discrete conditional entropy ($H(M_L \mid E_{1:N_{\mathrm{ev}}}) \ge 0$)~\cite{cover2006elements} gives $I(E_1, \dots, E_{N_{\mathrm{ev}}};\, M_L) = H(M_L) - H(M_L \mid E_{1:N_{\mathrm{ev}}}) \le H(M_L) \le B_{\mathrm{mem}}$. Expanding via the chain rule and using the independence of $\{E_m\}_{m=1}^{N_{\mathrm{ev}}}$ (so $H(E_m \mid E_{<m}) = H(E_m)$) together with conditioning reducing entropy ($H(E_m \mid M_L, E_{<m}) \le H(E_m \mid M_L)$):
\[
    B_{\mathrm{mem}} \;\ge\; I(E_{1:N_{\mathrm{ev}}};\, M_L)
    \;=\; \sum_{m=1}^{N_{\mathrm{ev}}} \Bigl[H(E_m) - H(E_m \mid M_L, E_{<m})\Bigr]
    \;\ge\; \sum_{m=1}^{N_{\mathrm{ev}}} \Bigl[h_0 - H(E_m \mid M_L)\Bigr].
\]
Rearranging and dividing by $N_{\mathrm{ev}}$ yields Equation~\eqref{eq:video_lower_bound}. By the data processing inequality and Fano's inequality~\cite{cover2006elements} along the Markov chain $E_m \to M_L \to \hat{E}_m$ for each $m$, $H(E_m \mid M_L) \le H(E_m \mid \hat{E}_m) \le H_2(P_{e,m}) + P_{e,m}\log_2(|\Vocab_{\mathrm{ev}}| - 1)$; averaging over $m = 1, \dots, N_{\mathrm{ev}}$ and applying Jensen's inequality to the concave function $H_2(\cdot)$ yields Equation~\eqref{eq:video_fano}.
\end{proof}

\paragraph{Diagnostic implication.}
For the industrial video, sample retrospective event queries independently of the stream when testing the uniform-query bound. Report naturally occurring queries separately, since a memory optimized for frequent events can perform well on that distribution. Access to archived clips adds information beyond $M_L$ and changes the premise of Proposition~\ref{prop:video_dpi}.

\begin{remark}[Correlated Temporal Streams and Joint Event Entropy]
\label{rem:video_effective_k}
Real-world videos exhibit strong temporal correlation across adjacent frames, so $H(E_{1:N_{\mathrm{ev}}}) < \sum_{m=1}^{N_{\mathrm{ev}}} H(E_m)$ and raw pixel entropy $H(V_{1:L})$ is dominated by sensor noise. For correlated discrete semantic event processes $\mathcal{S}_{1:L}$, bounded discrete memory ($I(\mathcal{S}_{1:L}; M_L) \le H(M_L) \le B_{\mathrm{mem}}$) governs the \emph{joint} conditional entropy $H(\mathcal{S}_{1:L} \mid M_L) \ge H(\mathcal{S}_{1:L}) - B_{\mathrm{mem}}$ (rather than naively substituting an effective count into the independent-event average of Equation~\eqref{eq:video_lower_bound}). Under a stationary positive semantic entropy rate $\bar{h}_{\mathrm{ev}} = \lim_{L\to\infty} H(\mathcal{S}_{1:L})/L > 0$, total irreducible information loss $H(\mathcal{S}_{1:L} \mid M_L) \ge L\,\bar{h}_{\mathrm{ev}} - B_{\mathrm{mem}}$ still grows linearly with recording duration $L$.
\end{remark}

\begin{remark}[Storage--Compute Trade-Off in Dual-System Video Agents]
\label{rem:video_bypass}
Query-conditioned two-stage systems (e.g., maintaining a compact System-1 index and re-encoding high-resolution frames via System-2 upon seeing $Q$) overcome Equation~\eqref{eq:video_lower_bound} \emph{only} because they retain external storage access to the raw stream $V_{1:L}$ (whose storage exceeds $B_{\mathrm{mem}}$) and pay additional query-time retrieval and re-encoding compute. In strictly irreversible online streaming where discarded frames cannot be re-read once evicted, any System-1 summary of capacity $B_{\mathrm{mem}}$ remains governed by Proposition~\ref{prop:video_dpi} whenever retrospective queries arrive after frame eviction.
\end{remark}

Proposition~\ref{prop:video_dpi} and Remarks~\ref{rem:video_effective_k}--\ref{rem:video_bypass} clarify a key empirical pattern in 2026 video reasoning while separating three distinct epistemic tiers: (i)~as a \emph{theoretical limit}, once duration scales into the regime $L\,\bar{h}_{\mathrm{ev}} \gg B_{\mathrm{mem}}$ (or $N_{\mathrm{ev}} \gg B_{\mathrm{mem}}/h_0$ for independent events), any query-agnostic fixed-capacity representation loses retrospective information; (ii)~as \emph{empirical observations}, structured index harnesses and dual-system retrieval agents (\textsc{VideoJSON}, \textsc{LoopSeek}) outperform fixed-budget neural compression on specific multi-hour benchmarks; and (iii)~whether dual-system architectures strictly dominate long-context neural memory under matched total storage, indexing, and P95 query latency budgets remains a \emph{design hypothesis} requiring controlled comparisons.

\subsection{Task Hierarchy and Four Architectural Regimes}
Foundational works established video instruction dialogue (\textsc{Video-ChatGPT}~\cite{maaz2023videochatgpt}), 20-task temporal order sensitivity (\textsc{MVBench}~\cite{li2023mvbench}), duration-stratified and multi-task long-video benchmarking (\textsc{Video-MME}~\cite{fu2024videomme}, \textsc{LongVideoBench}~\cite{wu2024longvideobench}, \textsc{MLVU}~\cite{zhou2025mlvu}), disciplinary knowledge acquisition (\textsc{Video-MMMU}~\cite{hu2025videommmu}), sequence-parallel long-context training (\textsc{LongVILA}~\cite{chen2024longvila}), and memory-augmented keyframe search (\textsc{VideoAgent}~\cite{fan2024videoagent}). Bridging toward 2026, early-2025 milestones introduced training-free in-context KV-cache retrieval for streaming video QA (\textsc{ReKV}~\cite{di2025rekv}), temporal-order-aware GRPO (\textsc{Video-R1}~\cite{feng2025videor1}), and spatio-temporal reinforcement fine-tuning (\textsc{VideoChat-R1}~\cite{li2025videochatr1}).

Tasks across our corpus stratify into six ascending complexity tiers: (1) coarse summarization; (2) temporal event localization; (3) cross-frame entity coreference; (4) causal and counterfactual inference; (5) long-horizon counting and object state tracking; and (6) strictly causal online streaming QA. Table~\ref{tab:video_strategies} compares the four architectural regimes addressing this hierarchy.

\begin{table}[!htb]
\centering
\caption{Comparison of the four architectural regimes in Video Reasoning relative to Proposition~\ref{prop:video_dpi}.}
\label{tab:video_strategies}
\footnotesize
\setlength{\tabcolsep}{4.5pt}
\renewcommand{\arraystretch}{1.14}
\begin{tabularx}{\textwidth}{L{2.50cm} L{3.55cm} L{3.80cm} Y}
\toprule
\thdr{Regime} & \thdr{Mechanism} & \thdr{Representative Works} & \thdr{Scaling Behavior \& Failure Mode} \\
\midrule
Principled Sparse Sampling & Optimal transport, empirical-null selection, or adaptive token allocation & \textsc{NullTok}~\cite{zhang2026nulltok}, \citet{zhao2026otframe}, \textsc{TESS}~\cite{lu2026tess}, \textsc{AdaAlloc}~\cite{an2026adaalloc} & Low latency; fragile if sparse heuristics miss brief events \\
\addlinespace[2pt]
Compressed Neural Memory & Long-context parallelism, KV-cache retrieval, or grid attention & \textsc{LongVILA}~\cite{chen2024longvila}, \textsc{ReKV}~\cite{di2025rekv}, \textsc{FCA}~\cite{eltahir2026fca}, \citet{feng2026dynamicvideo} & Bounded working memory; query-agnostic neural summaries hit Prop.~\ref{prop:video_dpi} floor \\
\addlinespace[2pt]
Event-Structured Grounding \& Indexes & Pre-indexed event chains, structured JSON harnesses, temporal CoT \& OPD & \mbox{\textsc{Video-OPD}}~\cite{li2026videoopd}, \textsc{VideoJSON}~\cite{guo2026videojson}, \mbox{\textsc{EC-RAG}}~\cite{qin2026ecrag}, \textsc{EventCoT}~\cite{song2026eventcot}, \textsc{EventLens}~\cite{zhang2026eventlens} & Scales to multi-day archives via external storage (Rem.~\ref{rem:video_bypass}); bounded by indexing errors \\
\addlinespace[2pt]
Dual-System Active Video Agents & Decoupled System-1 search + System-2 answering, RL sandboxes, multi-video agents & \textsc{VideoAgent}~\cite{fan2024videoagent}, \textsc{LoopSeek}~\cite{wang2026loopseek}, \textsc{VMSA}~\cite{choi2026vmsa}, \textsc{CueKFS}~\cite{kang2026cuekfs}, \textsc{RACER}~\cite{huang2026racer} & Overcomes Prop.~\ref{prop:video_dpi} only by retaining external raw archive (Rem.~\ref{rem:video_bypass}); higher storage \& multi-turn latency \\
\bottomrule
\end{tabularx}
\end{table}

\subsection{Key 2026 Architectural Developments}
Four major research threads illustrate the shift toward query-conditioned, structured temporal reasoning:
\begin{itemize}[leftmargin=1.5em, itemsep=2pt]
    \item \textbf{Dual-System Decoupling and Interactive Video RL:} \textsc{LoopSeek}~\cite{wang2026loopseek} explicitly decouples lightweight System-1 visual search from deliberate System-2 answering. Parallel agentic systems advance cue-driven keyframe selection (\textsc{CueKFS}~\cite{kang2026cuekfs}), reflective tool-based retrieval (\textsc{RACER}~\cite{huang2026racer}), adaptive reasoning pacing (\textsc{VideoScout}~\cite{xu2026videoscout}), skill-based memory agents (\textsc{VMSA}~\cite{choi2026vmsa}), co-evolving memory and retrieval (\textsc{VideoEvolve}~\cite{xu2026videoevolve}), interactive and multi-agent RL environments (\textsc{VideoGym}~\cite{wang2026videogym}, \citet{zhang2026masirlvideo}), and global cross-video coordination (\textsc{MVAgent}~\cite{wei2026mvagent}, \textsc{SYNCR}~\cite{ghazanfari2026syncr}).
    \item \textbf{Minimal Structured Harnesses Challenging Bespoke Neural Memory:} Directly echoing Proposition~\ref{prop:video_dpi}, \textsc{VideoJSON}~\cite{guo2026videojson} demonstrates that a minimal structured JSON index harness outperforms specialized neural memory networks on multi-day videos, while \textsc{VidHarness}~\cite{liang2026vidharness} evolves cost-efficient video harnesses automatically.
    \item \textbf{On-Policy Distillation, Event-Structure RL, and Sparse-from-Dense Supervision:} Addressing the sparse episode-level credit and heavy rollout overhead of temporal GRPO (\textsc{Video-R1}~\cite{feng2025videor1}) and spatio-temporal RFT (\textsc{VideoChat-R1}~\cite{li2025videochatr1}), \textsc{Video-OPD}~\cite{li2026videoopd} introduces dense token-level reverse-KL on-policy distillation with teacher-validated disagreement focusing for temporal video grounding. Complementarily, \textsc{Less from More}~\cite{sun2026lessfrommore} reinforces sparse-frame reasoning using dense-frame references, \textsc{EventLens}~\cite{zhang2026eventlens} rewards alignment with temporal event structure, and \textsc{EventCoT}~\cite{song2026eventcot} structures temporal localization as event-centric chains of thought.
    \item \textbf{Causal Streaming Recall, Bias Diagnosis, and Degradation Robustness:} For strictly causal streaming video QA, \citet{cui2026streamingrecall} introduce context-aware multi-evidence recall linking past observations to present queries; \textsc{FCA}~\cite{eltahir2026fca} and modular dynamic-granularity models~\cite{feng2026dynamicvideo} scale single-pass probing; and new diagnostic studies expose long-video MLLM biases~\cite{liang2026videobias}, visual-degradation fragility (\textsc{GRAPE-Bench}~\cite{zhang2026grapebench}), and $360^\circ$ omnidirectional challenges (\textsc{OmniV-Bench}~\cite{yang2026omnivbench}).
\end{itemize}

\paragraph{Scope, Trade-Offs, and Alternatives.}
Long-video architectures target \emph{temporal memory eviction and cross-timestamp causal recall}; method selection hinges strictly on \emph{information access conditions} (whether an external raw archive can be re-read after ingestion). Returning to the 2-hour industrial video running example (Section~\ref{sec:running_example}), when external archive storage is available, event-structured indexing paired with System-2 frame recall (inference-level or RL-tuned) outperforms single-pass neural compression on rare brief events, at the cost of external storage, preprocessing latency, and indexing misses; conversely, on short clips ($<5$\,min) or strictly irreversible edge streaming where raw frames cannot be archived, sparse sampling or compressed KV/neural memory is preferable despite Proposition~\ref{prop:video_dpi}'s capacity ceiling. \emph{Evidence strength:} the capacity floor is a theoretical result, archive-backed superiority on multi-day benchmarks is a suite-specific empirical observation~\cite{guo2026videojson,wang2026loopseek}, and full end-to-end Pareto dominance across storage, indexing, and P95 query latency remains a design hypothesis.

%% file: sections/08_efficient_reasoning.tex
\section[Efficient Visual Reasoning]{Efficient Visual Reasoning: The Rate--Distortion--Computation Frontier}
\label{sec:efficient}

Stacking grounding, latent deliberation, active tools, and long-video memory raises an unavoidable systems reality in Stage~V: \textbf{uncontrolled visual reasoning is slow, memory-bound, and prone to accuracy degradation when models deliberate too long.} Efficient Visual Reasoning (130 tracked 2026 papers, 13.1\%; expanding from 3 to 38 papers/month between June and October 2026) governs the compression operator $\Phi_{\theta_{\mathrm{vis}}}$ and compute prices $\boldsymbol{\lambda}$ in Equation~\eqref{eq:unified_obj}. Unlike text-only reasoning, multimodal inference incurs a \textbf{bimodal cost ledger}: prefill computation over hundreds to thousands of visual tokens ($C_{\mathrm{enc}}$) compounded by sequential autoregressive decoding over multi-step reasoning traces ($C_{\mathrm{delib}}$).

\subsection{Cognitive Overthinking and Optimal Stopping Under Fixed Perception}
A recurring empirical finding in multimodal reasoning models is \emph{overthinking}: on perceptually straightforward visual questions, allowing longer chains of thought frequently \emph{decreases} accuracy~\cite{bao2025overthinking,zhou2026thinkwise}.

\begin{intuition}[Why Thinking Longer Can Hurt---and How Active Vision Helps (Lemma~\ref{lem:overthinking} \& Corollary~\ref{cor:active_break})]
Deliberating longer over a fixed, low-acuity observation can hurt accuracy: once forced early-exit accuracy $p_t$ is already high, the risk of drifting from right to wrong ($\epsilon_t$) outweighs the chance of recovering from an error ($\delta_t$). The two principled responses are halting early at $T^*$ or acquiring fresh pixels via an active zoom/crop action.
\end{intuition}

Operationalizing intermediate answer accuracy via forced early-exit probing explains this transition cleanly:

\begin{lemma}[One-Step Overthinking Condition and Myopic Stopping Rule]
\label{lem:overthinking}
Consider a passive visual reasoner (no external perceptual actions, fixed encoded observation $\tilde{o}$, test-time outcome utility $R_{\mathrm{out}}(\hat{y}, y^*) = \mathbb{I}[\hat{y} = y^*]$ with $R_{\mathrm{vis}} \equiv 0$) evaluated by \emph{early-exit forced-answer probing} at each deliberation step $t$: let $p_t = \PP(\hat{y}_t = y^*) \in (0, 1)$ denote the accuracy obtained if the model is forced to emit a final answer from state $z_t$. Define the history-marginalized step-transition rates $\delta_t = \PP(\hat{y}_{t+1} = y^* \mid \hat{y}_t \neq y^*) \ge 0$ (deductive recovery) and $\epsilon_t = \PP(\hat{y}_{t+1} \neq y^* \mid \hat{y}_t = y^*) > 0$ (perceptual drift), both empirically estimable offline by probing trajectories across steps $t$ and $t+1$. Without assuming the autoregressive Transformer is Markovian:
\begin{enumerate}[leftmargin=1.6em, itemsep=1pt]
    \item Expected accuracy changes by $\Delta p_t = p_{t+1} - p_t = (1 - p_t)\delta_t - p_t \epsilon_t$, so single-step accuracy degrades ($\Delta p_t < 0$) whenever
    \begin{equation}
    \label{eq:overthinking_cond}
        \frac{\delta_t}{\epsilon_t} \;<\; \frac{p_t}{1 - p_t};
    \end{equation}
    \item Under per-step deliberation cost $\lambda_{\mathrm{think}}\,\Delta C_{\mathrm{delib}} \ge 0$, the \emph{myopic (one-step)} stopping step satisfies
    \begin{equation}
    \label{eq:stopping_rule}
        T^* \;=\; \inf\Bigl\{ t \ge 1 \;:\; (1 - p_t)\delta_t - p_t \epsilon_t \;\le\; \lambda_{\mathrm{think}}\,\Delta C_{\mathrm{delib}} \Bigr\}.
    \end{equation}
\end{enumerate}
\end{lemma}

\begin{proof}
Viewing $\delta_t$ and $\epsilon_t$ as effective marginal transition probabilities obtained by marginalizing over the full autoregressive history $z_{1:t}$, the law of total probability holds unconditionally:
\[
    p_{t+1} = p_t(1 - \epsilon_t) + (1 - p_t)\delta_t \implies \Delta p_t = p_{t+1} - p_t = (1 - p_t)\delta_t - p_t\epsilon_t.
\]
Hence $\Delta p_t < 0 \iff (1 - p_t)\delta_t < p_t\epsilon_t \iff \delta_t / \epsilon_t < p_t / (1 - p_t)$, yielding Equation~\eqref{eq:overthinking_cond}. Since $\Delta C_{\mathrm{enc}} = \Delta C_{\mathrm{act}} = 0$ under passive fixed perception, incorporating the marginal compute cost $\lambda_{\mathrm{think}}\Delta C_{\mathrm{delib}}$ into $\Delta \mathcal{J}_t = \Delta p_t - \lambda_{\mathrm{think}}\Delta C_{\mathrm{delib}} \le 0$ directly yields the myopic stopping rule of Equation~\eqref{eq:stopping_rule}.
\end{proof}

\begin{remark}[Multi-Step Non-Monotonicity and Observable Runtime Proxies]
\label{rem:multistep_oracle}
Two qualifications connect Lemma~\ref{lem:overthinking} to practical deployment: (i)~\emph{multi-step non-monotonicity}---Equation~\eqref{eq:stopping_rule} is strictly one-step myopic; in multi-step geometric or multi-panel chart derivations, setup steps can exhibit $\Delta p_t \le 0$ before accuracy jumps at step $t+k$, so multi-step optimality requires an $h$-step lookahead or Bellman continuation value $V_{t+1}(z_t) - p_t > \lambda_{\mathrm{think}}\Delta C_{\mathrm{delib}}$ (making Equation~\eqref{eq:stopping_rule} exact only once expected future marginal returns are non-increasing); and (ii)~\emph{oracle vs.\ observable proxies}---because ground-truth $(p_t, \delta_t, \epsilon_t)$ are unobservable at test time, deployable controllers approximate Equation~\eqref{eq:stopping_rule} using observable signals such as answer-logit entropy, self-consistency agreement margins, or calibrated PRM scores~\cite{bao2025overthinking,zhou2026thinkwise,reddy2026humbleprm}.
\end{remark}

\begin{corollary}[Sufficient Condition for Active Vision to Escape Overthinking]
\label{cor:active_break}
Suppose at a step $t$ in the overthinking regime ($(1 - p_t)\delta_t < p_t\epsilon_t$), the system invokes an external perceptual action $a_{t+1} \in \Act_{\mathrm{ext}}$ (Section~\ref{sec:agentic}) returning a fresh observation $o_{t+1}$ (encoded as $\tilde{o}_{t+1}$) that improves transition rates to $(\delta_t', \epsilon_t')$ satisfying $\delta_t' \ge \delta_t$ and $\epsilon_t' \le \epsilon_t$ with at least one strict inequality (note that positive mutual information alone does not guarantee this improvement if $o_{t+1}$ introduces distracting clutter). Whenever $(1 - p_t)\delta_t' - p_t\epsilon_t' > \lambda_{\mathrm{in}}\,\Delta C_{\mathrm{enc}}(\tilde{o}_{t+1}) + \lambda_{\mathrm{act}} C_{\mathrm{act}}(a_{t+1}) + \lambda_{\mathrm{think}}\Delta C_{\mathrm{delib}}$, active perception strictly breaks the single-step fixed-perception ceiling of Lemma~\ref{lem:overthinking} and restores positive marginal utility.
\end{corollary}

\begin{proof}
Substituting $(\delta_t', \epsilon_t')$ into $\Delta p_t' = (1 - p_t)\delta_t' - p_t\epsilon_t'$ immediately gives $\Delta \mathcal{J}_t' = \Delta p_t' - \lambda_{\mathrm{in}}\,\Delta C_{\mathrm{enc}}(\tilde{o}_{t+1}) - \lambda_{\mathrm{act}} C_{\mathrm{act}}(a_{t+1}) - \lambda_{\mathrm{think}}\Delta C_{\mathrm{delib}} > 0 \ge \Delta \mathcal{J}_t$ (noting that halting yields zero marginal change while continuing passively yields $\Delta \mathcal{J}_t < 0$), strictly improving expected objective value over both halting and continuing passive deliberation.
\end{proof}

Lemma~\ref{lem:overthinking}, Remark~\ref{rem:multistep_oracle}, and Corollary~\ref{cor:active_break} clarify why single-axis test-time scaling (increasing $T$ alone) stalls on vision tasks: under the one-step assumptions, without either reducing $\epsilon_t$ via better visual grounding (Section~\ref{sec:multimodal}) or acquiring informative observations via active perception ($\Act \supsetneq \{a_{\mathrm{stop}}\}$, Section~\ref{sec:agentic}), extra reasoning steps enter the overthinking regime whenever $p_t$ is already high. Compute-optimal scaling therefore requires \textbf{jointly allocating} perceptual input budget ($B_{\mathrm{vis}}$), internal deliberation depth ($T$), and external actions ($K$).

\subsection[Visual Input Compression: Pruning to Principled Recovery]{Visual Input Compression: From Heuristic Pruning to Principled Recovery}
Early works demonstrated strong attention sparsity over visual tokens in deep LLM layers (\textsc{FastV}~\cite{chen2024fastv}) and adaptive token merging (\textsc{LLaVA-PruMerge}~\cite{shang2024prumerge}). A pivotal 2024~Q4--2025~Q1 wave broadened this design space across text-guided rank-adaptive sparsification with token recycling (\textsc{SparseVLM}~\cite{zhang2024sparsevlm}), progressive stage-wise pruning across decoder depth (\textsc{PyramidDrop}~\cite{xing2024pyramiddrop}), text-agnostic encoder-side dominant token compression (\textsc{VisionZip}~\cite{yang2024visionzip}), hybrid convolutional--attention vision encoders minimizing high-resolution token counts (\textsc{FastVLM}~\cite{vasu2024fastvlm}), and training-free Max--Min Diversity pruning (\textsc{DivPrune}~\cite{alvar2025divprune}). Mechanistically, token-importance scoring evolved across three successive operator generations (Figure~\ref{fig:operators}(B)):
\begin{equation}
\label{eq:pruning_operators}
    \underbrace{s_i = \mathrm{Attn}(q, v_i)}_{\text{Gen-1: Attention Saliency}}
    \;\;\longrightarrow\;\;
    \underbrace{s_i^{\mathrm{div}} = s_i - \eta \max_{j \in \mathcal{S}} \mathrm{sim}(v_i, v_j)}_{\text{Gen-2: Relevance--Diversity / MMDP}}
    \;\;\longrightarrow\;\;
    \underbrace{s_i^{\mathrm{out}} = \KL\!\bigl(p(y \mid \tilde{O}, q) \,\|\, p(y \mid \tilde{O}_{\setminus i}, q)\bigr)}_{\text{Gen-3: Causal / Output-Shift Fidelity}},
\end{equation}
where $\mathcal{S}$ denotes the already-selected visual token subset, $\tilde{O}$ is the encoded visual token set, and $\tilde{O}_{\setminus i}$ removes visual token $v_i$. Table~\ref{tab:efficient_taxonomy} organizes 2024--2026 visual compression and budget-governance methods by execution stage, training requirement, selection criterion, and high-density OCR/chart degradation risk.

\input{figures/fig_operators}

\begin{table}[!htb]
\centering
\caption{Structured taxonomy of Efficient Visual Reasoning methods across execution stage, training requirement, selection criterion, representative works, and dense-text/chart degradation risk.}
\label{tab:efficient_taxonomy}
\footnotesize
\setlength{\tabcolsep}{4pt}
\renewcommand{\arraystretch}{1.13}
\begin{tabularx}{\textwidth}{L{2.35cm} L{1.55cm} L{2.45cm} L{3.65cm} Y}
\toprule
\thdr{Stage / Family} & \thdr{Training} & \thdr{Selection Criterion} & \thdr{Representative Works} & \thdr{Dense OCR / Chart Risk} \\
\midrule
Pre-LLM \& Encoder Compression & Mixed (Free / Tuned) & Hybrid conv--ViT, dominant merging, spectral/pre-LLM pruning & \textsc{FastVLM}~\cite{vasu2024fastvlm}, \textsc{VisionZip}~\cite{yang2024visionzip}, \textsc{VPRune}~\cite{lv2026vprune}, \citet{shin2026spectralprune}, \citet{zhong2026beyondselection} & High if query-agnostic compression drops fine print \\
\addlinespace[2pt]
In-LLM Attention \& Diversity Pruning & Training-Free & Cross-attention saliency, MMDP diversity, sink-aware filtering & \textsc{FastV}~\cite{chen2024fastv}, \textsc{PruMerge}~\cite{shang2024prumerge}, \textsc{SparseVLM}~\cite{zhang2024sparsevlm}, \textsc{PyramidDrop}~\cite{xing2024pyramiddrop}, \textsc{DivPrune}~\cite{alvar2025divprune}, \textsc{SinkPruner}~\cite{li2026sinkpruner} & High on fine-print OCR/charts~\cite{huang2026fineprint}; sensitive to sink bias~\cite{wyatt2026sinktoken} \\
\addlinespace[2pt]
Causal, Info-Gain \& Recovery Pruning & Free / Light Recovery & Output KL shift, causal ablation, distortion rectification & \mbox{\textsc{FP-Prune}}~\cite{zhao2026fpprune}, \textsc{CAPruner}~\cite{zheng2026causalprune}, \textsc{DiFiT}~\cite{zhang2026difit}, \textsc{CAR}~\cite{jiang2026car}, \citet{cho2026rectifyprune}, \citet{yin2026rescueprune} & Low--moderate; preserves task-causal fine tokens \\
\addlinespace[2pt]
KV-Cache, Video \& Embodied VLA & Free / Tuned & Spatiotemporal pruning, KV page bases, motor-action relevance & \textsc{PURA}~\cite{sun2026pura}, \textsc{VidToC}~\cite{xiao2026vidtoc}, \textsc{LoopZip}~\cite{huang2026loopzip}, \textsc{OVAL}~\cite{shahbazi2026oval}, \mbox{\textsc{APS-VLA}}~\cite{xing2026apsvla}, \textsc{FastVLA}~\cite{xu2026fastvla} & Moderate; action-guided pruning trades global context for control speed \\
\addlinespace[2pt]
Thinking Budget \& Adaptive Routing & Tuned / Hybrid & Early stopping, difficulty routing, latent--text switching & \citet{bao2025overthinking}, \textsc{ThinkWise}~\cite{zhou2026thinkwise}, \citet{kang2026switchlatent}, \citet{zhou2026thinkaloud}, $R^2$~\cite{zhao2026r2redundant} & Low if router preserves full visual tokens on hard queries \\
\bottomrule
\end{tabularx}
\end{table}

Across these five families, late-2026 visual compression matured along four mechanistic shifts: (1)~\emph{reliability auditing and recovery}---diagnosing failure modes of naive saliency or relevance--diversity heuristics~\cite{song2026reliableprune,huang2026reldiversity}, rectifying post-pruning feature distortion~\cite{cho2026rectifyprune}, and recovering accuracy via lightweight fine-tuning~\cite{yin2026rescueprune}; (2)~\emph{causal and task-aware importance}---replacing raw attention weights with information gain, counterfactual output shift, cross-modal residuals, stepwise glance-then-select, or small-VLM disagreement signals (\textsc{FP-Prune}~\cite{zhao2026fpprune}, \textsc{CAPruner}~\cite{zheng2026causalprune}, \textsc{DiFiT}~\cite{zhang2026difit}, \textsc{CAR}~\cite{jiang2026car}, \textsc{DIPrune}~\cite{yang2026diprune}, \textsc{AnchorPrune}~\cite{oh2026anchorprune}, \textsc{TReVS}~\cite{wang2026trevs}, \citet{ou2026residualprune}, \citet{he2026stepwisetoken}, \citet{wang2026glanceselect}, \citet{li2026disagreeprune}); (3)~\emph{attention-sink mechanics and continuous parameterization}---resolving the dual role of visual attention sinks~\cite{li2026sinkpruner,wyatt2026sinktoken} and moving beyond hard token dropping toward continuous token parameterization~\cite{zhong2026beyondselection}; and (4)~\emph{domain-specialized KV-cache and VLA compression}---protecting fine-print OCR~\cite{huang2026fineprint}, compressing looped-VLM and video KV caches (\textsc{LoopZip}~\cite{huang2026loopzip}, \textsc{OVAL}~\cite{shahbazi2026oval}, \textsc{PURA}~\cite{sun2026pura}, \textsc{VidToC}~\cite{xiao2026vidtoc}), and conditioning token retention directly on robotic motor actions (\textsc{APS-VLA}~\cite{xing2026apsvla}, \textsc{ActPrune}~\cite{moon2026actprune}, \textsc{FastVLA}~\cite{xu2026fastvla}, \textsc{FlowPAC}~\cite{cheng2026flowpac}, \textsc{POKE}~\cite{lee2026poke}).

\subsection[Thinking-Budget Governance and 3D Compute Allocation]{Thinking-Budget Governance and Coupled Test-Time Compute Allocation}
Complementing visual input compression, thinking-budget methods directly operationalize Equation~\eqref{eq:stopping_rule}: learning to stop overthinking at test time~\cite{bao2025overthinking}, difficulty- and visual-complexity-aware metacognitive routing (\textsc{ThinkWise}~\cite{zhou2026thinkwise}), adaptive switching between low-cost latent states and explicit textual CoT~\cite{kang2026switchlatent,zhou2026thinkaloud}, and suppressing redundant external visual tool calls ($R^2$~\cite{zhao2026r2redundant}).

Unifying visual compression, decoding depth, and external tool invocation under a wall-clock serving latency budget $B_{\mathrm{total}}$ (measured in milliseconds, with every cost function below in milliseconds per turn or step) yields a \textbf{Coupled 3D Test-Time Compute Allocation Problem}:
\begin{equation}
\label{eq:3d_scaling}
\begin{aligned}
    \max_{\{B_{\mathrm{vis}}^{(k)},\, T_k\},\, K} \quad
    & \E\!\left[\mathrm{Acc}\!\left(\{B_{\mathrm{vis}}^{(k)}, T_k\}, K\right)\right] \\
    \text{s.t.} \quad
    & \sum_{k=0}^{K}\!\Bigl[c_{\mathrm{prefill}}\!\bigl(\Delta B_{\mathrm{vis}}^{(k)}, B_{\mathrm{vis}}^{(k-1)}\bigr) + T_k \cdot c_{\mathrm{dec}}\!\bigl(B_{\mathrm{vis}}^{(k)}\bigr)\Bigr] \\
    & + K \cdot c_{\mathrm{env}} \;\le\; B_{\mathrm{total}},
\end{aligned}
\end{equation}
where $B_{\mathrm{vis}}^{(k)} = \sum_{j=0}^{k} \Delta B_{\mathrm{vis}}^{(j)}$ ($B_{\mathrm{vis}}^{(-1)} = 0$) is the cumulative active visual token count resident in the KV cache after external action $k$ (noting that incremental prefill attends over existing cached tokens $B_{\mathrm{vis}}^{(k-1)}$), $T_k$ is the number of deliberation steps in turn $k$ (counting the first update on each view, with total steps $T = \sum_{k=0}^K T_k$), and $c_{\mathrm{env}}$ is per-action environment round-trip latency. (Note that \emph{parallel test-time scaling}---sampling $N$ independent trajectories or tree-search branches scored by a visual PRM at verification cost $C_{\mathrm{verif}}$---adds an orthogonal fourth budget axis $N$, multiplying sequential compute unless parallelized across accelerators.)

Equation~\eqref{eq:3d_scaling} makes the \textbf{bilinear multi-turn KV-cache coupling} explicit: each of the $K$ external visual actions appends $\Delta B_{\mathrm{vis}}^{(k)}$ incremental tokens to the active KV cache, increasing $B_{\mathrm{vis}}^{(k)}$ for every subsequent decoding step $T_k$. Importantly, per-token decode latency reflects both model-weight reads and KV-cache traffic: \emph{decode-time savings from visual token reduction scale with the share of KV-cache traffic in per-token memory reads, which grows with visual context length and serving batch size} (whereas weight reads dominate at batch size~1 under short contexts). In long-context, multi-turn, and batched serving regimes, co-designing visual token reduction with optimal stopping $T^*$ can therefore yield super-additive serving gains---provided compression does not erase critical fine print and trigger compensatory zoom/retry actions that raise $K \cdot c_{\mathrm{env}}$ and net wall-clock latency (a key cross-axis side effect captured by Equation~\eqref{eq:3d_scaling}).

\paragraph{Practitioner's Heuristic Decision Recipe Under Latency Constraints.}
Translating Equation~\eqref{eq:3d_scaling} into engineering heuristics (representative target regimes rather than hard hardware cutoffs) yields three practical deployment profiles:
\begin{itemize}[leftmargin=1.5em, itemsep=1.5pt]
    \item \textbf{Hard Real-Time Closed-Loop Control (heuristic target $B_{\mathrm{total}} < 50\text{ ms}$; e.g., robotic VLA control, high-speed industrial inspection):} Disable autoregressive textual CoT ($T_{\mathrm{text}} = 0$) and external tools ($K = 0$); pair action-guided pre-LLM token pruning (\textsc{APS-VLA}~\cite{xing2026apsvla}, \textsc{FastVLA}~\cite{xu2026fastvla}) with shallow continuous latent state recurrences (\textsc{LaST0.5}~\cite{zhang2026last05}, \textsc{Physical Words}~\cite{liu2026physicalwords}).
    \item \textbf{Interactive High-Density Visual Analysis (heuristic target $B_{\mathrm{total}} \approx 1\text{--}5\text{ s}$; e.g., scientific charts, pathology slides, desktop assistants):} Deploy bimodal metacognitive routing (\textsc{ThinkWise}~\cite{zhou2026thinkwise}, explicit--latent switching~\cite{kang2026switchlatent}) so low-uncertainty queries halt early at $T^*$ while high-uncertainty regions trigger bounded local crop/zoom actions (e.g., $K \le 3$; \textsc{Pixel Reasoner}~\cite{su2025pixelreasoner}, \textsc{EVA}~\cite{lei2026eva}) with cross-magnification provenance checks (\textsc{PyraFault}~\cite{wang2026trustzoom}).
    \item \textbf{Offline Long-Horizon Archive Analysis (heuristic target $B_{\mathrm{total}} \sim \text{minutes}$; e.g., multi-hour surveillance, meetings, multi-video forensics):} Avoid single-pass full-context compression (Proposition~\ref{prop:video_dpi}); build a lightweight structured System-1 event index over the stored video archive (\textsc{VideoJSON}~\cite{guo2026videojson}, \textsc{EC-RAG}~\cite{qin2026ecrag}) paired with iterative query-conditioned System-2 high-resolution frame recall (\textsc{LoopSeek}~\cite{wang2026loopseek}, \textsc{RACER}~\cite{huang2026racer}).
\end{itemize}

\paragraph{Scope, Trade-Offs, and Alternatives.}
Efficient visual reasoning targets \emph{redundant visual prefill, KV-cache bloat, and cognitive overthinking} and spans both \emph{training-free inference plugins} (e.g., \textsc{FastV}, \textsc{DivPrune}) and \emph{lightly trained routers or recovery adapters}. On the dense-chart running example (Table~\ref{tab:diagnostic_matrix}), if accuracy holds before pruning yet fails afterward, relaxing the compression ratio or switching from attention-saliency to causal/output-shift pruning (\textsc{CAPruner}, \textsc{CAR}) may be more effective than adding external tool retries. Conversely, aggressive query-agnostic pruning should be avoided on high-density OCR, fine-print plots, and multi-hop GUI layouts, where preserving full visual resolution or adopting dynamic difficulty routing is safer; similarly, early stopping should be disabled when multi-step derivations exhibit non-monotonic accuracy jumps (Remark~\ref{rem:multistep_oracle}). \emph{Evidence strength:} FLOPs and prefill speedups on general VQA alongside fine-print OCR cliffs are well-documented empirical observations~\cite{chen2024fastv,yang2024visionzip,huang2026fineprint}, whereas net wall-clock gains of joint $(B_{\mathrm{vis}}, T, K)$ dynamic allocators over tuned fixed policies across batched serving regimes remain a design hypothesis requiring end-to-end profiling.

%% file: figures/fig_operators.tex
\begin{figure}[!htb]
\centering
\begin{tikzpicture}[
    x=1pt, y=1pt,
    >={Stealth[length=4.5pt,width=3.8pt]},
    every node/.style={font=\sffamily, text=AcadNavy, inner sep=0pt, outer sep=0pt},
    operator heading/.style={anchor=west, font=\sffamily\bfseries\fontsize{11}{13}\selectfont},
    operator source/.style={anchor=east, text=AcadSlate, font=\sffamily\fontsize{8}{9}\selectfont},
    operator card/.style={draw=LightRule, fill=SubtleBg, line width=0.55pt, rounded corners=4pt},
    operator title/.style={anchor=west, font=\sffamily\bfseries\fontsize{9.4}{11}\selectfont},
    operator formula/.style={font=\fontsize{9.2}{11}\selectfont, align=center},
    operator note/.style={anchor=north west, align=left, text width=124pt,
        font=\sffamily\fontsize{8}{9.8}\selectfont, text=AcadSlate},
    operator chip/.style={draw=LightRule, fill=white, rounded corners=2.3pt, line width=0.55pt,
        font=\sffamily\fontsize{7.5}{9}\selectfont, minimum height=15pt, inner xsep=4pt,
        align=center},
    operator arrow/.style={->, draw=AcadSlate, line width=0.62pt, shorten >=1pt, shorten <=1pt},
    operator token/.style={line width=0.55pt, rounded corners=1.2pt},
]

\node[operator heading] at (0,0) {(A) Multimodal RLVR advantage operators};
\node[operator source] at (450,0) {Sec.~\ref{sec:multimodal} \enspace Eq.~\eqref{eq:rlvr_operators}};
\draw[LightRule, line width=0.65pt] (0,-10) -- (450,-10);

\begin{scope}
    \path[operator card] (0,-17) rectangle (142,-168);
    \node[operator title] at (9,-30) {Outcome-only GRPO};
    \node[operator formula] at (71,-54) {$\hat A(\xi)=r-\bar r$};

    \node[operator chip, fill=AcadTeal!10, minimum width=21pt] (image) at (21,-83) {$X$};
    \node[operator chip, minimum width=21pt] (query) at (21,-105) {$q$};
    \node[operator chip, minimum width=31pt] (enc) at (62,-83) {$\Phi_{\theta_{\mathrm{vis}}}$};
    \node[operator chip, minimum width=31pt] (dec) at (62,-105) {$f_{\theta_{\mathrm{dec}}}$};
    \node[operator chip, fill=AcadBlue!10, minimum width=37pt, minimum height=24pt] (verify) at (112,-94) {Verifier\\$\bar r$};
    \draw[operator arrow] (image) -- (enc);
    \draw[operator arrow] (query) -- (dec);
    \draw[operator arrow] (enc.east) -- ([yshift=4pt]verify.west);
    \draw[operator arrow] (dec.east) -- ([yshift=-4pt]verify.west);

    \draw[LightRule, line width=0.55pt] (9,-123) -- (133,-123);
    \node[operator note] at (9,-130) {\textbf{Shortcut risk.} Zero visual gradient on $\mathcal U$, even with a positive \mbox{net advantage} (Prop.~\ref{prop:rlvr}).};
\end{scope}

\begin{scope}[xshift=154pt]
    \path[operator card] (0,-17) rectangle (142,-168);
    \node[operator title] at (9,-30) {Counterfactual grounding};
    \node[operator formula] at (71,-49) {$\hat A_{\mathrm{cf}}=\hat A(\xi)+\alpha\Delta_{\mathrm{cf}}$};
    \node[operator formula] at (71,-65) {$\Delta_{\mathrm{cf}}=\log\!\frac{\pi(\xi\mid X,q)}{\pi(\xi\mid\tilde X,q)}$};

    \node[operator chip, fill=AcadTeal!10, minimum width=21pt] (image) at (24,-89) {$X$};
    \node[operator chip, fill=AcadAmber!12, minimum width=21pt] (perturb) at (24,-107) {$\tilde X$};
    \node[operator chip, minimum width=30pt] (enc) at (65,-89) {$\theta_{\mathrm{vis}}$};
    \node[operator chip, minimum width=30pt] (encalt) at (65,-107) {$\theta_{\mathrm{vis}}$};
    \node[operator chip, fill=AcadBlue!10, minimum width=31pt] (original) at (112,-89) {$\pi(X)$};
    \node[operator chip, fill=AcadBlue!10, minimum width=31pt] (alternative) at (112,-107) {$\pi(\tilde X)$};
    \draw[operator arrow] (image) -- (enc);
    \draw[operator arrow] (perturb) -- (encalt);
    \draw[operator arrow] (enc) -- (original);
    \draw[operator arrow] (encalt) -- (alternative);

    \draw[LightRule, line width=0.55pt] (9,-123) -- (133,-123);
    \node[operator note] at (9,-130) {\textbf{Visual contrast.} Penalizes rollouts that ignore image evidence.};
\end{scope}

\begin{scope}[xshift=308pt]
    \path[operator card] (0,-17) rectangle (142,-168);
    \node[operator title] at (9,-30) {Token and relational credit};
    \node[operator formula] at (71,-54) {$\hat A_t=w_t^{\mathrm{vis}}\hat A(\xi)+\beta r_t^{\mathrm{PRM}}(z_t,o_t)$};

    \foreach \i/\opacity in {0/80,1/35,2/65,3/25,4/85}{
        \path[operator token, fill=AcadTeal!\opacity, draw=AcadTeal!85]
            ({10+11*\i},-88) rectangle ++(9,-12);
    }
    \node[font=\sffamily\fontsize{7.5}{9}\selectfont, text=AcadSlate] at (36,-109) {Token weights $w_t^{\mathrm{vis}}$};
    \node[operator chip, fill=AcadBlue!10, minimum width=38pt, minimum height=24pt] (prm) at (97,-94) {PRM /\\decoder};
    \node[font=\fontsize{9}{11}\selectfont] (answer) at (132,-94) {$\hat y$};
    \draw[operator arrow] (64,-94) -- (prm.west);
    \draw[operator arrow] (prm) -- (answer);

    \draw[LightRule, line width=0.55pt] (9,-123) -- (133,-123);
    \node[operator note] at (9,-130) {\textbf{Per-step credit.} Helps separate perceptual and deductive errors.};
\end{scope}

\begin{scope}[yshift=-191pt]
\node[operator heading] at (0,0) {(B) Visual token pruning operators};
\node[operator source] at (450,0) {Sec.~\ref{sec:efficient} \enspace Eq.~\eqref{eq:pruning_operators}};
\draw[LightRule, line width=0.65pt] (0,-10) -- (450,-10);

\begin{scope}
    \path[operator card] (0,-17) rectangle (142,-155);
    \node[operator title] at (9,-30) {Cross-attention saliency};
    \node[operator formula] at (71,-53) {$s_i=\operatorname{Attn}(q,v_i)$};

    \node[operator chip, fill=AcadBlue!10, minimum width=19pt] (query) at (22,-81) {$q$};
    \foreach \i/\keep in {0/1,1/0,2/1,3/0,4/0}{
        \pgfmathsetmacro{\leftedge}{44+17*\i}
        \ifnum\keep=1
            \path[operator token, fill=AcadTeal!73, draw=AcadTeal] (\leftedge,-88) rectangle ++(13,-11);
            \draw[operator arrow] (query.east) to[out=0,in=120] ({\leftedge+6.5},-87);
        \else
            \path[operator token, fill=white, draw=AcadGray, densely dashed] (\leftedge,-88) rectangle ++(13,-11);
        \fi
    }
    \node[font=\sffamily\fontsize{7.5}{9}\selectfont, text=AcadSlate] at (71,-110) {FastV};
    \draw[LightRule, line width=0.55pt] (9,-120) -- (133,-120);
    \node[operator note] at (9,-127) {\textbf{Fast to score.} Attention sinks can crowd out sparse context.};
\end{scope}

\begin{scope}[xshift=154pt]
    \path[operator card] (0,-17) rectangle (142,-155);
    \node[operator title] at (9,-30) {Relevance and diversity};
    \node[operator formula] at (71,-53) {$s_i^{\mathrm{div}}=s_i-\eta\max_{j\in\mathcal S}\operatorname{sim}(v_i,v_j)$};

    \foreach \i/\shade in {0/AcadTeal!73,1/white,2/AcadBlue!66,3/white,4/AcadPlum!67}{
        \path[operator token, fill=\shade, draw=AcadGray] ({20+22*\i},-87) rectangle ++(14,-11);
    }
    \foreach \leftedge/\rightedge in {27/49,71/93}{
        \draw[AcadAmber!90!black, dashed, line width=0.62pt] (\leftedge,-85)
            to[out=47,in=133] (\rightedge,-85);
    }
    \draw[AcadTeal, line width=0.7pt] (27,-101) -- (27,-104) -- (115,-104) -- (115,-101);
    \node[font=\sffamily\fontsize{7.5}{9}\selectfont, text=AcadSlate] at (71,-112) {DivPrune, VisionZip};
    \draw[LightRule, line width=0.55pt] (9,-120) -- (133,-120);
    \node[operator note] at (9,-126) {\textbf{Max--min coverage.} Keeps diverse patches across the scene.};
\end{scope}

\begin{scope}[xshift=308pt]
    \path[operator card] (0,-17) rectangle (142,-155);
    \node[operator title] at (9,-30) {Causal output fidelity};
    \node[operator formula] at (71,-49) {$s_i^{\mathrm{out}}=\KL(P\,\Vert\,P_{-i})$};
    \node[operator formula, font=\fontsize{7.8}{9}\selectfont] at (71,-66)
        {$P=p(y\mid\tilde O,q),\enspace P_{-i}=p(y\mid\tilde O_{\setminus i},q)$};

    \foreach \i/\shade in {0/AcadBlue!65,1/white,2/AcadTeal!70}{
        \path[operator token, fill=\shade, draw=AcadGray] ({9+12*\i},-85) rectangle ++(10,-12);
    }
    \node[operator chip, fill=AcadAmber!19, draw=AcadAmber!70, inner xsep=2pt, minimum height=12pt] (ocr) at (57,-91) {OCR};
    \node[operator chip, fill=AcadBlue!10, minimum width=33pt, minimum height=21pt] (vlm) at (96,-91) {Decoder};
    \node[font=\fontsize{8.6}{10}\selectfont] (distribution) at (129,-91) {$p(y)$};
    \draw[operator arrow] (ocr) -- (vlm);
    \draw[operator arrow] (vlm) -- (distribution);
    \node[font=\sffamily\fontsize{7.5}{9}\selectfont, text=AcadSlate] at (71,-110) {CAPruner, CAR};
    \draw[LightRule, line width=0.55pt] (9,-120) -- (133,-120);
    \node[operator note] at (9,-126) {\textbf{Output sensitivity.} Protects small text and chart cues when pruning.};
\end{scope}
\end{scope}
\end{tikzpicture}
\caption{The top panel compares outcome-only GRPO, counterfactual grounding, and token-level credit with process rewards. The bottom panel compares pruning by cross-attention, relevance and diversity, and changes in the output distribution.}
\label{fig:operators}
\end{figure}
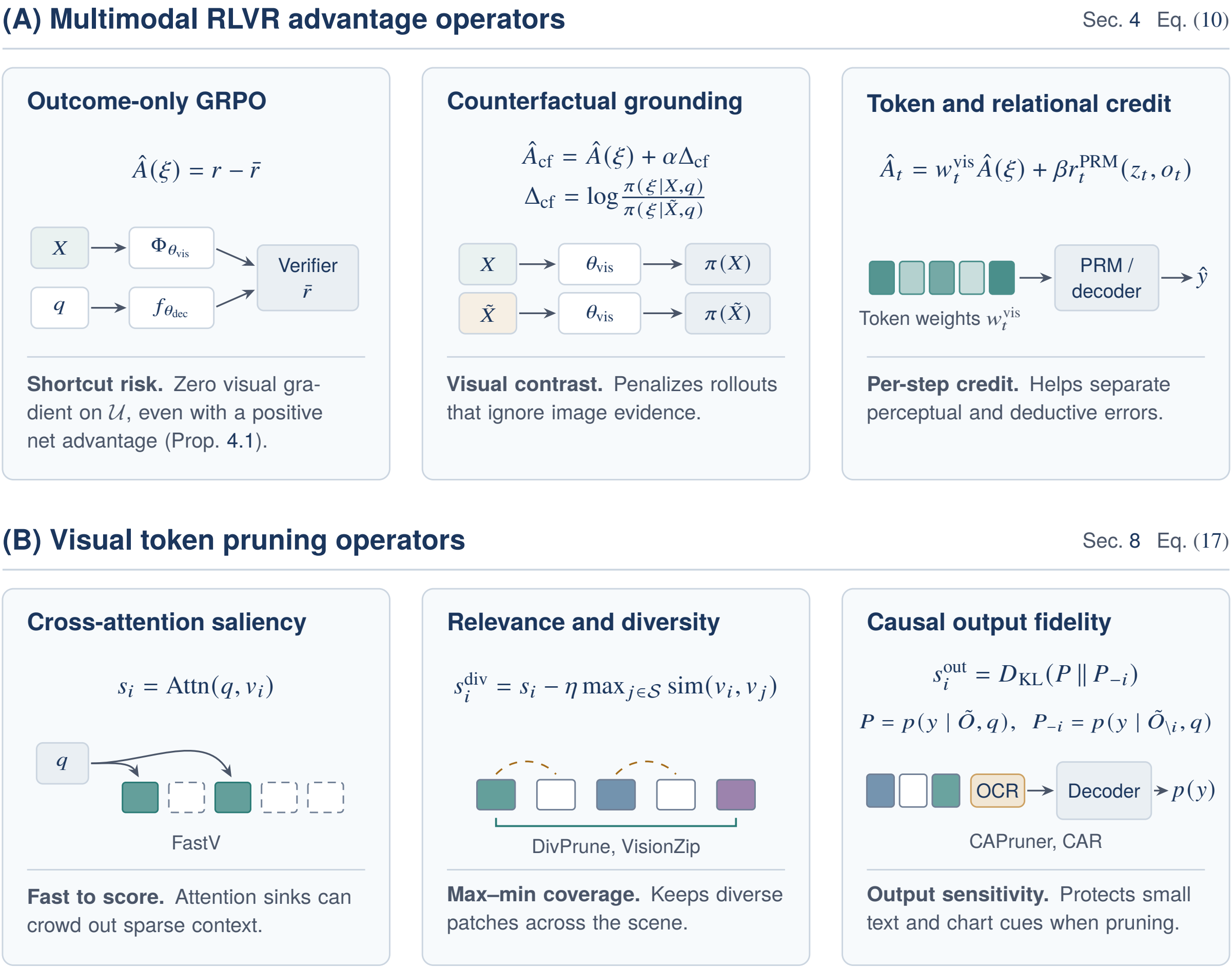

%% file: sections/09_benchmarks_evaluation.tex
\section[Benchmarks and Evaluation]{Benchmarks, Diagnostic Stress-Tests, and Evaluation Protocols}
\label{sec:benchmarks}

\begin{intuition}[Why High Leaderboard Scores Can Mislead]
In visual reasoning, high aggregate accuracy neither proves that a model relied on the image nor indicates whether it fits real latency budgets. Whenever evaluations omit image-ablated margins and compute ledgers, linguistic shortcuts and costly multi-turn searches can masquerade as visual understanding. This section audits 20 representative benchmarks, synthesizes officially reported reference baselines (2024--2025) across two paradigm-matched tables, and proposes a four-pillar evaluation protocol.
\end{intuition}

Scientific progress in visual reasoning depends on evaluation protocols that distinguish genuine visual inference from linguistic shortcutting, measure robustness under realistic degradation, and normalize accuracy by computational cost. Table~\ref{tab:benchmarks} audits 20 representative foundational and 2026 benchmarks across multimodal foundations, 3D spatial reasoning, agentic vision, and video reasoning (noting that dedicated standardized benchmarks for \emph{Latent Visual Reasoning} causal faithfulness and \emph{Efficient Visual Reasoning} fine-print OCR pruning cliffs remain open standardization gaps), checking whether benchmark construction actively controls text-only shortcuts (\textbf{Text Ctrl.}), how the benchmark tests dependence on visual input (\textbf{Visual test}), and whether compute/latency reporting is native (\textbf{Cost}).

\begin{table}[!htbp]
\centering
\caption{Comparative audit of 20 representative visual reasoning benchmarks (2023--2026). ``Text Ctrl.'' marks construction-time filtering of text-solvable items or vision-only embedding; ``Visual test'' records the type of diagnostic. \textbf{\color{AcadTeal}Design} denotes comparisons built into the benchmark or its proposed metrics (problem variants in MathVerse, modality ablations in MMStar, control pairs in HallusionBench). \textbf{\color{AcadAmber!90!black}Paper} denotes an ablation reported in the study. {\color{AcadGray}None} indicates that we identified neither. These categories do not imply that every leaderboard requires the diagnostic. The cost column indicates native token-budget or wall-clock latency reporting.}
\label{tab:benchmarks}
\footnotesize
\setlength{\tabcolsep}{3.5pt}
\renewcommand{\arraystretch}{1.10}
\begin{tabularx}{\textwidth}{L{2.80cm} L{1.35cm} L{1.65cm} c c c Y}
\toprule
\thdr{Benchmark} & \thdr{Track} & \thdr{Modality / Horizon} & \thdr{Text Ctrl.} & \thdr{Visual test} & \thdr{Cost} & \thdr{Primary Diagnostic Target} \\
\midrule
\textsc{MMMU}~\cite{yue2023mmmu} & Multimodal & Static image & \xmark & \textbf{\color{AcadAmber!90!black}Paper} & \xmark & College-level multi-discipline multimodal reasoning \\
\mbox{\textsc{MMMU-Pro}}~\cite{yue2025mmmupro} & Multimodal & Static image & \cmark & \textbf{\color{AcadAmber!90!black}Paper} & \xmark & Filtered text-solvable items + vision-only input format \\
\textsc{MathVista}~\cite{lu2023mathvista} & Multimodal & Static image & \xmark & \textbf{\color{AcadAmber!90!black}Paper} & \xmark & Visual mathematical reasoning across diagrams \& plots \\
\textsc{MathVerse}~\cite{zhang2024mathverse} & Multimodal & Static image & \cmark & \textbf{\color{AcadTeal}Design} & \xmark & Six-tier vision-only vs.\ text-redundant math diagnosis \\
\textsc{MMStar}~\cite{chen2024mmstar} & Multimodal & Static image & \cmark & \textbf{\color{AcadTeal}Design} & \xmark & Vision-indispensable samples + paired leakage metrics \\
\textsc{HallusionBench}~\cite{guan2024hallusionbench} & Multimodal & Paired images & \cmark & \textbf{\color{AcadTeal}Design} & \xmark & Counterfactual visual illusions \& language hallucination \\
\textsc{BLINK}~\cite{fu2024blink} & Multimodal & Multi-image & \xmark & \textbf{\color{AcadAmber!90!black}Paper} & \xmark & Low-level visual perception gaps vs.\ linguistic priors \\
\textsc{CharXiv}~\cite{wang2024charxiv} & Multimodal & Scientific chart & \xmark & \textbf{\color{AcadAmber!90!black}Paper} & \xmark & Realistic scientific plot descriptive vs.\ reasoning splits \\
\mbox{\textsc{VBVR-Pro}}~\cite{xu2026vbvrpro} & Multimodal & Static / native & \cmark & \textbf{\color{AcadAmber!90!black}Paper} & \xmark & Scalable, programmatically verifiable native visual reasoning \\
\addlinespace[2pt]\midrule\addlinespace[2pt]
\mbox{\textsc{VSI-Bench}}~\cite{yang2025vsibench} & 3D / Spatial & Indoor video & \xmark & {\color{AcadGray}None} & \xmark & 3D cognitive mapping, metric distance \& spatial recall \\
\addlinespace[2pt]\midrule\addlinespace[2pt]
\textsc{V$^*$Bench}~\cite{wu2024vstar} & Agentic & High-res image & \xmark & {\color{AcadGray}None} & \xmark & Visual search for small targets in crowded scenes \\
\textsc{OSWorld}~\cite{xie2024osworld} & Agentic & Live OS GUI & \xmark & {\color{AcadGray}None} & \xmark & Open-ended multi-step tasks in real desktop OS \\
\textsc{ScreenSpot-Pro}~\cite{li2025screenspotpro} & Agentic & High-res GUI & \xmark & {\color{AcadGray}None} & \xmark & Fine-grained GUI grounding in professional desktop apps \\
\textsc{AndroidWorld}~\cite{rawles2025androidworld} & Agentic & Live mobile OS & \xmark & {\color{AcadGray}None} & \xmark & Dynamic autonomous agent tasks across Android apps \\
\textsc{cua-speedrun}~\cite{aggarwal2026cuaspeedrun} & Agentic & Live desktop & \xmark & {\color{AcadGray}None} & \cmark & Standardized wall-clock execution speed of CUAs \\
\textsc{Paint What You See}~\cite{liu2026paintwhatyousee} & Agentic & Interactive canvas & \xmark & {\color{AcadGray}None} & \xmark & Dexterous external visual tool manipulation \\
\addlinespace[2pt]\midrule\addlinespace[2pt]
\textsc{MVBench}~\cite{li2023mvbench} & Video & Short video & \cmark & \textbf{\color{AcadAmber!90!black}Paper} & \xmark & Sensitivity to temporal order vs.\ single-frame shortcuts \\
\mbox{\textsc{Video-MME}}~\cite{fu2024videomme} & Video & Short--hour video & \xmark & {\color{AcadGray}None} & \xmark & Duration-stratified evaluation (short, medium, hour-long) \\
\textsc{LongVideoBench}~\cite{wu2024longvideobench} & Video & Long video & \xmark & {\color{AcadGray}None} & \xmark & Referring reasoning over long interleaved video--language \\
\textsc{GRAPE-Bench}~\cite{zhang2026grapebench} & Video & Degraded video & \xmark & \textbf{\color{AcadAmber!90!black}Paper} & \xmark & Persistence of video reasoning under visual degradation \\
\bottomrule
\end{tabularx}
\end{table}

\subsection[Two-Panel Reference Baseline Synthesis (2024--2025)]{Two-Panel Reference Baseline Synthesis Across Paradigms (2024--2025)}
To anchor Sections~\ref{sec:multimodal}--\ref{sec:efficient} without forcing incompatible paradigms into a single sparse matrix, Tables~\ref{tab:empirical_static} and~\ref{tab:empirical_dynamic} synthesize officially reported primary-source scores across established 2024--2025 reference baselines (rather than a live 2026 leaderboard across unstandardized harnesses). Table~\ref{tab:empirical_static} covers static multimodal backbones and deliberative RLVR reasoners; Table~\ref{tab:empirical_dynamic} covers latent visual reasoning, dynamic agentic GUI/pixel-search, long-video scaling, and visual token compression regimes with explicit step, frame, or compression budgets. All entries follow their respective original protocols without cross-paper interpolation.

\begin{table}[!htb]
\centering
\caption{Panel A: Officially reported reference baselines for static multimodal backbones and deliberative RLVR reasoners (2024--2025 primary-source official scores; ``---'' indicates not reported in the original paper). \textsc{MMMU} reports validation split; \textsc{MathVista} reports \texttt{test-mini}. Within the \textsc{Vision-R1} study~\cite{huang2025visionr1}, the base \textsc{Qwen2.5-VL-72B-Instruct} evaluates at $73.5$ on \textsc{MathVista} vs.\ $78.2$ for \textsc{Vision-R1-72B} ($+4.7$\,pp; \textsc{Vision-R1-7B} also reaches $73.5$, while \textsc{Vision-R1-72B} uses expanded multimodal math RL data).}
\label{tab:empirical_static}
\footnotesize
\setlength{\tabcolsep}{4pt}
\renewcommand{\arraystretch}{1.13}
\begin{tabularx}{\textwidth}{L{3.25cm} c c L{2.45cm} Y}
\toprule
\thdr{System (Paradigm)} & \thdr{MMMU} & \thdr{MathVista} & \thdr{Scale / Budget} & \thdr{Additional Official Metrics \& Regime} \\
\midrule
\mbox{\textsc{GPT-4o}} (Generalist API)~\cite{chen2024internvl25,fu2024blink,wang2024charxiv} & 69.1 & 63.8 & Proprietary, 1-pass & \textsc{BLINK} 60.0 (human 95.7); \mbox{\textsc{CharXiv-R}} 47.1 \\
\textsc{InternVL2.5-78B}~\cite{chen2024internvl25} & 70.1 & 72.3 & 78B, AnyRes + CoT & \textsc{MMMU} test 61.8; \textsc{MVBench} 76.4 \\
\textsc{Qwen2.5-VL-72B}~\cite{bai2025qwen25vl} & \textbf{70.2} & 74.8 & 72B, native ViT & \mbox{\textsc{MMMU-Pro}}~\cite{yue2025mmmupro} 51.1; \textsc{CharXiv} desc.\ 87.4\% / reas.\ 49.7\% \\
\addlinespace[2pt]\midrule\addlinespace[2pt]
\textsc{Vision-R1-7B / 72B} (RLVR)~\cite{huang2025visionr1} & --- & 73.5 / 78.2 & 7B / 72B, long CoT & Cold-start CoT + PTST RLVR (within-study 72B base: 73.5; 32B: 76.4; expanded 72B RL set) \\
\textsc{VL-Rethinker-72B} (RLVR)~\cite{wang2025vlrethinker} & --- & \textbf{80.4} & 72B, forced rethink & Selective Sample Replay + Forced Rethinking RL \\
\bottomrule
\end{tabularx}
\end{table}

\begin{table}[!htb]
\centering
\caption{Panel B: Officially reported reference baselines for latent visual reasoning, dynamic agentic GUI/pixel-search, long-video scaling, and visual token compression (2024--2025 primary-source official scores with explicit interface, step, frame, or compression budgets). \textsc{OSWorld} reports raw-screenshot success rates broken down by exact step budget; \textsc{Video-MME} reports \texttt{w/o / w/ subtitles}. Note that token-compression retention averages on general VQA can mask steeper degradation on dense OCR and scientific charts (Section~\ref{sec:efficient}).}
\label{tab:empirical_dynamic}
\footnotesize
\setlength{\tabcolsep}{4pt}
\renewcommand{\arraystretch}{1.13}
\begin{tabularx}{\textwidth}{L{3.25cm} L{2.25cm} L{2.65cm} Y}
\toprule
\thdr{System / Method} & \thdr{Primary Benchmark} & \thdr{Official Score} & \thdr{Interface, Compute Budget \& Regime} \\
\midrule
\multicolumn{4}{l}{\textbf{\scriptsize\color{AcadSlate}Latent Visual Reasoning}} \\
\textsc{LVR}~\cite{li2025latentvisual} & \textsc{MMVP} & 71.7\% & \textsc{Qwen2.5-VL} base, interleaved latent visual tokens (vs.\ 66.7\% base, 67.0\% \textsc{Pixel Reasoner}) \\
\addlinespace[2pt]\midrule\addlinespace[2pt]
\multicolumn{4}{l}{\textbf{\scriptsize\color{AcadSlate}Agentic GUI Automation \& Active Pixel-Space Search}} \\
\mbox{\textsc{GPT-4o}} (zero-shot GUI)~\cite{xie2024osworld} & \textsc{OSWorld} & 5.03\% (15 steps) & Raw screenshot only, zero-shot generalist prompt (\mbox{\textsc{GPT-4V}}: 5.26\%) \\
\textsc{UI-TARS-72B-DPO}~\cite{qin2025uitars} & \textsc{OSWorld} & 22.7\% / 24.6\% & Raw screenshot, end-to-end GUI policy (15 / 50 steps) \\
\textsc{Agent S2}~\cite{agashe2025agents2} & \textsc{OSWorld} & \textbf{27.0\% / 34.5\%} & Claude 3.7 Sonnet, screenshot input, hierarchical grounding (15 / 50 steps) \\
\textsc{Pixel Reasoner-7B}~\cite{su2025pixelreasoner} & \textsc{V$^*$Bench}~\cite{wu2024vstar} / \textsc{InfoVQA}~\cite{mathew2022infographicvqa} & 84.3 acc. / 84.0 ANLS & Two-stage SFT warm-start + curiosity RL; active zoom/frame actions \\
\addlinespace[2pt]\midrule\addlinespace[2pt]
\multicolumn{4}{l}{\textbf{\scriptsize\color{AcadSlate}Long-Video Scaling}} \\
\textsc{LongVILA-7B}~\cite{chen2024longvila} & \mbox{\textsc{Video-MME}} / \textsc{MVBench} & 60.1 / 65.1; 67.1 & ICLR 2025 v2 sequence-parallel long context; 256 frames \\
\textsc{Qwen2.5-VL-72B}~\cite{bai2025qwen25vl} & \mbox{\textsc{Video-MME}} & \textbf{73.3 / 79.1} & Native dynamic ViT + absolute-time video encoding \\
\addlinespace[2pt]\midrule\addlinespace[2pt]
\multicolumn{4}{l}{\textbf{\scriptsize\color{AcadSlate}Visual Token Compression Regimes}} \\
\textsc{FastV}~\cite{chen2024fastv} & VLM VQA suites & $\sim$45\% fewer FLOPs & LLaVA-1.5-13B, training-free pruning inside the language model \\
\textsc{VisionZip}~\cite{yang2024visionzip} & Image/Video VQA & $\sim$95\% retention & Encoder-side dominant token merging ($\sim$10\%--11\% retained tokens; up to $8\times$ prefill) \\
\textsc{DivPrune}~\cite{alvar2025divprune} & Image/Video VQA & Diversity criterion & Training-free Max--Min Diversity selection (10\%--25\% retained tokens; up to $\sim$90\% cut) \\
\bottomrule
\end{tabularx}
\end{table}

Tables~\ref{tab:empirical_static} and~\ref{tab:empirical_dynamic} illustrate why the comparison protocol matters. Within the \textsc{Vision-R1} study, the 72B model improves on its base by 4.7 percentage points on \textsc{MathVista}~\cite{huang2025visionr1}. The same base model scores 73.5 in that study and 74.8 in its technical report~\cite{bai2025qwen25vl}. Subtracting scores across papers can therefore change the estimated gain. With the same nominal 15-step limit on \textsc{OSWorld}, specialized GUI grounding and planning policies (\textsc{UI-TARS-72B-DPO}: $22.7\%$; \textsc{Agent S2}: $27.0\%$, reaching $34.5\%$ at 50 steps) substantially outperform zero-shot generalist \textsc{GPT-4o} prompting ($5.03\%$), while noting that isolating the causal value of external actions versus extended passive reasoning still requires paired same-backbone ablations under identical budgets. Across the two tables, RLVR, latent, agentic, video, and token-compression studies rarely report shared suites alongside standardized token counts, P95 latency, and peak VRAM.

\subsection{Four Systemic Evaluation Failure Modes}
Reviewing benchmark designs (Table~\ref{tab:benchmarks}) alongside empirical protocols across recent 2026 preprints highlights four recurrent methodological gaps (quantifying their exact corpus-wide prevalence via structured protocol coding remains an important empirical follow-up):
\begin{enumerate}[leftmargin=1.6em, itemsep=1pt, topsep=3pt]
    \item \textbf{Unmeasured Linguistic Leakage:} Many multimodal leaderboards still rank models solely by aggregate accuracy without mandatory text-only (image-ablated) margins. Without measuring the visual grounding margin $\Delta_{\mathrm{vis}} = \mathrm{Acc}(X, q) - \mathrm{Acc}(\tilde{X}, q)$ under counterfactual or shuffled images~\cite{fu2024blink,chen2024mmstar,zhang2024mathverse,liu2026ablatednegatives}, improvements in language-only CoT are easily misattributed to visual reasoning.
    \item \textbf{Pathway Unverifiability in Latent Models:} Latent visual reasoning papers frequently report end-task accuracy without causal pathway ablations (e.g., zeroing or permuting latent states at inference) or visual-evidence perturbation tests, leaving open whether continuous slots perform grounded visual computation or act as opaque extra layers~\cite{qiu2026latenttaxonomy,xiao2026rethinkinglatent}.
    \item \textbf{Cost-Blind Efficiency and Agentic Comparisons:} Comparing a single-pass VLM against a 15-turn visual search agent or a 4,000-token RLVR trace using accuracy alone ignores $10\times$--$50\times$ differences in wall-clock latency and GPU memory. Similarly, reporting token pruning accuracy only on low-resolution VQA hides severe failures on fine-print OCR and dense scientific charts~\cite{wang2024charxiv,huang2026fineprint}.
    \item \textbf{Asynchronous Non-Determinism in GUI Suites:} Live desktop and web environments exhibit variable page-load latencies and dynamic DOM mutations~\cite{srinivasan2026stalescreen}; evaluations that omit retry bounds, stale-screenshot diagnostics, and adversarial visual prompt-injection checks~\cite{zhang2026promptinj} overstate real-world reliability.
\end{enumerate}

\subsection{Recommended Multi-Axis Evaluation Standard}
To resolve these flaws and align empirical reporting with Equation~\eqref{eq:unified_obj}, we advocate a four-pillar evaluation protocol for future visual reasoning papers:
\begin{itemize}[leftmargin=1.5em, itemsep=1pt, topsep=3pt]
    \item \textbf{Pillar 1 --- Visual dependence and paired correctness.} Report the accuracy gap $\Delta_{\mathrm{vis}}$ for a specified ablation, such as withholding the image. For valid edited images, score each answer against its own reference. Report the fraction of pairs for which both answers are correct, separately for answer-changing and answer-preserving edits. A model that answers both versions correctly can have identical aggregate accuracy on the two sets even when every correct answer changes.
    \item \textbf{Pillar 2 --- Causal Mechanism Ablation:} For latent or tool-augmented methods, report performance under latent-state perturbation or tool-budget caps to certify causal reliance on the proposed mechanism.
    \item \textbf{Pillar 3 --- Complete Accuracy--Cost Pareto Curves:} Report accuracy against \emph{total} effective tokens (visual input + thinking output), median and P95 wall-clock latency, and peak VRAM (including KV cache) in both batch-1 interactive and batched serving regimes.
    \item \textbf{Pillar 4 --- Stress-Test Degradation Deltas \& Out-of-Domain Retention:} Explicitly measure worst-case degradation on high-density OCR/charts (\textsc{CharXiv}), hour-long/degraded video (\textsc{Video-MME}, \textsc{GRAPE-Bench}), and adversarial visual perturbations, alongside general-VQA perceptual retention to audit the multimodal reasoning alignment tax (Remark~\ref{rem:alignment_tax}).
\end{itemize}

\paragraph{A proposed matched-budget test for the two running cases.}
For each question, start from the same encoded input and compare three policies under a common latency cap. The first spends the remaining time decoding, the second requests a predefined additional view, and the third decides whether to request that view. Tune the fixed policies on a validation split and charge the adaptive policy for its decision time. Count timeouts as failures and report their frequency separately.

For charts, use a high-resolution legend crop and score paired correctness under label swaps and layout changes. For video, retrieve a short interval around a candidate event and score event localization and temporal order separately. Establishing that a fault occurred first does not establish that it caused the temperature spike. In both tasks, include an additional diagnostic run with human-selected evidence to estimate how much better selection might help. Keep this run outside the deployable policy comparison. Report paired accuracy differences with confidence intervals clustered by source chart or video.

\paragraph{Estimating the gain from routing.}
For each latency cap, choose the stronger fixed policy on validation data and freeze the router before testing. On each held-out source, run both fixed policies and the deployed router with the same initial view. Record the router's choice before revealing either branch's score. Report paired differences against both fixed policies and identify the validation-selected comparison in advance. Equation~\eqref{eq:routing_gain} describes a population comparison. Selecting whichever policy scores higher on each test item would give the selector access to the answer. When the router uses part of a hard latency budget, include this time in the measured run and avoid charging it again as an accuracy penalty.

\subsection{A controlled chart experiment at matched transformer depth}
\label{sec:controlled}
We tested the two continuations in Equation~\eqref{eq:routing_gain} on a task that separates reading a key from comparing heights. Each synthetic chart contains a blue and an orange bar. The question is whether the bar whose color matches the triangle in the key is taller. Its paired version swaps the triangle and square while preserving colors and heights, reversing the correct answer. We generated 600 training, 200 validation, and 400 test charts, each with both versions. Half of each split combines a small key with a large height difference. The other half combines a larger key with a smaller difference. The two factors therefore cannot be interpreted independently.

\paragraph{Policies and cost accounting.}
A frozen DINOv2-Small encoder~\cite{oquab2024dinov2} first processes a $112\times112$ view of the $448\times448$ chart through six transformer blocks. Linear probes on left--right differences of pooled patch features predict triangle side and taller-bar side. The answer is positive if the sides match. The early exit stops here. The depth policy runs blocks 7--12 on the same tokens. The crop policy runs blocks 1--6 on a $164\times164$ source crop of the known key region resized to $112\times112$, retaining the original height prediction. The router selects the crop when the absolute key logit minus the absolute height logit falls below a validation-selected threshold. All continuing policies use twelve block evaluations on 65 tokens each. A crop adds a patch embedding and resampling. We match transformer work and measure these additional costs separately through end-to-end timing.

We fitted logistic probes on training data and selected the depth policy's mixing weights for block-6 and block-12 logits on validation data. The selected weights on block 12 were zero for the key and 0.25 for height. We selected the routing threshold from validation quantiles and the two constant policies. Depth was the stronger fixed continuation on validation (95.75\% versus 95.50\%). We timed each policy on each test image in randomized order on an Apple silicon CPU with four PyTorch threads, batch size one, from the in-memory chart through prediction. Chart generation and model loading were excluded.

\begin{table}[!htbp]
\centering
\caption{Held-out results on 400 chart pairs. Accuracy columns are percentages. Pair requires both versions to be correct. Latencies include routing and preprocessing.}
\label{tab:controlled}
\footnotesize
\begin{tabular}{lrrrrrrr}
\toprule
Policy & Blocks & Small key & Close heights & Overall & Pair & P50 (ms) & P95 (ms)\\
\midrule
Early exit & 6 & 100 & 97.50 & 98.75 & 98.75 & 36.2 & 168.7\\
Depth & 12 & 100 & 96.50 & 98.25 & 97.75 & 74.5 & 282.4\\
Crop & 12 & 100 & 97.50 & 98.75 & 98.75 & 83.1 & 309.7\\
Adaptive & 12 & 100 & 96.75 & 98.38 & 98.00 & 80.0 & 317.6\\
\bottomrule
\end{tabular}
\end{table}

\paragraph{What did the additional computation buy?}
The router requested a crop on 539 of 800 inputs. It answered 787 correctly, one more than depth and three fewer than the early exit. The gain over the validation-selected fixed policy was 0.125 percentage points (95\% percentile interval $[0,0.375]$, 10,000 paired bootstrap draws resampling source charts). All policies solved every small-key example. This ceiling leaves little opportunity for a second look. Cropping never changed an early-exit prediction. Routing changed just one depth prediction. The early exit achieved the highest accuracy jointly with cropping at the lowest median latency. The interval describes test-chart sampling for this fitted system. It excludes training variability. This controlled test uses fixed layouts and a known crop location, and additional encoder depth does not simulate language-model deliberation. Generalization to natural charts and equal wall-clock deadlines remains open.

%% file: sections/10_roadmap_conclusion.tex
\section[Roadmap and Conclusion]{Cross-Paradigm Convergence, Research Roadmap, and Conclusion}
\label{sec:roadmap}

Synthesizing all five stages, Propositions~\ref{prop:rlvr}, \ref{prop:latent_dilemma}, and~\ref{prop:video_dpi} together with Lemma~\ref{lem:overthinking} demonstrate that isolated single-axis optimization routinely induces cross-axis side effects (Table~\ref{tab:operationalization}), motivating coupled cross-paradigm co-design research---\textbf{without implying that every task requires integrating all five dimensions simultaneously}. Instead, the central open design question is empirical: \emph{under which task, access, and budget regimes does coupled co-design outperform specialized modular stacks?}

\subsection{Empirical Evidence and Four Cross-Paradigm Convergence Axes}
To inspect lexical cross-track overlap in the frozen corpus snapshot (\texttt{6f16e81}), we score secondary-track relevance $S(p, c_{(2)})$ across all 991 indexed 2026 preprints using paper titles plus the truncated abstract snippets archived in the repository's 801-row display tables (50--98 characters, median 96 characters; a conservative lower bound relative to full-abstract ingestion in Appendix~\ref{app:methodology}, since full abstracts are not retained in \texttt{data/papers.json}). Two coverage and rule sensitivities must be noted explicitly: (i) \textbf{190 / 991 preprints} fall outside the 200-row display cap and therefore lack archived abstract snippets (scored on titles alone---including \textbf{92 / 119 in June}, 48/85 in July, 41/141 in August, and 9/13 in May, versus 0 in September--November), so higher late-window overlap partly reflects fuller text availability; and (ii) requiring at least one secondary-track \texttt{strong} keyword (mirroring the primary-track gate in Appendix~\ref{app:methodology}) narrows secondary overlap from \textbf{95 / 991 unique papers (9.6\%, 98 paper--track pairs; 3 papers matching two secondary tracks)} under the $\ge 3.0$ score rule to \textbf{32 / 991 unique papers (3.2\%, 32 pairs)}. Under the $\ge 3.0$ rule (peaking at 30/242 = 12.4\% in October where snippet coverage is 100\%), 86 of the 98 pairs connect Multimodal Foundations with Video (29), Agentic (25), Latent (16), and Efficient (16), whereas only 12 pairs directly link two specialized non-foundational tracks (Agentic--Video: 4, Latent--Video: 3, Latent--Agentic: 2, Efficient--Video: 2, Agentic--Efficient: 1). Importantly, this Multimodal hub pattern partly reflects the broad foundational keywords (\texttt{visual reasoning}, \texttt{multimodal reasoning}) in Appendix Table~\ref{tab:keywords} rather than purely architectural synthesis; distinguishing genuine methodological composition from lexical co-mention remains a task for manual coding. Qualitatively, four structural convergence axes crystallize emerging cross-paradigm systems:
\begin{enumerate}[leftmargin=1.6em, itemsep=2pt]
    \item \textbf{Latent--Agentic Coupling (Implicit Search and Tool Internalization):} Rather than treating continuous latent thought and external visual tools as mutually exclusive, systems such as \textsc{RISE}~\cite{liu2026rise} and \citet{wu2026recurrentsearch} inject implicit latent state embeddings into GUI search, while \textsc{Tool-to-Self}~\cite{cui2026tooltoself} distills scaffolded external tool trajectories back into native model weights.
    \item \textbf{Agentic--Video Coupling (Dual-System Active Temporal Reasoning):} Navigating Proposition~\ref{prop:video_dpi} and Remark~\ref{rem:video_bypass}, long-video architectures increasingly adopt active perception loops---combining System-1 event indexing over archived streams with System-2 reflective retrieval and RL environments (\textsc{LoopSeek}~\cite{wang2026loopseek}, \textsc{CueKFS}~\cite{kang2026cuekfs}, \textsc{RACER}~\cite{huang2026racer}, \textsc{VMSA}~\cite{choi2026vmsa}, \textsc{VideoGym}~\cite{wang2026videogym}).
    \item \textbf{Latent \& Efficient Co-Design for Embodied Robotics (Real-Time VLA Control):} Consistent with elevated \texttt{cs.RO} shares in Latent (14.1\%) and Efficient (8.5\%) tracks, robotic manipulation motivates tight co-design between continuous latent world-action models (\textsc{LaST0.5}~\cite{zhang2026last05}, \textsc{Physical Words}~\cite{liu2026physicalwords}, \citet{zhang2026motionlatent}) and action-guided token pruning (\textsc{APS-VLA}~\cite{xing2026apsvla}, \textsc{ActPrune}~\cite{moon2026actprune}, \textsc{FastVLA}~\cite{xu2026fastvla}).
    \item \textbf{Full-Stack Efficiency (Joint Token--Depth Co-Optimization):} Emerging methods unify visual input compression, KV-cache management, and adaptive reasoning depth into a single compute stack (Equation~\eqref{eq:3d_scaling}), spanning looped-VLM token compression (\textsc{LoopZip}~\cite{huang2026loopzip}), output-aware KV bases (\textsc{OVAL}~\cite{shahbazi2026oval}), explicit--latent switching~\cite{kang2026switchlatent,zhou2026thinkaloud}, and difficulty-aware budgets (\textsc{ThinkWise}~\cite{zhou2026thinkwise}).
\end{enumerate}

\input{figures/fig_roadmap}

\subsection[Condition-Gated Research Roadmap (2026--2028+)]{Condition-Gated Research Roadmap (Indicative Windows: 2026--2028+)}
Figure~\ref{fig:roadmap} organizes the visual reasoning research agenda into three \emph{condition-gated} stages paired with indicative research windows (2026--2027, 2027--2028, and 2028+). Progression across stages is governed by empirical evidence rather than calendar inevitability: \emph{first establish reliable measurement; then test whether cross-paradigm unification outperforms specialized modules; and pursue unified controllers only where measured unification gains exceed coordination overhead}.

\paragraph{Horizon I (Indicative Window: 2026--2027): Epistemic Grounding and Measurement Rigor (Prerequisite Gate).}
Immediate community effort must establish valid measurement before comparing architectures: (i) replacing outcome-only RLVR with module-specific credit assignment~\cite{cho2026wrongmodule}, counterfactual visual negatives~\cite{liu2026ablatednegatives,feng2026vcopd}, and relational/calibrated PRMs~\cite{zhang2026relprm,reddy2026humbleprm}; (ii) mandating causal pathway-ablation benchmarks for latent visual reasoning~\cite{qiu2026latenttaxonomy,xiao2026rethinkinglatent}; (iii) hardening computer-use agents against asynchronous UI drift~\cite{srinivasan2026stalescreen}, false reward verification~\cite{wang2026vericua}, and visual prompt injection~\cite{zhang2026promptinj}; and (iv) adopting paired counterfactual suites, standardized video-access settings, and the four-pillar compute ledger (Section~\ref{sec:benchmarks}). \emph{Phase-transition gate:} Only once paired $\Delta_{\mathrm{vis}}$ and compute ledgers are standardized can Horizon~II fairly compare looking closer, thinking deeper, and thinking latently under matched budgets.

\paragraph{Horizon II (Indicative Window: 2027--2028): Cross-Paradigm Unification vs.\ Modularity and Open Infrastructure.}
Building on Horizon~I protocols, mid-term progress tests where paradigm unification outperforms specialization: (i) \textbf{bimodal metacognitive controllers} routing dynamically between fast continuous latent computation and auditable natural-language chains~\cite{kang2026switchlatent,zhao2026selfexplainlatent}; (ii) \textbf{progressive tool-to-latent internalization} converting high-frequency zoom, crop, and measurement routines into single-pass native capabilities~\cite{cui2026tooltoself}; (iii) \textbf{dual-system video agents} comparing strictly bounded irreversible memory against indexed archive recall (\textsc{VideoJSON}~\cite{guo2026videojson}, \textsc{LoopSeek}~\cite{wang2026loopseek}); and (iv) \textbf{auditing and strengthening open-source infrastructure} beyond star counts through serving-engine-native token pruning plugins and standardized latent-CoT training libraries. \emph{Pivot condition:} If routing overhead causes static policies to dominate adaptive controllers in low-latency regimes, or if internalized tools lose out-of-distribution generalization, Horizon~III should retain modular separation rather than end-to-end monolithic controllers.

\paragraph{Horizon III (Indicative Window: 2028+): Conditional Compute-Optimal Autonomy.}
Subject to Horizon~I--II validation (proceeding to monolithic unification only where gains outweigh coordination cost), long-term systems approximate Equation~\eqref{eq:unified_obj} across digital and physical environments: (i) \textbf{unified world--action foundation models} executing real-time continuous visual reasoning inside closed-loop robotic policies; (ii) \textbf{lifelong streaming episodic memory} sustaining multi-evidence causal recall over multi-day video streams via bounded active working memory paired with an externally stored indexed archive (consistent with Proposition~\ref{prop:video_dpi} and Remark~\ref{rem:video_bypass}); (iii) \textbf{joint 3D+N compute allocation} dynamically trading off perceptual input budget $B_{\mathrm{vis}}^{(k)}$, internal depth $T_k$, external actions $K$, and parallel rollouts $N$ per query; and (iv) \textbf{self-verifying autonomy} equipped with provenance certification and calibrated abstention under open-world uncertainty.

\subsection{Six Evidence-Driven Open Research Problems}
Because \emph{measurable engineering targets are not synonymous with falsifiable scientific hypotheses}---missing a numeric target need not refute a mechanism, nor does reaching it establish causality without controlled baselines---Table~\ref{tab:open_problems} structures six open research problems around: (i)~existing evidence and the remaining knowledge gap, (ii)~the core testable question and controlled comparison conditions (backbone, data, budget, and access regime), and (iii)~confirming versus refuting/pivot evidence alongside explicitly labeled \emph{illustrative engineering or application targets}. To anchor these targets against current reference baselines (Tables~\ref{tab:empirical_static}--\ref{tab:empirical_dynamic}), frontier single-pass MLLMs still sit far below human reliability on fine-grained perception (\textsc{BLINK} 60.0\% vs.\ 95.7\% human) and dense chart reasoning (\textsc{CharXiv-R} 47.1\%), live GUI agents remain at 27.0\%--34.5\% on \textsc{OSWorld}, while vulnerable to adaptive visual prompt injection~\cite{zhang2026promptinj} and cross-magnification misalignment~\cite{wang2026trustzoom}, long-video evaluations focus primarily on short-to-hour clips (\textsc{Video-MME} 73.3\%--79.1\% for 72B backbones) rather than 24-hour multi-evidence causality, and both latent causal faithfulness and serving-engine-native pruning remain largely unstandardized across open VLM stacks.

\begin{table}[!htbp]
\centering
\caption{Six evidence-driven open research problems in Visual Reasoning (2026--2028+), explicitly separating controlled scientific hypotheses and confirming/refuting criteria from illustrative engineering or application targets.}
\label{tab:open_problems}
\footnotesize
\setlength{\tabcolsep}{4pt}
\renewcommand{\arraystretch}{1.13}
\begin{tabularx}{\textwidth}{L{2.95cm} L{4.60cm} Y}
\toprule
\thdr{Open Problem \& Gap} & \thdr{Testable Question \& Controlled Comparison} & \thdr{Confirming / Pivot Evidence \& Target Nature} \\
\midrule
\textbf{\color{AcadNavy}OP1:} Grounded Visual Credit Assignment\newline {\scriptsize\color{AcadSlate}Evidence: Prop.~\ref{prop:rlvr}~\cite{cho2026wrongmodule,bi2026persistence}. Gap: unseen-edit generalization vs.\ alignment tax.} & Holding backbone and RL budget fixed, does visual credit ($R_{\mathrm{vis}}$) reduce shortcuts on \emph{held-out edit types} without degrading general VQA compared to outcome-only RLVR? & \textbf{Confirm/Pivot:} Outperforms outcome-only RLVR on unseen edits at $\le$ baseline alignment tax; if gains vanish on unseen edits, test for overfitting to edit artifacts.\newline \emph{Illustrative target:} $<2\%$ drop on answer-preserving edits; $>90\%$ flip on answer-altering edits; PRM $>95\%$ recall at $<5\%$ FPR. \\
\addlinespace[2pt]
\textbf{\color{AcadNavy}OP2:} Causal Latent Faithfulness\newline {\scriptsize\color{AcadSlate}Evidence: Prop.~\ref{prop:latent_dilemma}~\cite{qiu2026latenttaxonomy,xiao2026rethinkinglatent}. Gap: visual content vs.\ general compute capacity.} & On identical backbones and compute budgets, do latent states encode causal visual content beyond extra compute layers when tested via \emph{random-state replacement, cross-image swaps, and task-relevant vs.\ irrelevant visual edits}? & \textbf{Confirm/Pivot:} Cross-image swaps and relevant edits alter predictions far more than matched random/irrelevant perturbations (note: redundant encodings need not show strict monotonic masking drop); otherwise the test cannot establish visual specificity.\newline \emph{Illustrative target:} $>85\%$ counterfactual simulatability on image swaps. \\
\addlinespace[2pt]
\textbf{\color{AcadNavy}OP3:} Bounded Streaming Causality\newline {\scriptsize\color{AcadSlate}Evidence: Prop.~\ref{prop:video_dpi}, Rem.~\ref{rem:video_bypass}~\cite{guo2026videojson}. Gap: entangled memory, retrieval, reasoning \& system limits.} & Decompose long-video evaluation under matched backbones into four separable tests: (1)~\emph{Memory} (irreversible capacity vs.\ retention), (2)~\emph{Retrieval} (archive index recall), (3)~\emph{Reasoning} (causal judgment given oracle/retrieved evidence), and (4)~\emph{Systems} (storage, indexing cost, P95 latency). & \textbf{Confirm/Pivot:} Isolates whether failures arise from memory eviction, indexing misses, or causal reasoning; validates when archive-backed dual-system agents beat long-context neural memory.\newline \emph{Illustrative app.\ target:} 24h video, $>80\%$ multi-evidence causal recall (localization + ordering + causality), sub-second P95 latency. \\
\addlinespace[2pt]
\textbf{\color{AcadNavy}OP4:} Joint \mbox{$(B_{\mathrm{vis}}, T, K)$} Scaling\newline {\scriptsize\color{AcadSlate}Evidence: Lem.~\ref{lem:overthinking}, Eq.~\eqref{eq:3d_scaling}. Gap: dynamic vs.\ fixed advantage envelope.} & Accounting for router latency inside $B_{\mathrm{total}}$, compare dynamic vs.\ tuned fixed policies stratified across \emph{missing-detail, reasoning-hard, and low-difficulty} queries on matched hardware/batch regimes. & \textbf{Confirm/Pivot:} Report mean gain, per-stratum gain, and worst-case degradation to map where dynamic routing beats fixed policies (pivot to fixed policies where overhead dominates).\newline \emph{Illustrative target:} Positive lower 95\% confidence bound for the paired gain in Eq.~\eqref{eq:routing_gain} across $B_{\mathrm{total}}\in\{0.2, 1, 5\}\text{ s}$. \\
\addlinespace[2pt]
\textbf{\color{AcadNavy}OP5:} Epistemic \& Adversarial Safety\newline {\scriptsize\color{AcadSlate}Evidence: \cite{zhang2026promptinj,wang2026trustzoom,srinivasan2026stalescreen}. Gap: adaptive white/gray-box defenses on live OS.} & Under matched live-OS suites and adaptive visual prompt-injection budgets, do provenance verification and calibrated abstention reduce hijack rates without crippling benign utility? & \textbf{Confirm/Pivot:} Strictly improves the security--utility Pareto frontier over unverified agents under adaptive attacks; if benign loss is prohibitive, constrain agent permissions.\newline \emph{Illustrative app.\ target:} $<1\%$ hijack rate at $<3\%$ benign task loss. \\
\addlinespace[2pt]
\textbf{\color{AcadNavy}OP6:} Open-Source Infrastructure Parity\newline {\scriptsize\color{AcadSlate}Attention proxy: Fig.~\ref{fig:ecosystem_metrics}. Gap: direct functional reusability audit.} & Beyond GitHub stars and code links (which track attention rather than reusability), conduct a \emph{functional audit} of training APIs, model-family coverage, serving-engine compatibility, reproducibility, and maintenance across tracks. & \textbf{Confirm/Pivot:} Confirms where reusable tooling genuinely lags attention and verifies engine-level portability across $\ge 3$ VLM families.\newline \emph{Illustrative eng.\ target:} $\ge 2\times$ end-to-end throughput at $<1\%$ \textsc{CharXiv}/OCR drop (reporting GPU, batch size, input length \& metric unit). \\
\bottomrule
\end{tabularx}
\end{table}

\subsection{Actionable Takeaways for Researchers and System Builders}
\label{sec:takeaways}
The following checks translate the six open problems into decisions about system design.
\begin{enumerate}[leftmargin=1.6em, itemsep=2.5pt]
    \item \textbf{Test grounding in pairs.} Measure whether the model answers both versions correctly when a relevant edit changes the answer. Use answer-preserving edits to check robustness (OP1).
    \item \textbf{Test what latent states contribute.} Compare cross-image swaps with matched random replacements and irrelevant edits. A loss under every perturbation could reflect generic sensitivity to disruption (OP2).
    \item \textbf{Localize video failures.} Supply the relevant clips directly, then compare performance with retrieval from an archive and with streaming memory alone. Report the storage and retrieval costs of the archive (OP3).
    \item \textbf{Compare another look with another reasoning step.} At the same latency budget, compare a targeted crop with longer decoding. A crop pays off when the expected improvement exceeds its incremental cost (Corollary~\ref{cor:active_break}).
    \item \textbf{Include routing overhead.} Compare adaptive routing with a tuned fixed policy on the same hardware. Report gains by task difficulty and measure benign task completion alongside failures under adversarial inputs (OP4--OP5).
    \item \textbf{Test whether others can reuse the system.} Record which model families and serving engines reproduce the reported speedup at comparable accuracy. Repository stars measure attention and leave this question open (OP6).
\end{enumerate}

\subsection{Conclusion}
\label{sec:conclusion}
A wrong answer rarely tells us where a visual reasoning system failed. For the chart in our opening example, supplying a legible legend tests whether access to detail limits performance. Swapping its labels tests whether the model uses that detail. Giving the model the correct series values isolates the remaining comparison. For the industrial video, supplying the two relevant clips similarly helps separate retrieval from temporal reasoning.

These interventions suggest a common priority for the five research areas surveyed here. Establish which evidence the system needs, test whether it uses that evidence, and measure the cost of obtaining it. The central question for adaptive systems is then empirical. Across which tasks and budgets does a model that chooses when to look again, reason further, or stop outperform a well-tuned fixed policy?

%% file: figures/fig_roadmap.tex
\begin{figure}[!htb]
\centering
\begin{tikzpicture}[
    x=1pt, y=1pt,
    every node/.style={font=\sffamily, inner sep=0pt, outer sep=0pt},
    horizon card/.style={rounded corners=4pt, draw=#1!36, fill=white, line width=0.65pt},
    horizon date/.style={font=\sffamily\bfseries\fontsize{9.5pt}{11pt}\selectfont, text=#1},
    horizon title/.style={font=\sffamily\bfseries\fontsize{10pt}{11.6pt}\selectfont,
        align=center, text=AcadNavy},
    roadmap item/.style={anchor=north west, font=\sffamily\bfseries\fontsize{8pt}{9.6pt}\selectfont,
        text=AcadNavy},
    roadmap detail/.style={anchor=north west, text width=123pt, align=flush left,
        font=\sffamily\fontsize{7.65pt}{9.25pt}\selectfont, text=AcadSlate},
    timeline arrow/.style={-{Stealth[length=3.6pt,width=3.4pt]}, draw=AcadSlate, line width=0.65pt},
    problem code/.style={anchor=west, font=\sffamily\bfseries\fontsize{8.3pt}{10pt}\selectfont, text=AcadNavy},
    problem topic/.style={anchor=west, font=\sffamily\fontsize{8.3pt}{10pt}\selectfont, text=AcadSlate},
]

\newcommand{\RoadmapHorizon}[3]{%
    \path[horizon card=#1] (0,0) rectangle (142,-229);
    \begin{scope}
        \clip[rounded corners=4pt] (0,0) rectangle (142,-229);
        \fill[#1!8] (0,0) rectangle (142,-54);
        \fill[#1] (0,0) rectangle (142,-2.5);
    \end{scope}
    \draw[#1!36, line width=0.55pt] (0,-54) -- (142,-54);
    \node[horizon date=#1] at (71,-16) {#2};
    \node[horizon title] at (71,-37) {#3};
}
\newcommand{\RoadmapEntry}[3]{%
    \node[roadmap item] at (9.5,#1) {#2};
    \node[roadmap detail] at (9.5,{#1-11}) {#3};
}
\newcommand{\RoadmapAnchor}[4]{%
    \node[problem code] at (#1,#2) {#3};
    \node[problem topic] at ({#1+22},#2) {#4};
}

\begin{scope}
    \RoadmapHorizon{AcadNavy}{HORIZON I \enspace\textperiodcentered\enspace 2026--2027}
        {Grounding \&\\Measurement Rigor}
    \RoadmapEntry{-64}{1.\ Grounded Credit Assignment}
        {Module-aware RLVR, counterfactual visual negatives \& relational PRMs.}
    \RoadmapEntry{-104}{2.\ Latent Causal Auditing}
        {Mandatory latent-pathway ablation and visual-evidence reconstruction suites.}
    \RoadmapEntry{-144}{3.\ Agentic Safety \& Sync}
        {Stale-UI checks, proactive reward verifiers, and defenses against visual prompt injection.}
    \RoadmapEntry{-184}{4.\ Multi-Axis Pareto Reporting}
        {Accuracy, tokens, P95 latency, and VRAM across benchmarks.}
\end{scope}

\begin{scope}[xshift=154pt]
    \RoadmapHorizon{AcadBlue}{HORIZON II \enspace\textperiodcentered\enspace 2027--2028}
        {Architectural \&\\Ecosystem Unification}
    \RoadmapEntry{-64}{1.\ Bimodal Metacognitive Routing}
        {Uncertainty-gated switching between latent trajectories and explicit CoT.}
    \RoadmapEntry{-104}{2.\ Tool-to-Latent Internalization}
        {Distilling validated crop/zoom/search skills into native forward passes.}
    \RoadmapEntry{-144}{3.\ Dual-System Video Agents}
        {Decoupling structured System-1 event indexes from System-2 recall.}
    \RoadmapEntry{-184}{4.\ Open Infrastructure Parity}
        {Serving-engine-native pruning plugins \& reusable latent-CoT training suites.}
\end{scope}

\begin{scope}[xshift=308pt]
    \RoadmapHorizon{AcadTeal}{HORIZON III \enspace\textperiodcentered\enspace 2028+}
        {Compute-Optimal\\Autonomy}
    \RoadmapEntry{-64}{1.\ Embodied World--Action Models}
        {Real-time continuous visual reasoning inside closed-loop VLA policies.}
    \RoadmapEntry{-104}{2.\ Lifelong Streaming Memory}
        {Bounded active memory + indexed archive over multi-day streams.}
    \RoadmapEntry{-144}{3.\ Joint $(B_{\mathrm{vis}}, T, K)$ Scaling}
        {Unified query-adaptive allocation across resolution, depth \& actions.}
    \RoadmapEntry{-184}{4.\ Certified Self-Verification}
        {Calibrated abstention \& counterfactual self-correction in open worlds.}
\end{scope}
\draw[timeline arrow] (143.5,-16) -- (152.5,-16);
\draw[timeline arrow] (297.5,-16) -- (306.5,-16);

\path[rounded corners=4pt, draw=LightRule, fill=SubtleBg, line width=0.65pt]
    (0,-240) rectangle (450,-293);
\node[anchor=west, font=\sffamily\bfseries\fontsize{9.2pt}{11pt}\selectfont, text=AcadNavy]
    at (10,-251) {Falsifiable Open-Problem Anchors};
\node[anchor=east, font=\sffamily\fontsize{8.3pt}{10pt}\selectfont, text=AcadSlate]
    at (440,-251) {Table~\ref{tab:open_problems}};
\draw[LightRule, line width=0.55pt] (10,-260) -- (440,-260);
\draw[LightRule, line width=0.55pt] (147.5,-265) -- (147.5,-286);
\draw[LightRule, line width=0.55pt] (301.5,-265) -- (301.5,-286);
\RoadmapAnchor{10}{-269}{OP1}{Grounded Credit}
\RoadmapAnchor{164}{-269}{OP2}{Latent Faithfulness}
\RoadmapAnchor{318}{-269}{OP3}{Streaming Causality}
\RoadmapAnchor{10}{-283}{OP4}{Joint $(B_{\mathrm{vis}}, T, K)$}
\RoadmapAnchor{164}{-283}{OP5}{Adversarial Safety}
\RoadmapAnchor{318}{-283}{OP6}{Open Tooling}

\end{tikzpicture}
\caption{The roadmap progresses from grounding and measurement through architectural integration to compute-optimal autonomy. Six falsifiable open problems guide the transition between stages.}
\label{fig:roadmap}
\end{figure}
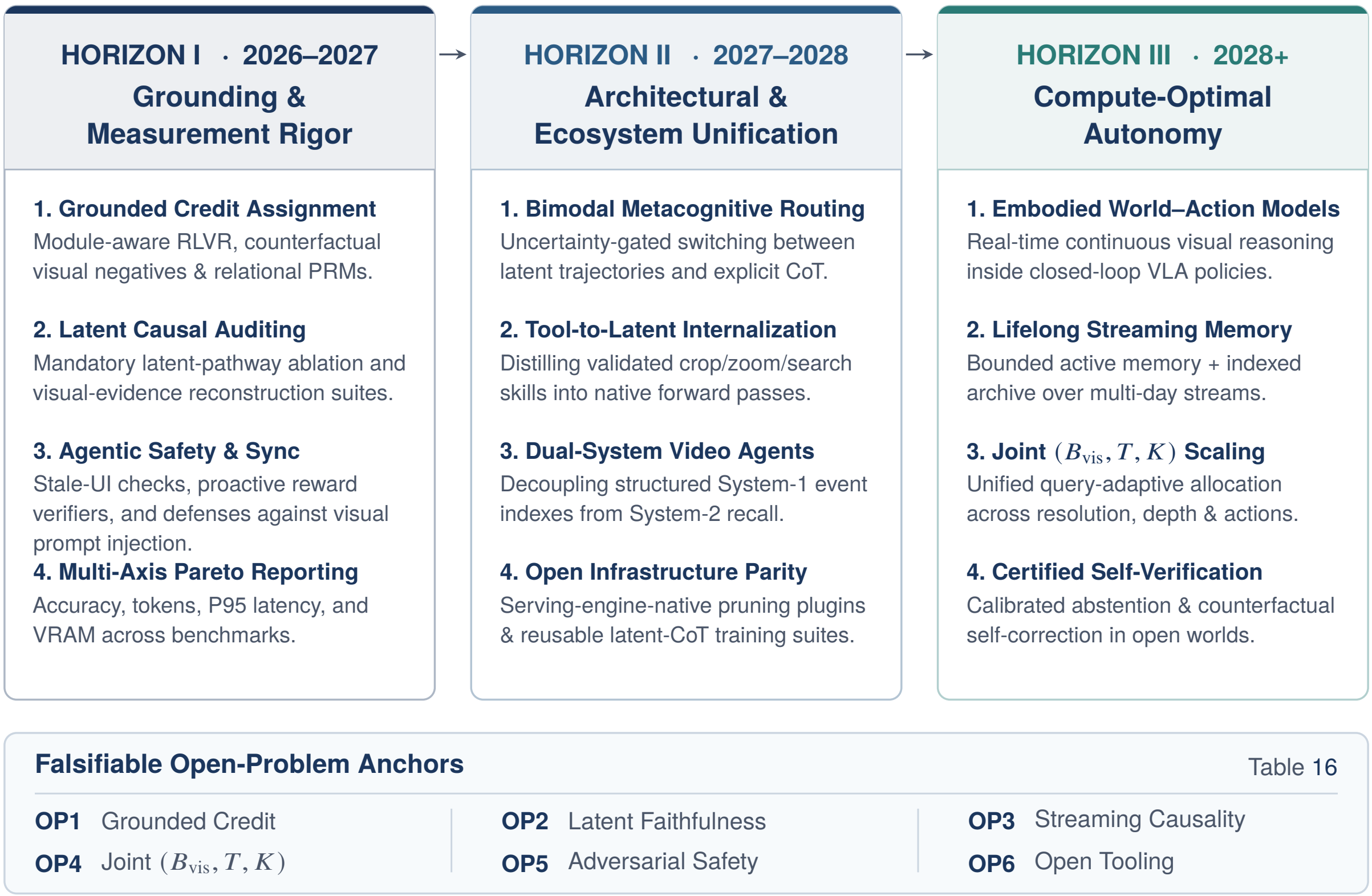

%% file: sections/A_methodology.tex
\section[Corpus Protocol and Reproducibility]{Corpus Acquisition Protocol and Statistical Reproducibility}
\label{app:methodology}
\setlength{\textfloatsep}{10pt plus 2pt minus 2pt}
\setlength{\floatsep}{8pt plus 2pt minus 2pt}
\setlength{\intextsep}{8pt plus 2pt minus 2pt}

The \href{https://github.com/isLinXu/awesome-visual-reasoning/tree/6f16e8192fa5b5cfdb89c34b0b36a20aa9b63f06}{November 26 snapshot (\texttt{6f16e81})} supplies \texttt{data/papers.json} and \texttt{data/repos.json}. Its configuration lists 25 foundational works. We use the expanded 48-paper list in \texttt{config/taxonomy.yml} at \href{https://github.com/isLinXu/awesome-visual-reasoning/tree/42ade26f42135496d89ebaa67dc6e221c01f9562}{revision \texttt{42ade26}}. The bibliography contains 151 indexed papers, those 48 foundational works, and 31 additional references.

\subsection{Automated Ingestion and Three-Stage Quality Gate}
A deterministic daily workflow queries the arXiv API, HuggingFace Daily Papers, and GitHub REST API under a single declarative configuration (\texttt{config/taxonomy.yml}, scoring rules finalized at commit \texttt{4d31d55}). Every candidate arXiv preprint $p$ undergoes a three-stage quality gate:
\begin{enumerate}[leftmargin=1.6em, itemsep=2pt]
    \item \textbf{Negative Domain Exclusion:} Preprints matching out-of-scope lexical phrases (e.g., medical image segmentation, remote sensing classification, speech recognition, music/dance generation, recommender systems, image super-resolution, pure text-to-image generation) are discarded.
    \item \textbf{Visual Modality Anchoring:} Titles or abstracts must contain at least one explicit visual or multimodal anchor term (\texttt{image}, \texttt{images}, \texttt{visual}, \texttt{vision}, \texttt{video}, \texttt{multimodal}, \texttt{multi-modal}, \texttt{mllm}, \texttt{vlm}, \texttt{vision-language}, \texttt{screenshot}, or \texttt{gui}), which reduces but does not eliminate false positives.
    \item \textbf{Tiered Weighted Scoring and Strong-Term Gating:} For each candidate track $c$, relevance is scored across three keyword tiers $\ell \in \mathcal{L} = \{\text{strong}, \text{medium}, \text{weak}\}$ (summarized in Table~\ref{tab:keywords}) with title precedence (each term contributes at most once):
    \begin{equation}
    \label{eq:scoring}
        S(p, c) = \sum_{\ell \in \mathcal{L}} \sum_{w \in \mathcal{W}_{c}(\ell)} \Bigl( w_{\ell}^{\mathrm{title}} \cdot \mathbb{I}[w \in \mathrm{Ttl}(p)] + w_{\ell}^{\mathrm{abs}} \cdot \mathbb{I}[w \notin \mathrm{Ttl}(p) \wedge w \in \mathrm{Abs}(p)] \Bigr),
    \end{equation}
    with $(w^{\mathrm{title}}, w^{\mathrm{abs}}) = (6.0, 3.0)$ for \texttt{strong}, $(3.0, 1.5)$ for \texttt{medium}, and $(1.0, 0.5)$ for \texttt{weak}. A paper is assigned to $c^* = \argmax_c S(p, c)$ (breaking ties by configuration order, namely Latent, Agentic, Video, Multimodal, then Efficient) iff $S(p, c^*) \ge 3.0$ and at least one \texttt{strong} keyword in $\mathcal{W}_{c^*}(\text{strong})$ matches.
\end{enumerate}

The ingestion script retains the union of track labels across runs and the maximum historical score. For paper-level counts we use the first stored category. Only \texttt{2610.03792} has two categories (Multimodal and Video), and we count it under Multimodal. For repository-level totals we count each repository once. For track-level star shares we count it in each assigned track. The threshold analysis filters the archived scores without rerunning ingestion.

\begin{table}[t]
\centering
\caption{Strong and medium keyword sets $\mathcal{W}_c(\ell)$ from \texttt{config/taxonomy.yml} (commit \texttt{4d31d55}) governing deterministic track scoring in Equation~\eqref{eq:scoring}; weak terms and the 14 negative domain-exclusion phrases are archived in full in \texttt{config/taxonomy.yml}. Note that \texttt{"think(ing) with images"} appears in 4 titles (5 title+snippet rows) of the 71-paper Latent track, representing a known boundary overlap with tool-centric Agentic Vision works.}
\label{tab:keywords}
\footnotesize
\setlength{\tabcolsep}{4.5pt}
\renewcommand{\arraystretch}{1.12}
\begin{tabularx}{\textwidth}{L{2.65cm} L{5.45cm} Y}
\toprule
\thdr{Research Track} & \thdr{Strong Keywords (title: 6.0 / abs: 3.0)} & \thdr{Medium Keywords (title: 3.0 / abs: 1.5)} \\
\midrule
Multimodal Foundations & \texttt{multimodal reasoning}, \texttt{visual reasoning}, \texttt{rlvr}, \texttt{omni-modal}, \texttt{any-to-any} & \texttt{reinforcement learning}, \texttt{test-time scaling}, \texttt{process reward}, \texttt{grpo}, \texttt{mllm}, \texttt{interleaved} \\
\addlinespace[2pt]
Latent Visual Reasoning & \texttt{latent visual reasoning}, \texttt{latent chain-of-thought}, \texttt{latent chain of thought}, \texttt{latent reasoning}, \texttt{continuous thought}, \texttt{latent thought}, \texttt{thinking with images}, \texttt{latent visual token} & \texttt{latent space}, \texttt{implicit reasoning}, \texttt{latent representation}, \texttt{visual thought}, \texttt{coconut}, \texttt{latent state} \\
\addlinespace[2pt]
Agentic Vision & \texttt{agentic vision}, \texttt{visual agent}, \texttt{gui agent}, \texttt{computer-use}, \texttt{computer use agent}, \texttt{visual tool} & \texttt{screenshot}, \texttt{gui grounding}, \texttt{visual search}, \texttt{tool use}, \texttt{perception-action}, \texttt{visual planning}, \texttt{multi-turn} \\
\addlinespace[2pt]
Video Reasoning & \texttt{video reasoning}, \texttt{video chain-of-thought}, \texttt{long video understanding}, \texttt{temporal reasoning}, \texttt{video question answering} & \texttt{video llm}, \texttt{video understanding}, \texttt{video-language}, \texttt{streaming video}, \texttt{event localization}, \texttt{video agent}, \texttt{temporal grounding}, \texttt{long-context video} \\
\addlinespace[2pt]
Efficient Reasoning & \texttt{visual token compression}, \texttt{thinking budget}, \texttt{token pruning}, \texttt{visual token reduction} & \texttt{dynamic resolution}, \texttt{efficient multimodal}, \texttt{overthinking}, \texttt{inference cost}, \texttt{latency} \\
\bottomrule
\end{tabularx}
\end{table}

\subsection{Foundational Verification and Open-Source Snapshot Protocol}
The 48 foundational milestones (2023--2025) are curated manually under paradigm-defining criteria---covering both 2023--2024 architectural/benchmark anchors and the 2024~Q4--2025~Q3 RLVR, CUA, streaming video, and visual compression transition wave---and programmatically checked against live arXiv IDs and expected title keywords (\texttt{scripts/seed\_classics.py}) to prevent link rot or ID drift. Open-source repositories combine curated flagship seeds with keyword-discovered repositories ($\ge 80$ stars, active push within 6 months, non-archived, filtered via a precision \texttt{github\_blocklist}). Daily star snapshots compute empirical 7-day and 30-day velocity ($\Delta_{7\mathrm{d}}, \Delta_{30\mathrm{d}}$), falling back to age-normalized velocity ($\text{stars}/\text{age\_days}\times 7$) only during cold-start windows ($<7$ snapshots).

\subsection{Statistical Definitions and Threshold Sensitivity Audit}
In Section~\ref{sec:empirical}, track-level concentration is quantified via the Herfindahl--Hirschman Index $\mathrm{HHI} = \sum_{c=1}^{5} s_c^2 \in [0.2, 1.0]$ where $s_c$ is the fractional share of track $c$; repository inequality is measured via the Gini coefficient $\mathrm{Gini} = \frac{1}{n\sum_i x_i}\sum_{i=1}^n (2i - n - 1) x_{(i)}$ over sorted star counts $x_{(1)} \le \dots \le x_{(n)}$; and disciplinary association is evaluated via Pearson's $\chi^2$ test (confirmed by a $B=10{,}000$ Monte Carlo permutation test) on the $5 \times 6$ Track $\times$ Primary Subject contingency table ($N=991$ unique primary assignments: $\chi^2 = 254.15, \mathrm{df}=20, V = 0.2532$) with Cram\'er's $V = \sqrt{\chi^2 / (N \cdot \min(R-1, C-1))}$~\cite{cohen1988statistical}.

Table~\ref{tab:sensitivity} varies the minimum archived score from 3.0 to 7.5. As the sample shrinks from 991 to 435 papers, Cram\'er's $V$ rises from 0.253 to 0.290. Track concentration changes little, but the robotics share of the Latent track falls from 14.1\% to 6.9\%. Threshold sensitivity measures stability under filtering. It cannot establish that the assigned tracks are correct.

\paragraph{Checking track assignments.}
The public \href{https://github.com/isLinXu/awesome-visual-reasoning/blob/42ade26f42135496d89ebaa67dc6e221c01f9562/paper/scripts/audit_sample_100.csv}{stratified sample} (seed~42) contains 33 Multimodal, 24 Agentic, 23 Video, 13 Efficient and 7 Latent assignments. Our archived worksheet records an AI suggestion for each title and includes abstract snippets for 74 papers. The recorded first labels match all 100 suggestions. We therefore compare keyword assignments with the suggestions directly, without treating either as an independent reference. The two agree on 64 of 74 records with snippets and 20 of 26 without. Snippet availability varies with publication date, so this comparison does not isolate the effect of additional text.

To reconstruct Table~\ref{tab:audit_confusion}, start with the public assignments and change only the following arXiv IDs, grouped by the suggested label. \emph{Latent}: 2606.01287, 2608.19669, 2609.06746. \emph{Efficient}: 2606.30168. \emph{Agentic}: 2607.24770, 2607.25993, 2611.08935, 2611.14256, 2611.31201. \emph{Out of scope}: 2606.22124, 2608.26535, 2609.20398, 2609.34079, 2610.02148. \emph{Multimodal}: 2608.08167, 2611.25793.

\begin{table}[!htbp]
\centering
\caption{Keyword assignments (columns) and AI suggestions (rows) for 100 papers. The diagonal counts agreements. Five suggestions fall outside the taxonomy.}
\label{tab:audit_confusion}
\footnotesize
\setlength{\tabcolsep}{5pt}
\renewcommand{\arraystretch}{1.06}
\begin{tabularx}{\textwidth}{Y r r r r r r}
\toprule
\thdr{AI \textbackslash\ Rule} & \thdr{Multimodal} & \thdr{Agentic} & \thdr{Video} & \thdr{Efficient} & \thdr{Latent} & \thdr{Total} \\
\midrule
Multimodal & \textbf{22} & 1 & 1 & 0 & 0 & 24 \\
Agentic & 5 & \textbf{23} & 0 & 0 & 0 & 28 \\
Video & 0 & 0 & \textbf{21} & 0 & 0 & 21 \\
Efficient & 1 & 0 & 0 & \textbf{13} & 0 & 14 \\
Latent & 3 & 0 & 0 & 0 & \textbf{5} & 8 \\
\midrule
Out-of-Scope & 2 & 0 & 1 & 0 & 2 & 5 \\
\bottomrule
\end{tabularx}
\end{table}

\begin{table}[!htbp]
\centering
\caption{Threshold sensitivity analysis of the 2026 tracked corpus (strictly unique primary assignments) across four inclusion cutoffs $S(p, c^*) \ge \eta_{\min}$. All Pearson $\chi^2$ tests ($\mathrm{df} = 20$) yield $p < 10^{-20}$.}
\label{tab:sensitivity}
\footnotesize
\setlength{\tabcolsep}{6pt}
\renewcommand{\arraystretch}{1.08}
\begin{tabularx}{\textwidth}{Y r r c c r r}
\toprule
\thdr{Cutoff ($\eta_{\min}$)} & \thdr{Retained ($N$)} & \thdr{Pearson $\chi^2$} & \thdr{Cram\'er's $V$} & \thdr{$\mathrm{HHI}_{\mathrm{papers}}$} & \thdr{Latent \texttt{cs.RO}} & \thdr{Efficient \texttt{cs.RO}} \\
\midrule
$S(p, c^*) \ge 3.0$~(default) & 991 & 254.15 & 0.253 & 0.239 & 14.1\% & 8.5\% \\
$S(p, c^*) \ge 4.5$ & 827 & 227.33 & 0.262 & 0.242 & 10.7\% & 7.9\% \\
$S(p, c^*) \ge 6.0$ & 664 & 210.64 & 0.282 & 0.240 & 12.8\% & 5.7\% \\
$S(p, c^*) \ge 7.5$ & 435 & 146.04 & 0.290 & 0.249 & 6.9\% & 7.5\% \\
\bottomrule
\end{tabularx}
\end{table}